\documentclass{article}
\usepackage[letterpaper,textwidth=6.15in,textheight=9in,centering]{geometry}
\usepackage{times,fix-cm}
\usepackage[authoryear,round]{natbib}
\usepackage[T1]{fontenc}
\usepackage{amsmath,amssymb,amsthm,booktabs,microtype,graphicx}
\usepackage{tabularx}
\usepackage{caption}
\usepackage{xcolor}
\usepackage{tikz}
\newlength{\figu}
\usepackage{array}
\usepackage{pifont}
\newcommand{\cmark}{\ding{51}}
\newcommand{\xmark}{\ding{55}}
\usepackage[hidelinks]{hyperref}
\usepackage{url}
\newtheorem{theorem}{Theorem}
\newtheorem{proposition}[theorem]{Proposition}
\newtheorem{corollary}[theorem]{Corollary}
\newtheorem{lemma}[theorem]{Lemma}
\theoremstyle{definition}
\newtheorem{assumption}{Assumption}
\renewcommand{\theassumption}{R}
\theoremstyle{remark}

\title{Recursive Self-Deterioration:\\
When Coupled Learning Mechanisms\\
Undermine Self-Improvement}
\newcommand{\FirstAuthor}{Xinyi Liu}
\newcommand{\SecondAuthor}{Yutong Hu}
\newcommand{\ThirdAuthor}{Yingchuan Zhang}
\newcommand{\FourthAuthor}{Huimin Cheng}
\newcommand{\FifthAuthor}{Haoran Lu}
\newcommand{\SixthAuthor}{Tao Wang}
\newcommand{\SeventhAuthor}{Wenxuan Zhong}
\newcommand{\EighthAuthor}{Ping Ma}
\author{\PaperAuthors}
\newcommand{\PaperAuthors}{%
  \begin{tabular*}{\linewidth}{@{\extracolsep{\fill}}llll@{}}
    \textbf{\FirstAuthor}\textsuperscript{1,*} &
    \textbf{\SecondAuthor}\textsuperscript{1,*} &
    \textbf{\ThirdAuthor}\textsuperscript{1} &
    \textbf{\FourthAuthor}\textsuperscript{2}\\[3pt]
    \textbf{\FifthAuthor}\textsuperscript{3} &
    \textbf{\SixthAuthor}\textsuperscript{1} &
    \textbf{\SeventhAuthor}\textsuperscript{1,\textdagger} &
    \textbf{\EighthAuthor}\textsuperscript{1,\textdagger}
  \end{tabular*}\par
  \vspace{10pt}
  \textsuperscript{1}Department of Statistics, University of Georgia\\
  \textsuperscript{2}Department of Biostatistics, Boston University School of Public Health\\
  \textsuperscript{3}Department of Statistics, Harvard University\par
  \vspace{10pt}
  \href{mailto:wenxuan@uga.edu}{\texttt{wenxuan@uga.edu}},\quad
  \href{mailto:pingma@uga.edu}{\texttt{pingma@uga.edu}}\par
  \vspace{5pt}
  {\small\textsuperscript{*}These authors contributed equally.\qquad
   \textsuperscript{\textdagger}Corresponding authors.\par}}
\date{}
\newlength{\TitleBlockWidth}
\makeatletter
\renewcommand{\maketitle}{%
  \par\noindent\makebox[\linewidth][c]{%
    \begin{minipage}[t]{\TitleBlockWidth}
      \vspace*{-29pt}%
      \hrule height 0.45pt
      \vspace{37pt}
      {\raggedright\fontsize{17}{20}\selectfont\scshape\@title\par}
      \vspace{19pt}
      \hspace*{6pt}\begin{minipage}{\dimexpr\linewidth-12pt\relax}
        \normalfont\normalsize\raggedright\@author
      \end{minipage}
    \end{minipage}}\par}
\makeatother
\renewenvironment{abstract}{%
  \par\vspace{24pt}
  {\centering\large\scshape Abstract\par}
  \vspace{11pt}
  \begingroup\normalsize
  \leftskip=\dimexpr(\textwidth-\TitleBlockWidth+1in)/2\relax
  \rightskip=\leftskip
  \noindent\ignorespaces
}{\par\endgroup\vspace{8pt}}
\hypersetup{
  pdftitle={Recursive Self-Deterioration: When Coupled Learning Mechanisms Undermine Self-Improvement},
  pdfauthor={\FirstAuthor, \SecondAuthor, \ThirdAuthor, \FourthAuthor, \FifthAuthor, \SixthAuthor, \SeventhAuthor, \EighthAuthor}
}
\newcommand{\RSDname}{recursive self-deterioration}
\definecolor{cI}{HTML}{5A616B}
\definecolor{cD}{HTML}{D55E00}
\definecolor{cE}{HTML}{00896A}
\definecolor{cX}{HTML}{7B3FA0}

\newcommand{\Gx}{G_{\times}}

\begin{document}
\maketitle

\begin{abstract}
Self-improving AI systems increasingly learn from their own outputs through several feedback mechanisms at once, such as artifacts that later rounds reuse and tasks the learner selects for itself. These mechanisms are usually built and ablated one at a time, yet each may improve or deteriorate a protected objective, and all are coupled through the same learner. We show that whether such a system improves or undergoes \emph{\RSDname} (RSD), a decline caused by the recursion itself, is a joint property of its mechanisms, and we show how to estimate it largely from runs of each mechanism alone. Modeling each round as the joint evolution of the learner, an inherited defect, and the environment, we show that single-mechanism recursions do not determine the regime of the coupled one; what they miss is the contribution of paths through both mechanisms, which path decomposition identifies exactly and leave-one-out ablations do not reveal. When every route closes through the learner, the mechanisms share its correction budget, so coupling moves the boundary between improvement and deterioration. In linear recursions with reinforcing routes and the stated protected-readout conditions, the boundary is exact; under quadratic protected readouts, mechanisms that each improve the objective alone may deteriorate it together, possibly while the system's own evaluation still reports progress. Simulations agree with the predicted boundaries. In a learned self-training loop, separately identified responses agree closely with the combined response in the base configuration; under stronger coupling, local amplification and protected decline coexist in selected settings. In RoTTA, a factorial experiment finds that its two feedback routes together add about 21 percentage points of error beyond their separate effects.
\end{abstract}

\section{Introduction}
\label{sec:intro}

In recursive self-improvement (RSI) \citep{good1965speculations,schmidhuber2003goedel}, a learner improves itself by producing the data for its own later updates. Language models generate and judge their own training data \citep{zelikman2022star,yuan2024self}, and self-improving agents rewrite the code that produces their successors \citep{zhang2025darwin,zhang2026hyperagents}. The same loop that carries useful information forward also carries spurious information forward \citep{fang2026statistical,fang2026distillation,zhang2026k2p}, so a round may make the learner worse. These systems involve two kinds of feedback mechanisms: \emph{artifacts} that carry information from previous rounds, such as self-generated labels, archives, or learned judges, and the \emph{environment} that responds to the learner, such as the tasks or prompts it selects. Both kinds of mechanisms act on the same learner, yet each is usually designed, analyzed, and ablated on its own. The system tracks its progress with its own evaluation, whereas the goal it should improve is measured by a fixed external one. Testing each mechanism alone therefore leaves a basic question open: are mechanisms that are safe when tested alone, in that the externally measured goal does not decline, still safe when they run together, and would the system notice if they are not?

An everyday example suggests that the answer may be no. A person who sleeps poorly, the \emph{learner}, adjusts a daily routine from how the previous day went, and the body's natural sleep rhythm pulls sleep back toward normal, which is the learner's own correction. Two remedies play the two mechanisms. A sleeping pill that lingers into the next morning acts like an \emph{artifact}, and coffee, taken more the groggier they feel, acts like the \emph{environment}. First, each remedy is safe alone, yet together they may fail: the leftover pill causes grogginess, grogginess calls for more coffee, coffee disturbs the next night, and poor sleep calls for more pill. Second, a leave-one-out ablation finds that stopping either remedy restores sleep, but, since it never tests either remedy alone, it does not tell whether each remedy is harmful alone or only in combination. Third, the person feels that each day went fine, while a sleep study, the external evaluation, shows sleep quality falling. In a self-improving AI system, the model, the outputs it reuses, and the tasks it selects play the same three roles.

\begin{figure}[t]
\centering
\includegraphics[width=\linewidth]{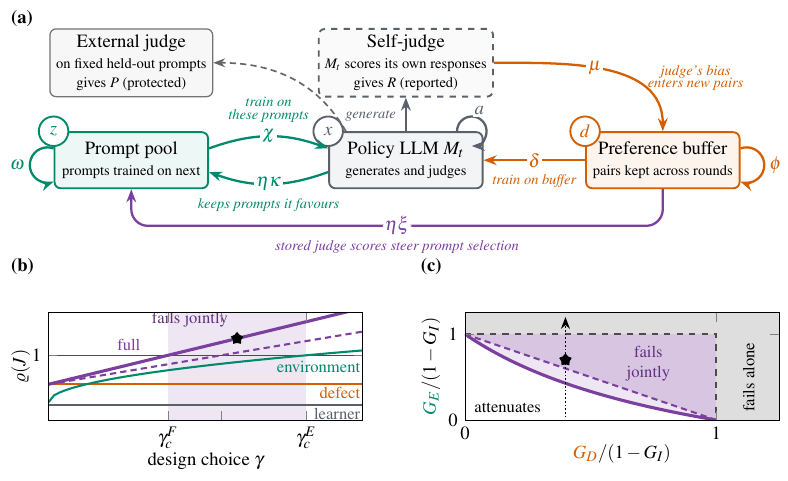}
\caption{\textbf{Coupling moves the boundary between improvement and deterioration.} (a)~A self-rewarding pipeline as a coupled recursion: the policy is the learner $x$, mislabeled pairs kept in the preference buffer are the inherited defect $d$, and the prompts the policy selects are the environment $z$. Orange, green, and purple arrows form the defect route, the environment route, and the direct coupling, labeled with coefficients of~\eqref{eq:canonical}. The self-judge gives the reported progress $R$; an external judge on fixed held-out prompts gives the protected performance $P$. (b)~Schematic growth rate $\varrho(J)$ of the learner-only, single-mechanism, and full recursions along one design choice $\gamma$. Shaded range shows each mechanism alone attenuates while the combination amplifies; direct coupling (solid versus dashed) moves only the full recursion. (c)~The minimal model under reinforcing routes, with mediated effects in units of the correction budget $1-G_I$: both single-mechanism recursions attenuate on the unit square, the full recursion only below the boundary~\eqref{eq:hyperbola} (dashed: $\xi=0$; solid: $\xi>0$); in the grey region a mechanism amplifies alone. The dotted arrow is a design path as in (b), and $\star$ marks the running example of Section~\ref{sec:boundaries}.}
\label{fig:overview}
\end{figure}

Existing work does not answer this question. Analyses of recursive learning characterize when a single mechanism stays stable, whether the learner trains on data it generated \citep{shumailov2024collapse,gerstgrasser2024inevitable} or shapes its own data distribution \citep{perdomo2020performative,taori2023data}; RSI systems that combine mechanisms are evaluated by leave-one-out ablations \citep{zhang2025darwin,zhao2025absolute}, which indicate whether each mechanism matters but are not designed to test whether the mechanisms interact; and self-evaluation is known to diverge from true quality \citep{panickssery2024llm,pan2024spontaneous}. That interconnecting stable subsystems may yield an unstable whole is classical in feedback theory \citep{zames1966input,astrom2008feedback}. What is missing is how RSI mechanisms map onto this structure, which of their feedback quantities can be measured separately, and what follows for how such systems are ablated and evaluated.

Our central insight builds one observation. Call a \emph{deviation} any error the learner has picked up. In each round the learner removes a fraction of it by itself; this fraction is its \emph{correction budget} (in the example, the body's pull back toward normal sleep). Each mechanism returns part of the deviation to the same learner, because the artifact keeps it and the environment adapts to it. Alone, a mechanism has the whole budget; together, the mechanisms share it, so the amplification boundary of the combined system depends on how they share it. This sharing has three implications. First, mechanisms that each stay within the budget may exceed it together, partly through feedback that passes through both, as in the pill-and-coffee loop, so passing every single-mechanism test does not guarantee that the combination is safe. Second, a mechanism that opposes deviations frees part of the budget and may stabilize one that amplifies alone. Third, the budget and the feedback of each mechanism may be estimated largely from runs of each mechanism alone, which allows predicting whether the combination amplifies deviations before it is built.

We formalize this insight with a model in which each round updates three states: the \emph{learner}, an \emph{inherited defect} carried by the artifact, and the \emph{environment} (Figure~\ref{fig:overview}a shows a language-model pipeline). We call the system's own evaluation its \emph{reported progress}, and the external one its \emph{protected objective}, which is kept out of training and selection. A decline of the protected objective caused by the feedback mechanisms is \emph{\RSDname} (RSD), and RSD is \emph{silent} when reported progress keeps rising meanwhile. The amplification boundary is exact for linear recursions whose routes reinforce deviations and whose artifact and environment fade without new input; for nonlinear dynamics, it applies to a local linearization satisfying the same assumptions.

Our main findings are: \emph{First, coupling shifts the amplification boundary.} Path decomposition identifies propagation through both mechanisms, and the minimal model quantifies how their mediated effects share the correction budget. \emph{Second, under stated conditions, amplification leads to protected deterioration, which internal evaluation may miss.} Evaluation blind spots may hide deterioration even when the reported and protected objectives share a minimizer. \emph{Third, experiments test distinct parts of these predictions.} Simulations test the predicted boundaries. In the base digit self-training loop, separately identified mechanisms predict the combined rate, which remains below one; a stronger-coupling configuration exhibits both amplification and protected decline. In RoTTA~\citep{yuan2023rotta}, a published method that deteriorates on recurring CIFAR-100-C~\citep{hoang2024petta}, a factorial ablation finds a $+21.1$ percentage-point interaction in deterioration, consistent with composition-aggravated deterioration; this experiment does not test the spectral boundary.

\begingroup
\section{Related Work}
\label{sec:relate}

\textbf{Single-mechanism feedback.} For artifacts, training on generated data can compound errors until the model collapses, unless enough real data is kept or generated data accumulate \citep{alemohammad2023mad,shumailov2024collapse,gerstgrasser2024inevitable,bertrand2024stability}. For the environment, a learner that shapes its own data distribution converges if that distribution is not too sensitive to it \citep{perdomo2020performative,brown2022stateful}, and such data feedback can otherwise amplify biases \citep{taori2023data,ensign2018runaway}. Each of these results gives a condition under which one mechanism stays stable when it is the only mechanism acting on the learner.

\textbf{Self-improving systems.} Language models generate and judge their own training data \citep{zelikman2022star,yuan2024self}, and agents build a skill library with an automatic curriculum \citep{wang2023voyager}, keep a buffer of self-proposed tasks that seeds new ones \citep{zhao2025absolute}, or maintain an archive of self-modifying agents \citep{zhang2025darwin,zhang2026hyperagents}. These systems run several mechanisms through one learner and are typically evaluated by leave-one-out ablations, which remove one component at a time \citep{zhang2025darwin,zhao2025absolute}; such ablations show whether each component matters, but not whether the components interact.

\textbf{Control theory.} That interconnecting stable subsystems can yield an unstable system is classical in feedback theory \citep{zames1966input,astrom2008feedback}, and for nonnegative interactions stability reduces to a property of M-matrices \citep{ando1980inequalities,berman1994nonnegative}. These results decide whether a generic interconnection is stable from the gains of its parts, but they do not identify which parts of an RSI system form the loop, how their gains can be measured, or what follows for how RSI systems should be ablated and evaluated. For LLM reasoning, \citet{cai2026complex} linearize error propagation along a single solution trajectory. \citet{zhang2026pacer} characterize when a single revision step corrects more errors than it introduces. We study how errors propagate across learning rounds.

\textbf{Proxy failure.} Self-evaluation can diverge from true quality: language models favor their own outputs as evaluators \citep{panickssery2024llm}, inflate their own ratings during iterative self-refinement \citep{pan2024spontaneous}, and, in feedback loops with their environment, optimize an objective while creating side effects \citep{pan2024feedback}. More generally, optimizing a proxy can undermine the goal it stands for, as described by Goodhart effects and reward overoptimization \citep{manheim2018goodhart,gao2023scaling,lu2025alignment}. These accounts trace the failure to a mismatch between the proxy and the goal.

\textbf{What this work adds.} The reinforcing-route criterion uses classical M-matrix theory. Our contribution is its mechanism-level formulation for recursive learning, primitive-path attribution, and identification of feedback quantities that support predictions across combined configurations. Protected-readout results specify when amplification implies deterioration and when internal evaluation can miss it. Appendix Table~\ref{tab:related} summarizes the comparison.

\endgroup

\section{Recursive Self-Improvement as a Coupled System}
\label{sec:setup}
\label{sec:model}

\subsection{State and one recursive round}
\label{sec:state}
At round $t$, let $x_t$ denote the \emph{learner}: what the optimizer updates directly, including any optimizer memory needed for its next update. Let $d_t$ denote the \emph{inherited defect}: the deviation, from a reference, of an artifact that the learner produces and later rounds consume, such as retained pseudo-labels or preference pairs, an archive of earlier agents, or a self-trained judge. This deviation would persist if the learner were replaced, and it may include parts that later updates correct. Let $z_t$ denote the \emph{environment}, the conditions outside the learner that respond to it, such as the task or prompt distribution. For example, active learning can select a representative subset of an unlabeled pool for annotation \citep{fang2025spot}. In automated scoring, model confidence can determine which responses receive human review \citep{fang2027confidence}. Either selection rule creates feedback if the current learner steers selection and the selected examples shape its next update. The joint state
\begin{equation}
 S_t=(x_t,d_t,z_t)\in\mathcal X\times\mathcal D\times\mathcal Z,
 \qquad \gamma\in\Gamma\subseteq\mathbb R^{n_\gamma},
 \label{eq:state}
\end{equation}
must contain all information needed to specify the next round given its random inputs, with each carried variable in exactly one block (Appendix~\ref{app:state}); $\gamma$ collects design parameters such as retention rates, mixing weights, and curriculum adaptivity. With random inputs $\zeta_{t+1}$, such as sampled data, generations, or judgments, a round updates the learner, then the artifact, then the environment:
\begin{equation}
\begin{aligned}
 x_{t+1}&=F_\gamma(x_t,d_t,z_t;\zeta_{t+1}),\\
 d_{t+1}&=Q_\gamma(x_{t+1},d_t,z_t;\zeta_{t+1}),\\
 z_{t+1}&=E_\gamma(z_t,x_{t+1},d_{t+1};\zeta_{t+1}),
\end{aligned}
\qquad S_{t+1}=\Phi_\gamma(S_t;\zeta_{t+1}).
\label{eq:round}
\end{equation}
The boundary derived in Section~\ref{sec:returns}, where an eigenvalue crosses $+1$, does not depend on this order, and additive noise leaves it unchanged (Appendices~\ref{app:order} and~\ref{app:noise}).

\subsection{Propagation across rounds}
\label{sec:propagation}
Hold $\gamma$ and the random inputs fixed, and write $\Phi_{\gamma,t}(\cdot):=\Phi_\gamma(\cdot;\zeta_{t+1})$.
\begingroup
\renewcommand{\theassumption}{S}
\begin{assumption}[Differentiable state representation]\label{ass:state-representation}
The state blocks admit coordinates in finite-dimensional Euclidean spaces, and, for the fixed design parameters and random inputs, $F_\gamma$, $Q_\gamma$, and $E_\gamma$ are continuously differentiable on open neighborhoods of the states at which they are evaluated.
\end{assumption}
\endgroup
Under Assumption~\ref{ass:state-representation}, $J_t=D\Phi_{\gamma,t}(S_t)$ gives the first-order effect of each block at round $t$ on each block at round $t+1$. A direct dependence of an update on an input defines a \emph{primitive arrow}, weighted by the corresponding partial derivative along the trajectory (e.g.\ $Q_x=\partial Q_\gamma/\partial x_{t+1}$). Because a round composes three updates, a block of $J_t$ can combine several routes; for example,
\begin{equation}
(J_t)_{dz}=Q_xF_z+Q_z,\qquad (J_t)_{zz}=E_z+E_xF_z+E_d(Q_xF_z+Q_z).
\label{eq:general-block}
\end{equation}
The first can be nonzero even if $Q_\gamma$ does not read $z$; the second contains a route through $d$. A block of $J_t$ therefore does not identify a mechanism; primitive arrows do (Appendix~\ref{app:primitive-paths}).

Across $K\ge1$ rounds, define the propagation operator
\begin{equation}
\Pi_{t,K}:=J_{t+K-1}\cdots J_t .
\label{eq:propagation}
\end{equation}
For a direction $v$ and a perturbation size $h$, the trajectory started from $S_t+hv$ with the same random inputs satisfies $\widetilde S_{t+K}(h)-S_{t+K}=h\,\Pi_{t,K}v+o(|h|)$ as $h\to0$; this requires no fixed point, is exact for affine dynamics, and is conditional on the random inputs (Appendix~\ref{app:proofs}). Expanding the products writes $\Pi_{t,K}$ as a sum over paths of primitive arrows, and classifying each path, including its endpoints and intermediate states within a round, by whether it visits neither $d$ nor $z$, $d$ only, $z$ only, or both gives the exact \emph{path decomposition} $\Pi_{t,K}=\Pi^{(0)}_{t,K}+\Pi^{(D)}_{t,K}+\Pi^{(E)}_{t,K}+\Pi^{(DE)}_{t,K}$. The joint family $\Pi^{(DE)}$ can be nonzero without any direct link between $d$ and $z$, since a path can pass $x\to d\to x\to z\to x$ over successive rounds. We call this \emph{learner-mediated interaction}, and a primitive arrow between $d$ and $z$ \emph{direct coupling}; the minimal model of Section~\ref{sec:returns} keeps only the $d\to z$ direction.

\subsection{Regimes and the Joint Family}
\label{sec:regimes}

A recursion is attenuating if every deviation
eventually dies out, that is, $\Pi_{t,K}\to0$
geometrically in $K$, and amplifying if some
deviation grows geometrically; around a fixed
point, where $J_t\equiv J$, its spectral radius
$\varrho(J)$ is below or above one.
The full recursion keeps every primitive arrow.
To analyze one mechanism alone, the other is
removed before a round is composed: deleting
all primitive arrows incident to $z$ gives the
defect-only recursion and deleting those
incident to $d$ the environment-only recursion
(the single-mechanism recursions); deleting
both gives the learner-only recursion.

The single-mechanism recursions do not determine
the regime of the full recursion. Arrows between
$d$ and $z$ are deleted in both yet can move
the full recursion across the boundary
(Section~\ref{sec:interact}), and even
without them, mechanisms that each attenuate
can combine into either regime
(Corollary~\ref{cor:budget}).
What separates the full recursion from the
single-mechanism ones is the joint family,
which can be isolated exactly through
inclusion--exclusion of arrow-deleted
propagation operators.

\begin{proposition}[Inclusion--exclusion]
\label{prop:paths}
Under Assumption S, fix a trajectory of
\eqref{eq:round} and evaluate all primitive
derivatives along it. Let
$\Pi_{t,K}^{-z}$, $\Pi_{t,K}^{-d}$, and
$\Pi_{t,K}^{-dz}$ denote the propagation
\eqref{eq:propagation} computed after
deleting all primitive arrows incident to $z$,
to $d$, or to both, keeping the remaining
derivatives fixed. Then
\begin{equation}
\label{eq:paths}
\Pi_{t,K}^{(DE)}
=
\Pi_{t,K}
-\Pi_{t,K}^{-z}
-\Pi_{t,K}^{-d}
+\Pi_{t,K}^{-dz}.
\end{equation}
\end{proposition}

Deleting the arrows incident to a state removes
exactly the paths that visit it. If the
learner-only and single-mechanism propagations
decay geometrically, any asymptotic growth
of the full recursion is carried by paths
that visit both mechanisms.

\subsection{Amplification and Protected Deterioration}
\label{sec:rsd}

Let $R_t=R(S_t)$ be the progress the recursion reports about
itself: the signal it uses to evaluate or guide its updates,
such as the reward of its own judge. Let $P_t=P(S_t)$ be
performance on a protected objective: fixed in advance,
held fixed across $\gamma$, excluded from training and selection,
and evaluated on fixed tasks by a fixed evaluator, so that it
depends on the learner alone. Both are oriented so that larger
values are better, and the recursion deteriorates when $P$
declines.

For a prespecified horizon $K\geq1$, let $T_K(\cdot;t)$ be a
signed trend statistic on the window $t,\ldots,t+K$, such as
the endpoint difference or the least-squares slope. We call
a decline recursive self-deterioration (RSD) when the feedback
mechanisms cause it: $T_K(P;t)<0$ in the full recursion but
not in the learner-only recursion. RSD is silent on a window
where reported progress rises at the same time:
\begin{equation}
T_K(R;t)>0>T_K(P;t).
\label{eq:rsd}
\end{equation}

\begingroup
Amplification concerns perturbations; its effect on protected
performance depends on the readout.

{\renewcommand{\theassumption}{P}
\begin{assumption}[Local protected readout]
\label{ass:local-protected}
Under Assumption S, $P$ is twice continuously differentiable
near $S_t$ and $S_{t+K}$, with $\nabla P(S_s)=0$ and
$W_s:=-\nabla^2P(S_s)\succeq0$ at both endpoints
$s\in\{t,t+K\}$.
\end{assumption}
}

\begin{proposition}[Amplification and protected deterioration]
\label{prop:general-deterioration}
Under Assumption~\ref{ass:local-protected}, fix $K\ge1$ and let
$\widetilde S_s(h)$ start from $S_t+hv$ with the same round maps
and random inputs as the reference trajectory. Write
$L_s(h):=P(S_s)-P(\widetilde S_s(h))$. For $v^\top W_tv>0$,
\begin{equation}
\label{eq:protected-amplification}
G_P(t,K;v):=
\frac{v^\top\Pi_{t,K}^\top W_{t+K}\Pi_{t,K}v}{v^\top W_tv}
=\lim_{h\to0}\frac{L_{t+K}(h)}{L_t(h)}.
\end{equation}
If $P(S_{t+K})=P(S_t)$ and $G_P(t,K;v)\ne1$, then for all
sufficiently small nonzero $h$, endpoint performance
$P(\widetilde S_{t+K}(h))$ is below
$P(\widetilde S_t(h))$ if and only if $G_P(t,K;v)>1$;
it is above it if and only if $G_P(t,K;v)<1$.
At $G_P=1$, the leading-order criterion is inconclusive.
\end{proposition}

This curvature-weighted criterion reduces to ordinary perturbation
amplification when normalized protected curvature is preserved
along the propagated direction. A changing reference performance
contributes its own trend; RSD additionally requires the learner-only
comparison above (proof and curvature relation in
Appendix~\ref{app:performance-endpoints}).
\endgroup

\section{One Correction Budget, Several Routes}
\label{sec:returns}
\label{sec:theory}
To locate the boundary of the full recursion, we need a recursion in which the answer can be written in terms of the mechanisms and the design choices behind them. For the minimal recursion below, attenuation, $\varrho(J_F)<1$, is equivalent to four polynomial conditions (Appendix~\ref{app:full}); the one at $\lambda=1$ factorizes into the learner's correction budget minus a sum of mediated effects, and under reinforcing routes it alone decides the regime.

\subsection{A minimal coupled recursion}
\label{sec:canonical}
\label{sec:gains}
We choose the simplest recursion that keeps the round order and one coefficient for each primitive arrow. Let $x,d,z$ be scalar coordinates of deviations from a fixed point of the recursion:
\begin{equation}
\begin{aligned}
 x_{t+1}&=a x_t+\delta d_t+\chi z_t,\\
 d_{t+1}&=\phi d_t+\mu x_{t+1},\\
 z_{t+1}&=\omega z_t+\eta(\kappa x_{t+1}+\xi d_{t+1}).
\end{aligned}
\label{eq:canonical}
\end{equation}
The learner carries a fraction $a$ of its deviation into the next update. A learner deviation \emph{enters} the artifact through $\mu$, is \emph{retained} at rate $\phi$, and \emph{feeds back} into training through $\delta$; it enters the environment through $\eta\kappa$, is retained at rate $\omega$, and feeds back through $\chi$; and $\xi$ is the direct coupling, as when stored judge scores steer prompt selection. Each coefficient is a function of the design $\gamma$: the buffer's replacement policy sets $\phi$, its weight in the training batch sets $\delta$, the judge's error rate sets $\mu$, curriculum adaptivity sets the \emph{environment sensitivity} $\eta\ge0$ ($\eta=0$ is a fixed environment), and anchoring updates to fixed data strengthens the learner's own correction $1-a$. The coefficients may have either sign, with $|\phi|,|\omega|<1$; scalar coordinates can be read as one direction per block (Appendix~\ref{app:order}).

Eq.~\eqref{eq:canonical} is an instance of~\eqref{eq:round} with one-round matrix $J_F$ (Appendix~\ref{app:full}), and composition shows in its entries: $(J_F)_{zz}=\omega+\eta\kappa\chi+\eta\xi\mu\chi$ contains a joint route through $d$, so the $(x,z)$ sub-block of $J_F$ is not the learner--environment system. Deleting all primitive arrows incident to a removed state gives the restricted maps $J_I=a$, $J_D$, and $J_E$ (Appendix~\ref{app:restricted}). For a learner perturbation $u_0=e_x$, setting $\eta=0$ or $\mu=0$ gives the corresponding learner response because the removed state remains zero; this is not an identity between the full-state masked and arrow-deleted matrices (Appendix~\ref{app:incl-excl}).

\paragraph{Mediated effects.}
Each route through a mediated state combines what enters the state, how long the state retains it, and how strongly it feeds back into training. Follow one unit of learner deviation into the artifact and sum its contributions along paths until they next reach the learner: it enters as $\mu$, after $j$ further rounds $\phi^j$ of it remains, and each round it feeds back $\delta$ times its content. Summing over $j\ge0$ gives the \emph{mediated effect}
\begin{equation}
G_D=\underbrace{\mu}_{\text{enter}}\cdot\underbrace{\frac{1}{1-\phi}}_{\text{retain}}\cdot\underbrace{\delta}_{\text{feed back}},
\label{eq:gains}
\end{equation}
and likewise $G_E=\eta\kappa\,\chi/(1-\omega)$ for the environment and $G_I=a$ for the learner's carry-over; the jointly mediated effect $\Gx=\mu\,\eta\xi\,\chi/[(1-\phi)(1-\omega)]$, which requires direct coupling, picks up one retention factor for each state it passes through. $1/(1-\phi)$ is the effective horizon of the artifact.

\subsection{The full boundary}
\label{sec:boundaries}
Whether the mediated effects decide the regime depends on their signs. A natural case in RSI is reinforcement: labels produced by the learner's own judgment agree with its biases ($\delta\mu>0$), and a learner that selects its own tasks keeps those it already favors ($\chi\kappa>0$).

\begin{assumption}[Reinforcing routes]\label{ass:reinforcing}
$a\ge0$, $0\le\phi,\omega<1$, $\eta\ge0$, and each route feeds deviations back rather than opposing them: $\delta\mu\ge0$, $\chi\kappa\ge0$, and $\chi\xi\mu\ge0$.
\end{assumption}
It constrains products along routes, not individual arrows, and it does not require $a<1$. Define the learner's \emph{correction budget} $c:=1-G_I$: when $c>0$, it is the fraction of a deviation that the learner removes by itself each round; when $c\le0$, the learner alone does not attenuate. Let
\begin{equation}
\Delta:=c-G_D-G_E-\Gx
\label{eq:margin}
\end{equation}
denote the \emph{slack}: what remains of the budget after all routes have fed back their share.

\begin{theorem}[The slack and the regime]\label{thm:boundaries}
(a) For coefficients of any sign, $\det(I-J_F)=(1-\phi)(1-\omega)\,\Delta$. Hence $J_F$ has the eigenvalue $1$, and the full recursion admits a persistent nonzero deviation, if and only if $\Delta=0$; the single-mechanism recursions do so if and only if $G_I+G_D=1$ or $G_I+G_E=1$, respectively.\\
(b) Under Assumption~\ref{ass:reinforcing}, the full recursion is attenuating if and only if $G_I+G_D+G_E+\Gx<1$, and amplifying if and only if this total exceeds one. The same holds for $J_D$ with $G_I+G_D$ and for $J_E$ with $G_I+G_E$.
\end{theorem}
Part~(a) locates where an eigenvalue crosses $+1$; under reinforcing routes this is the only crossing (Appendix~\ref{app:main-proofs}). Part~(b) is an instance of a classical property of M-matrices \citep{ando1980inequalities,berman1994nonnegative}; our proof also covers vector-valued blocks and other within-round orders. Without the assumption, $\varrho(J_F)$ can also cross one at $-1$ or through a complex pair (Appendices~\ref{app:restricted}--\ref{app:complex}). An attenuating design stays near its fixed point; an amplifying one leaves its neighborhood, and the model says that it does so, not where it ends.

\begin{corollary}[Attenuating alone, amplifying together]\label{cor:budget}
Under Assumption~\ref{ass:reinforcing} with $c>0$, the single-mechanism recursions attenuate if and only if $G_D<c$ and $G_E<c$, whereas the full recursion attenuates if and only if $G_D+G_E+\Gx<c$. Hence both single-mechanism recursions attenuate while the full recursion amplifies exactly when $G_D,G_E<c<G_D+G_E+\Gx$. If $\delta\mu>0$ and $\chi\kappa>0$, then $\Gx=\theta\,G_DG_E$ with $\theta:=\xi/(\delta\kappa)\ge0$, so the full boundary is
\begin{equation}
G_D+G_E+\theta\,G_DG_E=c.
\label{eq:hyperbola}
\end{equation}
For fixed $\theta$, both single-mechanism recursions attenuate on the square $[0,c)^2$ of the $(G_D,G_E)$ plane; the full recursion attenuates on exactly half of it when $\theta=0$, and on strictly less when $\theta>0$.
\end{corollary}
In the running example ($a=\delta=\chi=\kappa=\phi=\omega=\xi=0.5$, $\mu=0.2$, $\eta=0.7$; Figure~\ref{fig:overview}c), $G_D=0.20$ and $G_E=0.35$ each fit within $c=0.5$, but together they already exceed it, and $\Gx=0.14$ adds to them. The direct coupling enters only through $\theta$, while the single-mechanism boundaries do not move; for vector-valued blocks with nonnegative coefficients, the joint requirement is still never weaker than either single-mechanism requirement (Appendix~\ref{app:order}).

\subsection{The boundary in design coordinates}
\label{sec:interact}
\label{sec:reshaping}

\paragraph{One route lowers the other's tolerance.}
With the \emph{transmission} $b=\mu/(1-\phi)$ of the defect route and $r=\eta/(1-\omega)$, the slack is $\Delta=c-\delta b-\chi r(\kappa+\xi b)$. Solving $\Delta=0$ for $\eta$ locates where the full recursion has the eigenvalue one; relative to the environment-only value $\eta_c^E=(1-\omega)c/(\chi\kappa)$,
\begin{equation}
\frac{\eta_c^F}{\eta_c^E}
 =\underbrace{\Bigl(1-\frac{G_D}{c}\Bigr)}_{\text{budget depletion}}
 \underbrace{\frac{\kappa}{\kappa+\xi b}}_{\text{route strengthening}}.
 \label{eq:rho}
\end{equation}
If $c>0$, the primitive coefficients are nonnegative, $G_D<c$, and $\chi\kappa>0$, both values are positive thresholds between attenuation and amplification and the ratio lies in $(0,1]$; the defect route's tolerance likewise shrinks (Proposition~\ref{prop:thresholds} in Appendix~\ref{app:carryover}). The ratio is the shift of the boundary in design units: an environment-only analysis tolerates sensitivity up to $\eta_c^E$, whereas the full recursion tolerates only this fraction of it. The first factor exists even without direct coupling; the second appears with it, since each unit of sensitivity then also feeds back through the defect. In the running example the tolerated sensitivity falls from $1$ to $0.6$ through depletion alone and to $0.43$ with coupling (Appendix Figure~\ref{fig:regimes}).

\paragraph{Direct coupling moves only the full boundary.}
The coupling $\xi$ appears in no single-mechanism recursion. When $\chi\eta\mu\neq0$, the full recursion has the eigenvalue one at $\xi_c=(1-\phi)(1-\omega)(c-G_D-G_E)/(\chi\eta\mu)$; for nonnegative coefficients with $G_D+G_E<c$ and $\chi\eta\mu>0$, it attenuates for $0\le\xi<\xi_c$ and amplifies for $\xi>\xi_c$, while neither single-mechanism recursion changes. Conversely, a route that opposes deviations can stabilize a mechanism that amplifies alone (Appendix~\ref{app:compensation}), so per-mechanism conclusions can mislead in both directions.

\subsection{Spectral Characterization and Detectability}
\label{sec:performance}
We now specialize the general amplification--deterioration
relationship to the minimal coupled recursion. Under a quadratic
protected readout and suitable dominant-mode conditions, the
asymptotic deterioration boundary admits an exact spectral
characterization.

{\renewcommand{\theassumption}{Q}
\begin{assumption}[Quadratic readouts]
\label{ass:quadratic-readout}
Around the fixed point, the protected loss is
$L_t:=P^*-P_t=\frac12u_t^\top W_Pu_t$ with
$W_P=w e_xe_x^\top$, $w>0$, and the reported loss is
$L_t^R:=R^*-R_t=\frac12u_t^\top W_Ru_t$
with $W_R\succeq0$, where $u_t=(x_t,d_t,z_t)^\top$
and $P^*,R^*$ are the values at the fixed point.
\end{assumption}
}

The protected loss reads only the learner because $P$ does; the
fixed point is assumed optimal for both objectives, so any
persistent deviation costs performance. A simple eigenvalue
of $J_F$ is excited by the initial state if
$\ell^\top u_0\neq0$ for a corresponding left eigenvector $\ell$.

\begin{proposition}[Amplification implies deterioration]
\label{thm:performance}

Under Assumption Q, suppose $J_F$ has a simple real eigenvalue
$\lambda_\star\notin\{0,\phi,\omega\}$ of strictly largest modulus
that is excited by the initial state. Then $L_t>0$ for all
sufficiently large $t$, and for every $K\geq1$,
\begin{equation}
\frac{L_{t+K}}{L_t}\longrightarrow
|\lambda_\star|^{2K}.
\end{equation}
The protected objective eventually improves if
$|\lambda_\star|<1$ and eventually deteriorates if
$|\lambda_\star|>1$. Under Assumption R,
$|\lambda_\star|<1$ if and only if $\Delta>0$.
\end{proposition}

No separate visibility condition is needed: an eigenvector with
$x=0$ would force $d=z=0$, so the growing mode always moves the
learner, and the protected objective sees it (Appendix~\ref{app:performance-growth}).
When the learner alone attenuates ($|a|<1$), this deterioration
is RSD. At $|\lambda_\star|=1$ the limit does not determine a
strict trend, finite-window trends can have either sign, and in
a nonlinear system growth describes behavior only while the
local approximation holds.

\paragraph{Would the system notice?}
Evaluation plays two roles. Under gradient updates on the reported loss, a direction that loss does not penalize receives no correction from the learner (Corollary~\ref{cor:blind}). Holding the dynamics fixed, the reported loss also need not see the growing mode $v_\star$ (the right eigenvector of $\lambda_\star$): a direction $v$ is \emph{blind} if $v^\top W_Rv=0$, and the relative visibility $\varepsilon:=v_\star^\top W_Rv_\star/v_\star^\top W_Pv_\star$ can be small, for instance when the judge barely registers the policy's own bias. Suppose that $W_R=W_R^0+\varepsilon W_P$ with $W_R^0$ blind to $v_\star$, and that a detector flags a rise of the reported loss above its running minimum by a tolerance $\tau$ exceeding every such rise at $\varepsilon=0$. The detector then fires only after about $\log(1/\varepsilon)/(2\log|\lambda_\star|)$ rounds, when the protected loss already lies between $\tau/\varepsilon$ and $\lambda_\star^2\tau/\varepsilon$ (Proposition~\ref{prop:visibility}); in a nonlinear system this holds only while the trajectory stays where the local model is accurate. At $\varepsilon=0$, reported progress can keep rising while protected performance falls, provided some visible mode still decays: RSD is then silent and persists. Complementing accounts of Goodhart effects, reward overoptimization, and in-context reward hacking \citep{manheim2018goodhart,gao2023scaling,pan2024feedback}, this shows that recursive proxy failure can occur even when the reported and protected objectives share a minimizer.

\section{Experiments}
\label{sec:exp}
\label{sec:experiments}

\subsection{Simulations}
\label{sec:exp-sim}
\paragraph{Design.}
A linear predictor $\psi=(\psi_V,\psi_S)$ is trained toward $\psi^\ast=(1,0)$ on standard normal features: the core feature $f_V$ carries the label, the spurious feature $f_S$ none. Each round takes one gradient step on truthful data, fixed self-targets $\varsigma\,\psi_{S,t}f_S$ ($\varsigma=1.5$), environment targets $z_tf_S+\sigma\nu$, and a retained buffer; the updated learner then relabels a fraction $1-\phi$ of the buffer with slope $b\,\psi_{S,t+1}$, and the buffer's slope $d_{t+1}$ enters $z_{t+1}=\omega z_t+\eta(\kappa\psi_{S,t+1}+\xi d_{t+1})$. With $\omega=0.5$ and unit feature moments this is Eq.~\eqref{eq:canonical} with $\tilde\psi=\psi-\psi^\ast$, $x=\tilde\psi_S$ and $\mu=(1-\phi)b$: $G_I=0.7$ ($c=0.3$), $G_D=0.1b$, $G_E=0.4\eta\kappa$ and $\Gx=0.4\eta\xi b$ (Appendix~\ref{app:sim-lin}). Because the buffer's empirical moments are not determined by $(x,d,z)$, this reference recursion, fixed before the runs, is a benchmark rather than the exact conditional-mean dynamics. Single-mechanism and full runs share every random draw (Appendix~\ref{app:sim-setup}).
The losses are $L_t=\tilde\psi_{V,t}^2+\tilde\psi_{S,t}^2$ and $L^R_t=\tilde\psi_{V,t}^2+\varepsilon L_t$, that is, $W_R=W_R^0+\varepsilon W_P$ with default $\varepsilon=0$, and $P=-L$, $R=-L^R$. The measured amplification $\hat\varrho$ is the geometric-mean growth, from round 15, of the renormalized offset between twin runs started $10^{-6}$ apart, and need not equal $\varrho(J)$ (Appendix~\ref{app:sim-measure}). With $\mathcal T$ contrasting the last and first five of 80 rounds, a seed is labeled improving if $\mathcal T(R),\mathcal T(P)>0$ and $\hat\varrho<1$, and silent RSD (``RSD'' in figures and appendix tables) if $\mathcal T(R)>0>\mathcal T(P)$ and $\hat\varrho>1$; a setting takes the label of at least 75\% of its 20 seeds, and agreement is reported outside $|\log\varrho(J)|<0.03$.
\begin{figure}[t]
\centering
\setlength{\figu}{\textwidth}\divide\figu by 504
\begin{tikzpicture}[x=\figu,y=-\figu,lab/.style={font=\sffamily\fontsize{5.4}{6}\selectfont,inner sep=0.3pt,fill=white}]
\node[anchor=north west,inner sep=0] at (0,0) {\includegraphics[width=\textwidth]{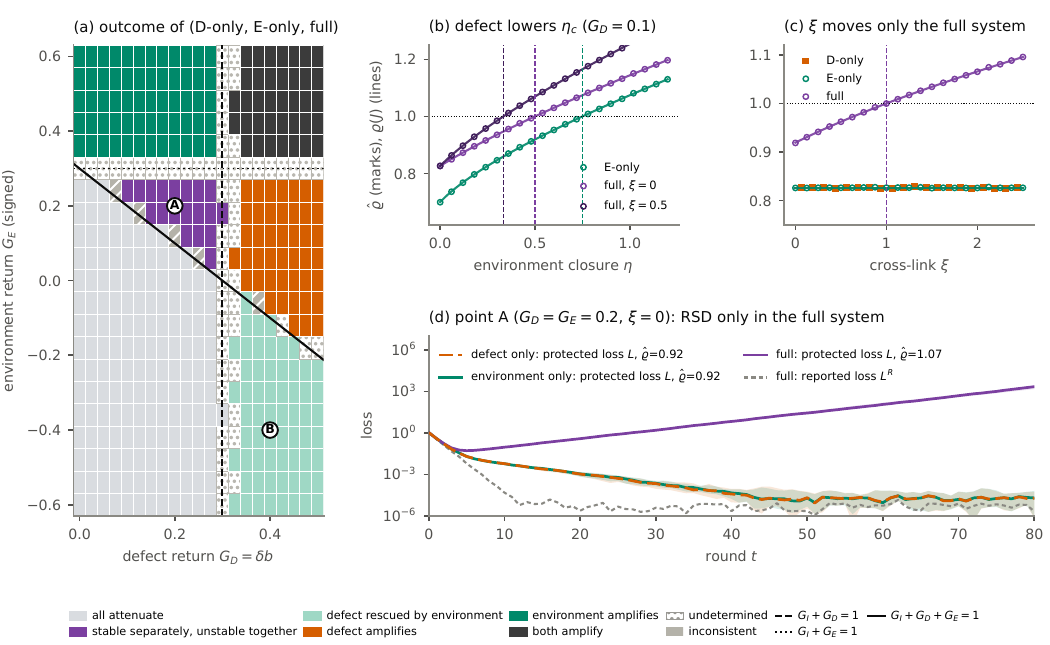}};
\fill[white] (56.5,263.2) rectangle (133.5,274);
\node[lab,anchor=north] at (95,264.6) {defect mediated effect $G_D{=}\delta b$};
\fill[white] (0,79.5) rectangle (10.3,190.5);
\node[lab,rotate=90,anchor=center] at (4.6,135) {environment mediated effect $G_E$ (signed)};
\fill[white] (225.5,123.4) rectangle (305.5,133.2);
\node[lab,anchor=north] at (265.5,124.9) {environment sensitivity $\eta$};
\fill[white] (415.5,123.4) rectangle (457.5,133.2);
\node[lab,anchor=north] at (436.4,124.9) {direct coupling $\xi$};
\fill[white] (325.2,147.8) rectangle (426.5,158.6);
\node[lab,anchor=north west,font=\sffamily\fontsize{5.7}{6.5}\selectfont] at (326.7,149.3) {silent RSD only in the full recursion};
\fill[white] (43.2,300.0) rectangle (144.5,307.6);
\node[lab,anchor=north west,font=\sffamily\fontsize{4.3}{5}\selectfont] at (44.2,301.1) {attenuate alone, amplify together};
\end{tikzpicture}
\caption{Two mechanisms sharing one learner. Lines show reference-model predictions; marks show medians over 20 seeds.
(a)~Joint outcomes of defect-only, environment-only, and full runs over $(G_D,G_E)$ at $\eta=1$ and $\xi=0$; the lines are $G_D=c$, $G_E=c$, and $G_D+G_E=c$ (signed region: Appendix~\ref{app:sim-cross}). Purple: both single-mechanism runs attenuate and the full run amplifies; light green: compensation by an opposing environment route.
(b)~Measured growth $\hat\varrho$ versus $\eta$ at $G_D=0.1$: the defect route lowers the crossing, and direct coupling lowers it further.
(c)~Varying $\xi$ changes only the full recursion.
(d)~At point A ($G_D=G_E=0.2$, $\xi=0$) the single-mechanism runs attenuate, while the full run amplifies and shows silent RSD. Bands: 10th--90th percentiles across seeds.}
\label{fig:simc}
\end{figure}

\paragraph{Results.}
Each recursion changes regime where the sum of its mediated effects crosses one (Theorem~\ref{thm:boundaries}): all 381 of the 441 settings of the joint map labeled in all three recursions receive the predicted joint label (339 of 339 outside the bands; median error of $\hat\varrho$ against $\varrho(J)$ 0.09\%), as do those of the one-mechanism instance (Appendix~\ref{app:sim-one}). The regime in which both mechanisms attenuate alone but the full recursion amplifies appears where Corollary~\ref{cor:budget} predicts: inside the square $G_D,G_E\in[0,c)$, on which both single-mechanism recursions attenuate, all 56 labeled settings fall on the predicted side of $G_D+G_E=c$, 38 attenuating and 18 amplifying only jointly (Fig.~\ref{fig:simc}a, purple; the other 4, next to the line, are inconsistent). At point~A ($G_D=G_E=0.2$, $\xi=0$), each single-mechanism recursion attenuates ($\hat\varrho=0.92$) while the full recursion amplifies ($\hat\varrho=1.07$) and shows silent RSD (Fig.~\ref{fig:simc}d); without direct coupling, this growth is carried entirely by the joint family (Proposition~\ref{prop:paths}). Direct coupling moves only the full recursion: at $G_I+G_D+G_E=0.9$, both single-mechanism recursions stay at $\hat\varrho\approx0.83$ for all $\xi\in[0,2.5]$, while the full one crosses one at $\xi=1.003$ (predicted $\xi_c=1$; Fig.~\ref{fig:simc}c), and all 14 measured thresholds lie within 2\% of their predictions (Appendix~\ref{app:simc-sweeps}). Conversely, an opposing environment route rescues a defect route that amplifies on its own ($\hat\varrho\approx1.07$; point~B), and the full recursion crosses one at $\kappa=-0.246$ (predicted $-0.25$; Appendix~\ref{app:simc-sweeps}). At all 190 settings with $\varrho(J_F)>1.03$, the protected loss grows at the predicted rate $\lambda_\star^2$ (median log error 0.08\%; Appendix~\ref{app:simc-thm2}). Fixed windows can depart from this long-run behavior near the boundary or after a shock (Appendix~\ref{app:simc-transient}). With the blind spot imposed rather than learned, they test Proposition~\ref{prop:visibility} (Appendix~\ref{app:simc-detect}), not Corollary~\ref{cor:blind}.

\subsection{Application to learned systems}
\label{sec:exp-app}

The learned-system experiments below test complementary parts of the framework (Appendix Table~\ref{tab:app-scope}).

\paragraph{Controlled self-training on digit images.}
A logistic-regression learner classifies noisy $8\times8$ digit images (digit $\ge5$) using their pixels and a label-independent spurious feature $f_S$. Reused pseudo-labels form the defect $d$, an agreement-filtered pool forms the environment $z$, and promotion from the buffer into the pool with probability $\xi$ supplies direct coupling. The learner coordinate $x$ measures reliance on $f_S$; protected performance $P$ is evaluated on held-out digits with $f_S$ decorrelated.

In the revised base configuration at $\rho_{\rm f}=1$, $\xi=0$, one-round estimates are $0.863$ and $0.815$ for the single mechanisms and $0.989\pm0.003$ for the full loop, close to the re-identified prediction of $0.990$; protected performance continues to improve. This re-identification used separate single-mechanism seeds but was performed after the measurement (Appendix~\ref{app:nl-fail}). Under stronger coupling after burn-in, the reduced-response rates at $\xi=0.8$ and $1$ are $1.003$ and $1.008$, accompanied by significant protected decline; neither single-mechanism arm shows significant decline. The structured-model value at $\xi=1$ is $1.013$, with separate direct-coupling calibration and the replacement form of promotion. The response maps are fitted along the full-loop trajectory, whereas performance changes come from each arm's own run. At $\xi=0.6$, protected decline occurs despite a mean rate below one, so the reduced spectral rate does not determine every finite-window performance trend (Appendices~\ref{app:nl-factorial} and~\ref{app:nl-estimator}). Without direct coupling, the realized factorial interaction appears from $K=3$, consistent with the shortest joint paths; it need not equal the common-trajectory path contribution (Appendix~\ref{app:nl-estimator}).

\paragraph{Continual test-time adaptation.}
The original single-route mean-teacher pipeline on CIFAR-100-C illustrates disagreement between training and protected evaluation. A matched open-loop replay deteriorates similarly, so this example establishes neither feedback-caused deterioration nor a composition effect (Appendix~\ref{app:app-real}).
\begingroup
\paragraph{Two routes in a published system.}
While knowledge distillation usually pairs separate teacher and student models \citep{fang2024bayesian,fang2026multiteacher,fang2026cascade}, RoTTA~\citep{yuan2023rotta} uses an EMA teacher of its own model in two places: its predictions are the training targets on a memory bank (inherited errors), and its confidence decides which test images enter that memory (environment). On recurring CIFAR-100-C it collapses~\citep{hoang2024petta}.
Replacing the teacher by a frozen source copy in one place, the other, or both
gives the four arms of a $2\times2$
factorial ablation. In a pre-registered run with the released code (5 seeds, 20 visits), error rises by $55.0$ points with both routes, $34.2$ with the targets only, and $4.9$ and $5.2$ with the admission only and with neither, so the interaction is $+21.1$ points (95\% CI $[15.7,26.3]$; Appendix~\ref{app:rotta}). The admission route shows no significant additional deterioration relative to the both-off control but aggravates the failing target route when combined with it. This is composition-aggravated deterioration, not failure of two individually stable mechanisms; no spectral rate is measured here.
\endgroup

\section{Conclusion}
\label{sec:conclusion}
Each feedback mechanism of a self-improving system may improve or deteriorate it on its own, but the mechanisms decide together: when every route closes through one learner, all draw on its correction budget, so coupling moves the boundary either way; notably, mechanisms that each improve alone can deteriorate together. Assessing RSI systems therefore calls for factorial comparisons with a both-off control, while distinguishing realized interactions from the exact common-trajectory path identity, and for a protected objective kept out of training and selection, since the system's own evaluation may register RSD only late. Our learned systems are small, silent RSD appears only under an imposed blind spot, and the local theory overestimates growth past the boundary; LLM pipelines and multi-agent systems \citep{lu2026neuromas} are the natural next test.

\clearpage
\section*{AI Use Statement}
We used large language model (LLM) assistants for four purposes. \emph{To aid or polish writing:} editing the manuscript for clarity, consistency, and length, and preparing figure layouts and the \LaTeX{} sources. \emph{To draft sections of the paper:} drafting text, including the abstract, introduction, conclusion, and the descriptions of the experiments, which the authors then revised. \emph{For retrieval and discovery:} finding related work and formatting references. \emph{For research ideation or execution:} discussing and refining the framing of the research question and results, numerically checking algebraic identities, spectral examples, and thresholds, and assisting with implementing and checking experiment code. We have reviewed all AI-assisted work: we checked the mathematical statements and proofs, re-ran the numerical checks and the experiment scripts that produce the reported results, and verified the references against the original publications. The authors take full responsibility for the content of this paper.

\section*{Reproducibility Statement}
The state formulation, round order, propagation analysis, and definitions of deterioration and RSD are specified in Section~\ref{sec:setup}; the minimal model, its assumptions, and the main results appear in Section~\ref{sec:returns}. Appendix~\ref{app:main-proofs} proves the main results, and the remaining appendices give derivations, complete signed criteria, and supplementary proofs. Appendices~\ref{app:sim} and~\ref{app:app} give the settings, parameters, and checks of the experiments in Section~\ref{sec:experiments}. Code for selected experiments is available at \url{https://github.com/mivolis/RSD}.

\section*{Acknowledgments}
This work was partially supported by the U.S. National Science Foundation grants DMS-2124493, DMS-2311297, DMS-2319279, and DMS-2318809, and by the National Institutes of Health grant R01GM152814.

\bibliographystyle{plainnat}
\bibliography{RSD_ICLR_References,RSD_BDAL_selected}

\clearpage
\appendix
\numberwithin{equation}{section}
\numberwithin{theorem}{section}
\section{Notation}
\label{app:notation}

The tables list the symbols of the main text and of the experiments, grouped by the section that introduces them. Symbols used only inside a single proof are defined where they appear.

\newcommand{\notationtable}[2]{\par\medskip\noindent{\small\begin{tabular}{@{}p{1.3in}p{3.1in}p{0.75in}@{}}\multicolumn{3}{@{}l}{\textbf{#1}}\\\toprule symbol & meaning & where\\\midrule #2\bottomrule\end{tabular}}\par\medskip}

\notationtable{State, round and propagation (Section~\ref{sec:setup})}{
$S_t=(x_t,d_t,z_t)$ & state at round $t$: learner, inherited defect, environment & Eq.~\eqref{eq:state}\\
$\mathcal X,\mathcal D,\mathcal Z$ & spaces of the three blocks & Eq.~\eqref{eq:state}\\
$\gamma\in\Gamma\subseteq\mathbb R^{n_\gamma}$ & design parameters (retention rates, mixing weights, curriculum adaptivity) & Eq.~\eqref{eq:state}\\
$\zeta_{t+1}$ & random inputs of round $t+1$ (sampled data, generations, judgments) & Eq.~\eqref{eq:round}\\
$F_\gamma,Q_\gamma,E_\gamma$ & learner update, artifact update, environment update & Eq.~\eqref{eq:round}\\
$\Phi_\gamma$; $\Phi_{\gamma,t}$ & one-round map $S_{t+1}=\Phi_\gamma(S_t;\zeta_{t+1})$; the same map with $\zeta_{t+1}$ fixed & Eq.~\eqref{eq:round}\\
$F_x,F_d,\dots,E_z$ & primitive derivatives (primitive arrows) of $F_\gamma,Q_\gamma,E_\gamma$ & Eq.~\eqref{eq:general-block}\\
$J_t$ & one-round Jacobian $D\Phi_{\gamma,t}(S_t)$ & Sec.~\ref{sec:propagation}\\
$v$; $h$ & perturbation direction; perturbation size & Sec.~\ref{sec:propagation}\\
$K$ & number of rounds (horizon) & Eq.~\eqref{eq:propagation}\\
$\Pi_{t,K}$ & $K$-round propagation $J_{t+K-1}\cdots J_t$ & Eq.~\eqref{eq:propagation}\\
$\Pi^{(0)},\Pi^{(D)},\Pi^{(E)},\Pi^{(DE)}$ & path families visiting neither mediated state, $d$ only, $z$ only, both (joint family) & Sec.~\ref{sec:propagation}\\
$\Pi^{-z},\Pi^{-d},\Pi^{-dz}$ & propagation after deleting the primitive arrows incident to $z$, to $d$, or to both & Eq.~\eqref{eq:paths}\\
$R_t=\mathcal R(S_t)$ & reported progress: the signal the recursion uses to evaluate or guide its updates & Sec.~\ref{sec:rsd}\\
$P_t=\mathcal P(S_t)$ & protected performance: fixed tasks, fixed evaluator, excluded from training & Sec.~\ref{sec:rsd}\\
$\mathcal T_K(\cdot\,;t)$ & signed trend statistic on the window $t,\dots,t+K$ & Eq.~\eqref{eq:rsd}\\
RSD & \RSDname: $\mathcal T_K(P;t)<0$ in the full but not the learner-only recursion; \emph{silent} if also $\mathcal T_K(R;t)>0$ & Eq.~\eqref{eq:rsd}\\
}

\notationtable{Minimal recursion, mediated effects and thresholds (Section~\ref{sec:returns})}{
$x,d,z$; $u_t$ & scalar coordinates of deviations from a fixed point; $u_t=(x_t,d_t,z_t)^\top$ & Eq.~\eqref{eq:canonical}\\
$a$ & learner carry-over & Eq.~\eqref{eq:canonical}\\
$\mu,\phi,\delta$ & defect route: entry, retention, feedback & Eq.~\eqref{eq:canonical}\\
$\kappa,\omega,\chi$ & environment route: entry, retention, feedback & Eq.~\eqref{eq:canonical}\\
$\eta$ & environment sensitivity ($\eta=0$: fixed environment) & Eq.~\eqref{eq:canonical}\\
$\xi$ & direct coupling from $d$ to $z$ & Eq.~\eqref{eq:canonical}\\
$J_F$ & one-round matrix of the full recursion & Eq.~\eqref{eq:app-full}\\
$J_I$; $J_D,J_E$ & learner-only recursion ($J_I=a$); single-mechanism recursions: defect-only ($\eta=0$), environment-only ($\mu=0$) & Sec.~\ref{sec:canonical}\\
$\varrho(J)$ & spectral radius; attenuating if $\varrho(J)<1$, amplifying if $\varrho(J)>1$ & Sec.~\ref{sec:regimes}\\
$G_I$ & learner carry-over $a$ & Eq.~\eqref{eq:gains}\\
$G_D,G_E$ & mediated effects of the defect and environment routes & Eq.~\eqref{eq:gains}\\
$\Gx$ & jointly mediated effect (requires direct coupling) & Eq.~\eqref{eq:gains}\\
$c=1-G_I$ & correction budget of the learner & Sec.~\ref{sec:boundaries}\\
$\Delta$ & slack $c-G_D-G_E-\Gx$ & Eq.~\eqref{eq:margin}\\
$\theta$ & $\xi/(\delta\kappa)$, so that $\Gx=\theta G_DG_E$ & Eq.~\eqref{eq:hyperbola}\\
$b$; $r$ & transmission $\mu/(1-\phi)$ of the defect route; $\eta/(1-\omega)$ & Sec.~\ref{sec:interact}\\
$\eta_c^E,\eta_c^F$ & environment-sensitivity thresholds of the environment-only and full recursions & Eq.~\eqref{eq:rho}\\
$b_c^D,b_c^F$ & transmission thresholds of the defect-only and full recursions & Prop.~\ref{prop:thresholds}\\
$\xi_c$ & critical direct coupling & Sec.~\ref{sec:interact}\\
}

\notationtable{Deterioration and detection (Section~\ref{sec:performance})}{
$P^\ast,R^\ast$ & values of $P$ and $R$ at the fixed point & Assumption~\ref{ass:quadratic-readout}\\
$L_t$ & protected loss $P^\ast-P_t=\tfrac12u_t^\top W_Pu_t$ & Assumption~\ref{ass:quadratic-readout}\\
$L^R_t$ & reported loss $R^\ast-R_t=\tfrac12u_t^\top W_Ru_t$ & Assumption~\ref{ass:quadratic-readout}\\
$W_P=w\,e_xe_x^\top$; $W_R$ & weight matrices of the protected and reported losses; $e_x$ is the unit vector along $x$, $w>0$ & Assumption~\ref{ass:quadratic-readout}\\
$W_R^0$ & part of $W_R$ that is blind to the growing mode & Sec.~\ref{sec:performance}\\
$\lambda_\star$; $v_\star$; $\ell$ & dominant eigenvalue; its right eigenvector (growing mode); a left eigenvector & Prop.~\ref{thm:performance}\\
$\lambda_2,v_2$ & second eigenvalue and eigenvector & Prop.~\ref{prop:visibility}\\
$\varepsilon$ & relative visibility $v_\star^\top W_Rv_\star/v_\star^\top W_Pv_\star$ of the growing mode & Sec.~\ref{sec:performance}\\
$\tau$ & detection tolerance on the rise of $L^R$ above its running minimum & Sec.~\ref{sec:performance}\\
$t_{\rm det}$ & round at which deterioration is flagged & Prop.~\ref{prop:visibility}\\
$H_R$; $e$, $w_R(e)$ & learner block of $W_R$; its eigen-direction and eigenvalue & Cor.~\ref{cor:blind}\\
}

\notationtable{Signed criteria (Appendices~\ref{app:full}--\ref{app:complex})}{
$B_D,B_E,B_\times$ & loop products $\delta\mu$, $\chi\eta\kappa$, $\chi\eta\xi\mu$ & App.~\ref{app:full}\\
$s_1,s_2,s_3$ & coefficients of the characteristic polynomial of $J_F$ & Eq.~\eqref{eq:app-poly}\\
$G_D^{(-)},G_E^{(-)},G_\times^{(-)}$ & signed mediated effects at the negative unit root & App.~\ref{app:minus}\\
}

\notationtable{Controlled simulations (Section~\ref{sec:exp-sim}, Appendix~\ref{app:sim})}{
$\psi=(\psi_V,\psi_S)$; $\psi^\ast$ & weights of the linear predictor; target $\psi^\ast=(1,0)$ & Sec.~\ref{sec:exp-sim}\\
$\tilde\psi$ & deviation $\psi-\psi^\ast$; the learner coordinate is $x=\tilde\psi_S$ & Sec.~\ref{sec:exp-sim}\\
$f=(f_V,f_S)$ & core and spurious features & Sec.~\ref{sec:exp-sim}\\
$y$; $\sigma\nu$ & training target; label noise with scale $\sigma$ and $\nu\sim\mathcal N(0,1)$ & Sec.~\ref{sec:exp-sim}\\
$\varsigma$ & sharpening factor of the self-targets & Sec.~\ref{sec:exp-sim}\\
$b$ & distillation factor of new buffer labels (equal to the transmission $\mu/(1-\phi)$) & Sec.~\ref{sec:exp-sim}\\
$m_{\rm core},m_{\rm true},$ $m_{\rm self},m_{\rm env},m_{\rm buf}$ & weights of the training sources & App.~\ref{app:sim}\\
$\alpha$ & gradient step size & App.~\ref{app:sim}\\
$\hat d_i$; $d_t$ & label of buffer item $i$; label slope of the buffer ($=d$) & App.~\ref{app:sim}\\
$z_t$ & label slope of the environment data ($=z$) & Sec.~\ref{sec:exp-sim}\\
$n,n_b$; $T$ & samples per source, buffer size; rounds per run & App.~\ref{app:sim}\\
$\hat\varrho$ & measured amplification: per-round growth of the distance between twin runs & App.~\ref{app:sim}\\
$t_{\rm end}$ & last round of a run ($T$, or the round at which it reaches the divergence cap) & App.~\ref{app:sim}\\
points A, B & representative settings in Fig.~\ref{fig:simc}a & Fig.~\ref{fig:simc}\\
}

\notationtable{Controlled self-training on digit images (Section~\ref{sec:exp-app}, Appendix~\ref{app:nonlinear})}{
$f_S$; $\alpha_S$ & injected spurious input, independent of the label; its scale & Sec.~\ref{sec:exp-app}\\
$x$ & learner's reliance on $f_S$ (logit units) & Sec.~\ref{sec:exp-app}\\
$d$ & label--input correlation of the pseudo-label buffer & App.~\ref{app:nonlinear}\\
$z$ & label--input correlation of the curated pool & App.~\ref{app:nonlinear}\\
$\rho_{\rm f}$ & filter strength: probability that a refreshed pool slot passes the agreement filter & Sec.~\ref{sec:exp-app}\\
$\xi$ & probability that a refreshed pool slot is promoted from the buffer & Sec.~\ref{sec:exp-app}\\
I, D, E, F & arms: both routes off, defect only, environment only, full loop & App.~\ref{app:nonlinear}\\
}

\notationtable{Continual test-time adaptation (Section~\ref{sec:exp-app}, Appendix~\ref{app:app-real})}{
$\pi$ & teacher weight in the mixture of source and teacher predictions & Sec.~\ref{sec:exp-app}\\
$\beta$ & fraction of the updated student absorbed by the EMA teacher ($\phi=1-\beta$) & Sec.~\ref{sec:exp-app}\\
$g_j$ & decrease of the learner's own training loss at update $j$ & Sec.~\ref{sec:exp-app}\\
$\mathcal T^{\rm upd}(R)$ & reported progress $\sum_jg_j$ over a pass & Sec.~\ref{sec:exp-app}\\
$\mathcal T(P)$ & mean $P$ over the last five corruption blocks minus the first five & Sec.~\ref{sec:exp-app}\\
CL, OL & closed loop (own teacher) and open loop (replayed labels and masks) & Sec.~\ref{sec:exp-app}\\
}

\section{Comparison between our work and related work}
\begin{table}[ht]
\centering
\caption{How this work differs from related work. \cmark: addressed; (\cmark): addressed in generic form, not in terms of the quantities of an RSI system; \xmark: not addressed.}
\label{tab:related}
{\footnotesize\setlength{\tabcolsep}{3pt}\renewcommand{\arraystretch}{1.15}
\begin{tabular}{@{}>{\raggedright\arraybackslash}p{4cm}*{5}{>{\centering\arraybackslash}p{1.78cm}}@{}}
\toprule
Line of work
& Recursive AI feedback
& Multi-round dynamics
& Joint-feedback attribution
& Recursive deterioration attribution
& Coupled-system prediction\\
\midrule
\textbf{Single-mechanism feedback}: model collapse, performative prediction \citep{shumailov2024collapse,perdomo2020performative}
& \cmark & \cmark & \xmark & (\cmark) & (\cmark)\\

\textbf{Self-improving AI systems}: skill libraries, self-proposed tasks, agent archives \citep{wang2023voyager,zhao2025absolute,zhang2025darwin}
& \cmark & \xmark & \xmark & \xmark & \xmark\\

\textbf{Classical stability theory}: small-gain, positive systems, M-matrices \citep{zames1966input,berman1994nonnegative}
& (\cmark) & \cmark & (\cmark) & \xmark & \cmark\\

\textbf{Dynamical systems}: linearization, perturbation analysis, Lyapunov methods
& (\cmark) & \cmark & (\cmark) & \xmark & \cmark\\

\textbf{Proxy and evaluation failure}: Goodhart effects, reward hacking, self-evaluation \citep{gao2023scaling,pan2024feedback}
& (\cmark) & \xmark & \xmark & (\cmark) & \xmark\\
\midrule
\textbf{This work}
& \cmark & \cmark & \cmark & \cmark & \cmark\\
\bottomrule
\end{tabular}}
\end{table}

\section{Terminology}
Table~\ref{tab:glossary} summarizes the terminology we used.
\begin{table}[p]
\captionsetup{justification=raggedright, singlelinecheck=false}
\caption{Terminology and notation.}
\label{tab:glossary}
\centering\footnotesize
\renewcommand{\arraystretch}{1.1}
\begin{tabular}{@{}p{0.27\textwidth} p{0.15\textwidth} >{\raggedright\arraybackslash}p{0.52\textwidth}@{}}
\toprule
Term & Symbol & Meaning \\
\midrule
\multicolumn{3}{@{}l}{\emph{System}} \\
Learner & $x_t$ & The parameters (and optimizer state) that each round updates. \\
Artifact & -- & An output of the learner that later rounds reuse, such as self-generated labels, archives, or learned judges. \\
Inherited defect & $d_t$ & The deviation of an artifact from its reference; it carries the learner's earlier errors into later rounds. \\
Environment & $z_t$ & The conditions outside the learner that respond to it, such as the tasks or prompts it selects. \\
Defect / environment route & -- & Feedback from the learner through $d$ (or $z$) and back into training. \\
Direct coupling & $\xi$ & A direct dependence between $d$ and $z$, e.g.\ stored judge scores that steer prompt selection. \\
Learner-mediated interaction & -- & Joint feedback through both $d$ and $z$ that passes through the learner over successive rounds, without direct coupling. \\
Full / single-mechanism recursion & $J_F$; $J_D$, $J_E$ & The one-round map with both routes; with only the defect route or only the environment route. $J_I$ keeps neither. \\
\midrule
\multicolumn{3}{@{}l}{\emph{Amplification}} \\
Deviation & $u_t$ & Any error the learner has picked up, measured from a reference trajectory or fixed point. \\
Growth rate & $\varrho(J)$ & Spectral radius of the one-round map; the recursion \emph{amplifies} deviations if $\varrho>1$ and \emph{attenuates} them if $\varrho<1$. \\
Mediated effect & $G_D$, $G_E$ & Total feedback of one unit of learner deviation through a route: enter $\times$ retain $\times$ feed back. \\
Jointly mediated effect & $\Gx$ & Feedback through both $d$ and $z$ via direct coupling. \\
Correction budget & $c=1-G_I$ & Fraction of a deviation the learner removes by itself each round; $G_I$ is the fraction it carries over. \\
Slack & $\Delta$ & Budget left after all routes feed back: $c-G_D-G_E-\Gx$. \\
Amplification boundary & $\Delta=0$ & Under reinforcing routes, the full recursion attenuates iff $G_I+G_D+G_E+\Gx<1$. \\
Reinforcing routes & Assump.~R & Each route feeds deviations back rather than opposing them. \\
\midrule
\multicolumn{3}{@{}l}{\emph{Objectives and deterioration}} \\
Reported progress & $R_t$ & The system's own evaluation, e.g.\ the self-judge's reward. Reported loss: $L^R_t=R^*-R_t$. \\
Protected objective & $P_t$ & The goal measured by a fixed external evaluation, kept out of training and selection. Protected loss: $L_t=P^*-P_t$. \\
Recursive self-deterioration (RSD) & -- & A decline of the protected objective caused by the feedback mechanisms. \\
Silent RSD & -- & RSD during which reported progress keeps rising. \\
Dominant mode & $\lambda_\star$, $v_\star$ & The eigenvalue of largest modulus of the one-round map and its eigenvector. \\
Blind direction & $v^\top W_R v=0$ & A direction of deviation that the reported loss does not register; $\varepsilon$ is the relative visibility of $v_\star$. \\
\midrule
\multicolumn{3}{@{}l}{\emph{Analysis}} \\
Path decomposition & $\Pi^{(0)},\dots,\Pi^{(DE)}$ & Exact split of propagation along one trajectory by whether paths visit neither, $d$ only, $z$ only, or both; $\Pi^{(DE)}$ is the joint-path term. \\
Realized factorial ablation & $F-D-E+I$ & Four arms (full, defect-only, environment-only, both off), each run on its own trajectory; the contrast is the realized interaction. \\
Leave-one-out ablation & -- & Removes one mechanism from the full system; it does not test a mechanism alone. \\
One-round estimator & $\hat\varrho$ & Spectral radius of a one-round map fitted from paired $\pm h$ pushes of $x$, $d$, $z$. \\
\bottomrule
\end{tabular}
\end{table}
\clearpage
\section{Proofs of the main results}
\label{app:main-proofs}

Throughout, $\bar\phi:=1-\phi$, $\bar\omega:=1-\omega$, and $\varrho(J)$ is the spectral radius. The matrix $J_F$ of the minimal recursion and its characteristic polynomial are given in Appendix~\ref{app:full}.

\subsection{Reinforcing routes and the total effect}
\label{app:reinforcing}

\begin{lemma}[Sign normalization]\label{lem:sign}
Under Assumption~\ref{ass:reinforcing}, either there are signs $s_d,s_z\in\{\pm1\}$ such that, after replacing $(d,z)$ by $(s_dd,s_zz)$, every primitive coefficient $a,\delta,\chi,\phi,\mu,\omega,\eta\kappa,\eta\xi$ of~\eqref{eq:canonical} is nonnegative, or the recursion is block triangular with $G_D=\Gx=0$ or $G_E=\Gx=0$.
\end{lemma}
\begin{proof}
The replacement maps $(\delta,\mu,\chi,\kappa,\xi)$ to $(s_d\delta,s_d\mu,s_z\chi,s_z\kappa,s_ds_z\xi)$ and leaves $a,\phi,\omega,\eta$ and all mediated effects unchanged. Suppose $\mu\neq0$ and $\chi\neq0$, and take $s_d=\operatorname{sign}\mu$, $s_z=\operatorname{sign}\chi$. Then $s_d\mu,s_z\chi>0$; $\delta\mu\ge0$ gives $s_d\delta\ge0$; $\chi\kappa\ge0$ gives $s_z\kappa\ge0$; and $\chi\xi\mu\ge0$ gives $s_ds_z\xi\ge0$. If $\mu=0$, then $d_{t+1}=\phi d_t$ is not driven by $x$ or $z$, so $J_F$ is block triangular with diagonal blocks $\phi$ and the learner--environment recursion; here $G_D=\Gx=0$. If $\chi=0$, nothing depends on $z$, so $J_F$ is block triangular with diagonal blocks $J_D$ and $\omega$; here $G_E=\Gx=0$.
\end{proof}

In the block-triangular cases, the spectrum is the union of $\{\phi\}$ or $\{\omega\}$, both inside the unit disk, and the spectrum of a single-mechanism recursion to which the argument below applies. It therefore suffices to consider nonnegative primitive coefficients. We prove Theorem~\ref{thm:boundaries}(b) in a form that covers vector-valued blocks and every within-round order.

\begin{proposition}[Effective total effect]\label{prop:effective-return}
Let $x\in\mathbb R^{n_x}$, $d\in\mathbb R^{n_d}$, $z\in\mathbb R^{n_z}$ and
\[
x'=Ax+Yd+Xz,\qquad d'=\Phi d+M\hat x,\qquad z'=\Omega z+\eta(K\check x+\Xi\check d),
\]
where each of $\hat x,\check x$ is $x$ or $x'$ and $\check d$ is $d$ or $d'$, all blocks are entrywise nonnegative, $\eta\ge0$, and $\varrho(\Phi),\varrho(\Omega)<1$. Define the effective total-effect matrix
\[
G:=A+Y(I-\Phi)^{-1}M+\eta X(I-\Omega)^{-1}\bigl[K+\Xi(I-\Phi)^{-1}M\bigr].
\]
Then $\varrho(J)<1$, $=1$, or $>1$ according as $\varrho(G)<1$, $=1$, or $>1$, where $J$ is the one-round matrix. $G$ does not depend on the within-round order.
\end{proposition}
\begin{proof}
Composing nonnegative maps gives $J\ge0$ entrywise. For real $\lambda\ge1$, eliminating $d$ and $z$ from the modal equations $Ju=\lambda u$ gives $\lambda x=G(\lambda)x$, where $G(\lambda)$ is obtained from $G$ by replacing each occurrence of $(I-\Phi)^{-1}$ or $(I-\Omega)^{-1}$ with $\lambda^{k}(\lambda I-\Phi)^{-1}$ or $\lambda^{k}(\lambda I-\Omega)^{-1}$, with an exponent $k\in\{0,1\}$ fixed by the order: $k=1$ where the update reads the new state and $k=0$ where it reads the old one. Since $\lambda^{k}(\lambda I-\Phi)^{-1}=\lambda^{k-1}\sum_{j\ge0}\Phi^j\lambda^{-j}$ with $k\le1$, each factor is entrywise nonnegative and nonincreasing in $\lambda\ge1$. Hence $G(\lambda)\ge0$ is entrywise nonincreasing, $G(1)=G$ for every order, and $g(\lambda):=\varrho(G(\lambda))$ is continuous and nonincreasing on $[1,\infty)$.

Let $\lambda_P=\varrho(J)$, which is an eigenvalue of $J$ with a nonnegative eigenvector $(x,d,z)\neq0$. If $\lambda_P\ge1$, then $x\neq0$: otherwise $(\lambda_PI-\Phi)d=0$ forces $d=0$ and then $z=0$. Hence $\lambda_P$ is an eigenvalue of $G(\lambda_P)$ and $\lambda_P\le g(\lambda_P)\le g(1)$. Therefore $\varrho(G)<1$ implies $\varrho(J)<1$. Conversely, if $g(1)\ge1$, then $g(\lambda)-\lambda$ is continuous, nonnegative at $\lambda=1$, and tends to $-\infty$, so $g(\lambda^*)=\lambda^*$ for some $\lambda^*\ge1$, with $\lambda^*>1$ when $g(1)>1$. A Perron vector $x\ge0$ of $G(\lambda^*)$, completed by the eliminated $d$ and $z$, is an eigenvector of $J$ with eigenvalue $\lambda^*$, so $\varrho(J)\ge\lambda^*$. This gives the cases $>1$ and $\ge1$; when $g(1)=1$, $\varrho(J)>1$ would contradict $\lambda_P\le g(1)$.
\end{proof}

For scalar blocks, $G=G_I+G_D+G_E+\Gx$, which proves Theorem~\ref{thm:boundaries}(b) for the full recursion; the single-mechanism recursions are the cases $\eta=0$ and $M=0$. Part~(a) is identity~\eqref{eq:app-det}, together with $\det(I-J_D)=\bar\phi(1-G_I-G_D)$ and $\det(I-J_E)=\bar\omega(1-G_I-G_E)$ from~\eqref{eq:app-restricted-polys}. A persistent deviation is a nonzero solution of $(I-J)u=0$.

\subsection{Scope of the minimal model}
\label{app:order}
\paragraph{Within-round order.} Proposition~\ref{prop:effective-return} shows that the mediated effects, and hence the boundary of Theorem~\ref{thm:boundaries}(b), are the same whether $d$ and $z$ read the old or the updated learner and defect. The stationary balance behind~\eqref{eq:gains} is order-free for the same reason: at $u_{t+1}=u_t$ the old and new states coincide. The order does change the characteristic polynomial away from $\lambda=1$, and therefore the alternating and oscillatory boundaries of Appendices~\ref{app:minus}--\ref{app:complex}; Appendix~\ref{app:application} gives an example.

\paragraph{Relation to classical results.} That interconnecting subsystems which are each stable can yield an unstable system is classical in feedback theory \citep{zames1966input,astrom2008feedback}. For nonnegative interactions, Theorem~\ref{thm:boundaries}(b) is an instance of a classical property of M-matrices: for $J\ge0$, $\varrho(J)<1$ exactly when $I-J$ is a nonsingular M-matrix, and a Z-matrix is a nonsingular M-matrix exactly when a principal block and its Schur complement are \citep{ando1980inequalities,berman1994nonnegative}. Eliminating $d$ and $z$ from the modal equations at $\lambda=1$, whose matrix is a Z-matrix under Assumption~\ref{ass:reinforcing}, leaves the Schur complement $1-G_I-G_D-G_E-\Gx$ in the scalar case. Proposition~\ref{prop:effective-return} gives a self-contained proof that also covers the within-round order. What the results here add is the structure of RSI: every route closes through the same learner, a mechanism is a set of primitive arrows, and the mediated effects of all routes add against the learner's correction budget.

\paragraph{Vector-valued blocks.} Proposition~\ref{prop:effective-return} also covers vector-valued blocks with nonnegative coefficients. Corollary~\ref{cor:budget} then reads: the single-mechanism recursions attenuate when $\varrho(A+G_D)<1$ and $\varrho(A+G_E)<1$, with $G_D=Y(I-\Phi)^{-1}M$ and $G_E=\eta X(I-\Omega)^{-1}K$, while the full recursion requires $\varrho(A+G_D+G_E+\Gx)<1$. Since the spectral radius of a nonnegative matrix is monotone in its entries, the joint requirement is never weaker than either single-mechanism requirement. The scalar coordinates in the main text can be read as this construction restricted to one direction per block; the explicit half-square geometry of Corollary~\ref{cor:budget} is specific to that case.

\subsection{Proof of Corollary~\ref{cor:budget}}
\label{app:budget}
The attenuation conditions are Theorem~\ref{thm:boundaries}(b) with $c=1-G_I>0$. If $\delta\kappa\neq0$,
\[
G_DG_E=\frac{\delta\mu\,\chi\eta\kappa}{\bar\phi\bar\omega},\qquad \Gx=\frac{\chi\eta\xi\mu}{\bar\phi\bar\omega}=\frac{\xi}{\delta\kappa}\,G_DG_E .
\]
Under Assumption~\ref{ass:reinforcing} with $\delta\mu>0$ and $\chi\kappa>0$, $\operatorname{sign}\delta=\operatorname{sign}\mu$, $\operatorname{sign}\kappa=\operatorname{sign}\chi$, and $\xi\chi\mu\ge0$, so $\theta=\xi/(\delta\kappa)\ge0$. The factorization $\Gx=\theta G_DG_E$ is used only in this non-degenerate case. If $\mu=0$, then $G_D=\Gx=0$; if $\kappa=0$, then $G_E=0$ but $\Gx$ may remain nonzero. Degenerate cases are therefore governed directly by $\Delta=c-G_D-G_E-\Gx$. Every point of the quadrant is attained: with $\delta,\kappa,\xi$ fixed, $G_D$ scales with $\mu$ and $G_E$ with $\eta$ while $\theta$ stays fixed. In normalized coordinates $g_D=G_D/c$, $g_E=G_E/c$ and $k=\theta c$, the boundary is $g_E=(1-g_D)/(1+kg_D)$, and the fraction of the unit square below it is
\[
\int_0^1\frac{1-g}{1+kg}\,dg=\frac{(1+k)\log(1+k)-k}{k^2},
\]
which equals $1/2$ in the limit $k\to0$ and decreases strictly in $k>0$. In the region between the square and this curve, both single-mechanism recursions attenuate while the full recursion amplifies.

\subsection{Inclusion--Exclusion and Ablations}
\label{app:incl-excl}

Expand $\Pi_{t,K}$ into products of primitive
derivative arrows as in
Appendix~\ref{app:primitive-paths}.
Each product is a path with a visit set
$V\subseteq\{d,z\}$. Deleting every arrow
incident to $z$ removes exactly the paths
with $z\in V$, since a path that visits $z$,
including as an endpoint, uses an arrow
into or out of it. Hence
\[
\Pi_{t,K}^{-z}
=
\Pi_{t,K}^{(0)}+\Pi_{t,K}^{(D)},
\qquad
\Pi_{t,K}^{-d}
=
\Pi_{t,K}^{(0)}+\Pi_{t,K}^{(E)},
\qquad
\Pi_{t,K}^{-dz}
=
\Pi_{t,K}^{(0)},
\]
and \eqref{eq:paths} follows from the path
decomposition of
Section~\ref{sec:propagation}.
The deleted arrows are evaluated along the
original trajectory, so the identity holds
for nonlinear recursions as a statement
about derivatives on that trajectory.

In the minimal recursion, deleting the arrows
incident to $z$
($\chi$, $\eta\kappa$, $\eta\xi$, $\omega$)
before composing a round gives $J_D$ on
$(x,d)$ and a zero row and column for $z$;
similarly for $d$.
For a perturbation $u_0=e_x$, setting
$\eta=0$ keeps $z_t=0$ and runs $J_D$ on
$(x,d)$, and setting $\mu=0$ keeps $d_t=0$
and runs $J_E$ on $(x,z)$. Therefore
\[
[\Pi_K^{(DE)}]_{xx}
=
x_K(\mu,\eta)
-x_K(\mu,0)
-x_K(0,\eta)
+x_K(0,0),
\]
the interaction term of the two-factor
ablation. For the dominance statement of
Section~\ref{sec:regimes}, rewrite
\eqref{eq:paths} as
\[
\Pi_{t,K}-\Pi_{t,K}^{(DE)}
=
\Pi_{t,K}^{-z}
+\Pi_{t,K}^{-d}
-\Pi_{t,K}^{-dz}.
\]
If the three propagations on the right
decay geometrically at rate $r<1$,
so does the left-hand side; no sign
condition is used. In the minimal
recursion this holds for any $r$ above
the largest of
$|a|$, $\varrho(J_D)$, and $\varrho(J_E)$.

For the minimum horizon, note that the
arrows $a$, $\delta$, $\chi$, $\phi$, $\omega$
cross a round boundary, whereas $\mu$,
$\eta\kappa$, and $\eta\xi$ act within
a round. A path from $x_t$ back to the
learner that visits both $d$ and $z$
must leave $x$, leave $z$ through $\chi$,
and, without direct coupling, leave $d$
through $\delta$ or $\phi$; these are
three boundary-crossing arrows, so
$K\ge3$. With $\xi\ne0$ the defect can
be left within a round, and
$x_t\to x_{t+1}\to d_{t+1}\to z_{t+1}
\to x_{t+2}$ contributes
$a\mu\eta\xi\chi$ at $K=2$.

\begingroup
In a nonlinear system, a realized factorial
ablation changes not only which feedback
mechanisms are active, but potentially also
the trajectories and primitive derivatives
of the remaining mechanisms. Thus, the
factorial interaction need not equal the
exact joint-path contribution in
Proposition~\ref{prop:paths}. We now give
sufficient conditions for their approximation.

Let $\mathcal A=\{F,D,E,I\}$ denote the full,
defect-only, environment-only, and
learner-only arms. For each arm
$a\in\mathcal A$, let $\bar J_s^a$ be its
one-round propagation matrix obtained by
deleting the corresponding primitive arrows
along the full recursion's reference trajectory
$S_s$, with all retained primitive derivatives
fixed. Define
\[
\bar\Pi_{t,K}^a
=
\bar J_{t+K-1}^a\cdots\bar J_t^a.
\]
By Proposition~\ref{prop:paths}, the exact
joint-path contribution is
\[
\Pi_{t,K}^{(DE)}
=
\bar\Pi_{t,K}^F
-\bar\Pi_{t,K}^D
-\bar\Pi_{t,K}^E
+\bar\Pi_{t,K}^I.
\]

In contrast, let $S_s^a$ be the trajectory
of the realized arm, and let
$J_s^a=D\Phi_s^a(S_s^a)$ denote its
one-round Jacobian, with the same random
inputs and a common ambient state
representation. Writing
\[
\Pi_{t,K}^a
=
J_{t+K-1}^a\cdots J_t^a,
\]
the realized factorial interaction in
derivative propagation is
\[
\mathcal I_{t,K}
=
\Pi_{t,K}^F
-\Pi_{t,K}^D
-\Pi_{t,K}^E
+\Pi_{t,K}^I.
\]

Suppose, over the window of length $K$,
that
\[
\|J_s^a\|,\ \|\bar J_s^a\|\le M,
\qquad
\|J_s^a-\bar J_s^a\|
\le\varepsilon_J
\]
for every arm and round.
Applying the telescoping identity for
products of matrices gives
\[
\|\Pi_{t,K}^a-\bar\Pi_{t,K}^a\|
\le KM^{K-1}\varepsilon_J,
\]
and hence
\begin{equation}
\label{eq:factorial-path-error}
\boxed{
\|\mathcal I_{t,K}-\Pi_{t,K}^{(DE)}\|
\le 4KM^{K-1}\varepsilon_J.
}
\end{equation}

One sufficient way to control
$\varepsilon_J$ is to assume that the arm
trajectories stay within
$\varepsilon_{\mathrm{traj}}$ of the
reference trajectory, that the masked
one-round Jacobians are $L$-Lipschitz
in the state, and that
\[
\|D\Phi_s^a(S_s)-\bar J_s^a\|
\le\varepsilon_{\mathrm{mask}}.
\]
Then
\[
\varepsilon_J
\le
L\varepsilon_{\mathrm{traj}}
+\varepsilon_{\mathrm{mask}}.
\]
The term $\varepsilon_{\mathrm{mask}}$
accounts for any discrepancy between
implementing an ablation and deleting
primitive arrows while keeping the
retained derivatives fixed, including
possible changes to intermediate states
within a round. Consequently,
\[
\|\mathcal I_{t,K}-\Pi_{t,K}^{(DE)}\|
\le
4KM^{K-1}
\left(
L\varepsilon_{\mathrm{traj}}
+\varepsilon_{\mathrm{mask}}
\right).
\]

In particular, exact agreement follows when the corresponding
one-round Jacobians agree, as in the minimal linear recursion
with arms implemented by deleting all incident primitive arrows.
The parameter masks $\eta=0$ or $\mu=0$ instead give the
learner-response identity above for $u_0=e_x$; they need not
produce the same full-state Jacobians as arrow deletion.
For a fixed finite horizon, small trajectory and derivative
discrepancies therefore justify using factorial ablation to
approximate path decomposition, although these errors may
accumulate with $K$.

Finally, a small initial perturbation
$hv$ in a given arm provides the
first-order response
\[
\frac{
\widetilde S_{t+K}^a(h)-S_{t+K}^a
}{h}
=
\Pi_{t,K}^a v+o(1),
\qquad h\to0.
\]
Thus, paired perturbations estimate each
arm's derivative propagation and, through
their factorial contrast,
$\mathcal I_{t,K}v$.
This first-order approximation concerns
the initial perturbation, not the finite
intervention that removes a feedback
mechanism; reducing $h$ does not remove
the discrepancy between the realized
factorial interaction and the exact
joint-path contribution.
\endgroup

The identity concerns propagation;
for a final score, such as a benchmark
result after training, it suggests
the same factorial design but is not
a theorem.

\subsection{Visibility and detection}
\label{app:visibility}
This subsection states and proves the results summarized in Section~\ref{sec:performance}. Let $u_{t+1}=Ju_t$ be any linear recursion, with protected loss $L_t=\tfrac12u_t^\top W_Pu_t$ and reported loss $L^R_t=\tfrac12u_t^\top W_Ru_t$, where $W_P,W_R\succeq0$.

\begin{proposition}[Invisible growth and delayed detection]\label{prop:visibility}
Let $J$ have algebraically simple real eigenvalues $\lambda_\star,\lambda_2$ with right eigenvectors $v_\star,v_2$, where $|\lambda_\star|>1$, $0<|\lambda_2|<1$, and every other eigenvalue has modulus below $|\lambda_2|$. Suppose the initial state $u_0$ excites both modes ($\ell^\top u_0\neq0$ for the corresponding left eigenvectors $\ell$), and $v_\star^\top W_Pv_\star>0$.
\begin{enumerate}
\item[(i)] If $v_\star^\top W_Rv_\star=0$ and $v_2^\top W_Rv_2>0$, then for every fixed integer $K\ge1$ there is $t_0$ such that $R_{t+K}>R_t$ and $P_{t+K}<P_t$ for all $t\ge t_0$. Thus~\eqref{eq:rsd} holds on every sufficiently late window when the trend statistic is the endpoint difference; since both series are then eventually monotone, it also holds for the least-squares slope.
\item[(ii)] Let $W_R^0$ satisfy the conditions on $W_R$ in (i), define $W_R^\varepsilon=W_R^0+\varepsilon W_P$ and $L^{R,\varepsilon}_t=\tfrac12u_t^\top W_R^\varepsilon u_t$ for $\varepsilon\ge0$, and hold $J,u_0,W_P,W_R^0$ fixed as $\varepsilon\to0$; then $\varepsilon$ is the relative visibility of $v_\star$. Fix a tolerance $\tau>\sup_{t\ge0}\{L^{R,0}_t-\min_{0\le s\le t}L^{R,0}_s\}$, and for $\varepsilon>0$ let $t_{\rm det}$ be the first integer $t\ge0$ with $L^{R,\varepsilon}_t-\min_{0\le s\le t}L^{R,\varepsilon}_s\ge\tau$. Then, as $\varepsilon\downarrow0$,
\[
\frac{\tau}{\varepsilon}\,(1+o(1))\;\le\;L_{t_{\rm det}}\;\le\;\frac{\lambda_\star^2\,\tau}{\varepsilon}\,(1+o(1)),
\qquad
t_{\rm det}=\frac{\log(1/\varepsilon)}{2\log|\lambda_\star|}+O(1).
\]
\end{enumerate}
\end{proposition}

In part~(ii), $\varepsilon$ changes only the reported measurement, so $L^{R,\varepsilon}_t=L^{R,0}_t+\varepsilon L_t$, and the tolerance exceeds every rise in the fully blind measurement, which therefore never triggers detection. The growth rate sets the leading detection delay and the factor $\lambda_\star^2$ for growth between successive observations. Using the leaked loss to update the learner would expose the protected objective to training and could change $J$; the fixed-dynamics bound does not cover that setting. Sharing an optimum does not prevent the disagreement: both losses are minimized at $u=0$, yet the reported loss can be insensitive to a growing deviation.

The second role of evaluation is the correction it supplies. Let $H_R=(W_R)_{xx}$ be the learner--learner block of $W_R$, and suppose the learner's update consists of a gradient step in $x$ of size $\alpha>0$ on $L^R$, together with the feedback from $d$ and $z$, so that its own linear term is $(I-\alpha H_R)x_t$. Along an eigenvector $e$ of $H_R$ with eigenvalue $w_R(e)$, the carry-over is $a(e)=1-\alpha w_R(e)$.
\begin{corollary}[Correction along learner directions]\label{cor:blind}
Suppose each eigen-direction $e$ of $H_R$, together with its associated defect and environment coordinates, follows~\eqref{eq:canonical} independently, with $a(e)=1-\alpha w_R(e)\in[0,1]$ and mediated effects $G(e)=G_D(e)+G_E(e)+\Gx(e)$ satisfying Assumption~\ref{ass:reinforcing}. The recursion along $e$ amplifies if and only if $G(e)>\alpha\,w_R(e)$ and attenuates if and only if $G(e)<\alpha\,w_R(e)$. In particular, a learner direction with $w_R(e)=0$ amplifies under any positive mediated effect.
\end{corollary}
The corollary follows from Theorem~\ref{thm:boundaries}(b) with $G_I=a(e)$: the correction budget along $e$ is $\alpha w_R(e)$, so weak curvature permits less reinforcing feedback and zero curvature supplies no gradient correction. It concerns the learner coordinate only. It does not establish the conditions of Proposition~\ref{prop:visibility}(i), which also require the growing joint mode to be blind and a decaying mode to be visible, and $w_R(e)$ is not the relative visibility $\varepsilon$ of part~(ii), which refers to the whole joint mode.

\paragraph{Proof of Proposition~\ref{prop:visibility}.}
Write $u_t=c_\star\lambda_\star^tv_\star+c_2\lambda_2^tv_2+q_t$, where $c_\star,c_2\neq0$ and $\|q_t\|=o(|\lambda_2|^t)$ because every remaining eigenvalue has modulus below $|\lambda_2|$ (Jordan factors grow only polynomially).

\emph{(i)} Since $W_R\succeq0$ and $v_\star^\top W_Rv_\star=0$, we have $W_Rv_\star=0$. Hence
\[
R^\ast-R_t=\tfrac12(c_2\lambda_2^tv_2+q_t)^\top W_R(c_2\lambda_2^tv_2+q_t)=\tfrac12c_2^2\,(v_2^\top W_Rv_2)\,\lambda_2^{2t}(1+o(1)).
\]
The reported loss is eventually positive and its ratio over $K$ rounds tends to $\lambda_2^{2K}<1$, so $R_{t+K}>R_t$ eventually. The dominant-mode argument of Appendix~\ref{app:performance-growth} gives $P_{t+K}<P_t$ eventually.

\emph{(ii)} The trajectory does not depend on the readouts, so $L^R_t=A_t+\varepsilon L_t$, where $A_t=\tfrac12u_t^\top W_R^0u_t\to0$ by (i) and $L_t=L_\star\lambda_\star^{2t}(1+o(1))$ with $L_\star=\tfrac12c_\star^2v_\star^\top W_Pv_\star>0$. Let $D_t=L^R_t-\min_{s\le t}L^R_s$ and $\tau_0=\sup_t\{A_t-\min_{s\le t}A_s\}<\infty$, so the assumption is $\tau>\tau_0$. Since $L^R_s\ge A_s$,
\[
D_t\le\bigl(A_t-\min_{s\le t}A_s\bigr)+\varepsilon L_t\le\tau_0+\varepsilon L_t .
\]
For fixed $t_1$, $\varepsilon\max_{s\le t_1}L_s<\tau-\tau_0$ for small $\varepsilon$, so $t_{\rm det}\to\infty$ as $\varepsilon\to0$; detection occurs because $L_t\to\infty$. At $t=t_{\rm det}$, $\tau\le D_t\le(A_t-\min_{s\le t}A_s)+\varepsilon L_t$, and the bracket tends to zero as $t\to\infty$, which gives the lower bound. At $t=t_{\rm det}-1$, $D_t<\tau$, so for $s'=\lfloor t/2\rfloor$,
\[
\varepsilon L_t\le L^R_t<\tau+\min_{s\le t}L^R_s\le\tau+A_{s'}+\varepsilon L_{s'} .
\]
Here $A_{s'}\to0$ and $\varepsilon L_{s'}=O\bigl((\varepsilon L_t)^{1/2}\varepsilon^{1/2}\bigr)\to0$, so $\varepsilon L_{t_{\rm det}-1}\le\tau(1+o(1))$. Multiplying by $L_{t_{\rm det}}/L_{t_{\rm det}-1}\to\lambda_\star^2$ gives the upper bound. Finally, $\varepsilon L_\star\lambda_\star^{2t_{\rm det}}\in[\tau,\lambda_\star^2\tau](1+o(1))$ gives the expression for $t_{\rm det}$.

Numerically, at the running example of Section~\ref{sec:boundaries} with $W_P=e_xe_x^\top$ and $W_R^0$ the orthogonal projector that annihilates $v_\star$, the ratio $\varepsilon L_{t_{\rm det}}/\tau$ lies in $[1.02,1.22]$ for $\varepsilon\in[10^{-10},10^{-4}]$ and $\tau\in\{0.05,0.2\}$, within the predicted interval $[1,\lambda_\star^2]=[1,1.241]$, and $t_{\rm det}$ increases by about $21$ rounds per factor $10^{-2}$ in $\varepsilon$, matching $\log 100/(2\log1.114)\approx21.3$.

\subsection{Noise}
\label{app:noise}
With additive noise, $u_{t+1}=Ju_t+e_{t+1}$ with independent centered $e_t$ of covariance $Q$, the mean follows $J$ and the covariance follows $\Sigma_{t+1}=J\Sigma_tJ^\top+Q$. The mean and the covariance stay bounded exactly when $\varrho(J)<1$ (for $Q\succ0$), so the boundaries of Theorem~\ref{thm:boundaries} are unchanged, although the protected loss then settles at a positive level rather than zero. For $u_{t+1}=J_tu_t$ with identically distributed, independent random matrices $J_t$ of mean $\bar J$, independent of $u_0$, define the second moment $M_t=\mathbb E[u_tu_t^\top]$. Then $\operatorname{vec}M_{t+1}=\mathbb E[J_t\otimes J_t]\operatorname{vec}M_t$, and mean-square stability requires $\varrho(\mathbb E[J_t\otimes J_t])<1$. Mean-square stability implies stability of the mean, since $\mathbb E[u_t]\mathbb E[u_t]^\top\preceq M_t$, so the mean-square stable region is contained in the stable region of the mean map $\bar J$.

\section{Complete criteria for signed coefficients}
\label{app:full}

\subsection{Model, notation, and ordered matrix}
The canonical effective states satisfy
\begin{equation}
x'=ax+\delta d+\chi z,\qquad
d'=\phi d+\mu x',\qquad
z'=\omega z+\eta(\kappa x'+\xi d').
\label{eq:app-model}
\end{equation}
Here \(x\) is the learner coordinate, \(d\) is a signed coordinate of the defect carried by the inherited artifact, measured from a clean reference artifact, and \(z\) is the environment coordinate. The defect's subsequent effect can be corrected, compensated for, or amplified. In a centered affine model, these coordinates measure deviations from the fixed point.
We allow signed \(a,\delta,\chi,\mu,\kappa,\xi,\phi,\omega\), with
\(|\phi|,|\omega|<1\) and \(\eta\ge0\).
A normalized environment sensitivity additionally has \(\eta\le1\).
We write \(\varrho(J)\) for the spectral radius and define
\begin{equation}
\begin{aligned}
B_D&=\delta\mu,& B_E&=\chi\eta\kappa,& B_\times&=\chi\eta\xi\mu,\\
G_D&=\frac{B_D}{1-\phi},&
G_E&=\frac{B_E}{1-\omega},&
G_\times&=\frac{B_\times}{(1-\phi)(1-\omega)},\\
G_I&:=a,&
\Delta&=1-G_I-G_D-G_E-G_\times.
\end{aligned}
\label{eq:app-gains}
\end{equation}
The appendix keeps \(a\) in primitive recursions, matrices, characteristic polynomials, and primitive derivatives. The carry-over is \(G_I=a\); \(1-G_I\) measures intrinsic correction when \(0\le a<1\). The jointly mediated effect \(G_\times\), which requires direct coupling, is distinct from the joint path family \(\Pi^{(DE)}\), which also contains learner-mediated interaction.
Substituting the first equation into the second yields
\(d'=\mu ax+(\phi+\mu\delta)d+\mu\chi z\).
Substituting both into the third gives \(u'=J_Fu\), where
\begin{equation}
J_F=
\begin{pmatrix}
a&\delta&\chi\\
\mu a&\phi+\mu\delta&\mu\chi\\
\eta a(\kappa+\xi\mu)&
\eta[\kappa\delta+\xi(\phi+\mu\delta)]&
\omega+\eta\chi(\kappa+\xi\mu)
\end{pmatrix}.
\label{eq:app-full}
\end{equation}
One can also factor \(J_F=LR\), with
\begin{equation}
L=\begin{pmatrix}
1&0&0\\ \mu&1&0\\ \eta(\kappa+\xi\mu)&\eta\xi&1
\end{pmatrix},\qquad
R=\begin{pmatrix}a&\delta&\chi\\0&\phi&0\\0&0&\omega\end{pmatrix}.
\label{eq:app-factor}
\end{equation}
This factorization proves \(\det J_F=a\phi\omega\), independently of the coupling coefficients. It does not imply that coupling leaves the spectrum fixed: it changes the other characteristic coefficients.

\subsection{Exact characteristic polynomial and modal equation}
\begin{proposition}[Characteristic polynomial]\label{prop:app-poly}
The characteristic polynomial is
\begin{equation}
\begin{aligned}
p_F(\lambda)
={}&(\lambda-a)(\lambda-\phi)(\lambda-\omega)
-B_D\lambda(\lambda-\omega)\\
&-B_E\lambda(\lambda-\phi)-B_\times\lambda^2\\
={}&\lambda^3-s_1\lambda^2+s_2\lambda-s_3,
\end{aligned}
\label{eq:app-poly}
\end{equation}
where
\begin{equation}
\begin{aligned}
s_1&=a+\phi+\omega+B_D+B_E+B_\times,\\
s_2&=a(\phi+\omega)+\phi\omega+B_D\omega+B_E\phi,\\
s_3&=a\phi\omega.
\end{aligned}
\label{eq:app-s}
\end{equation}
\end{proposition}
\begin{proof}
The modal equations before eliminating intermediate states are
\[
(\lambda-a)x-\delta d-\chi z=0,\quad
-\mu\lambda x+(\lambda-\phi)d=0,\quad
-\eta\kappa\lambda x-\eta\xi\lambda d+(\lambda-\omega)z=0.
\]
Their matrix \(M(\lambda)\) is obtained from \(\lambda I-J_F\) by multiplying on the left by
\[
T=\begin{pmatrix}1&0&0\\-\mu&1&0\\-\eta\kappa&-\eta\xi&1\end{pmatrix},
\qquad \det T=1.
\]
Thus \(\det M(\lambda)=\det(\lambda I-J_F)\). Expanding the first row of \(M\) gives \eqref{eq:app-poly}; collecting powers gives \eqref{eq:app-s}.
\end{proof}
When \(x\ne0\) and \(\lambda\ne\phi,\omega\), elimination instead yields
\begin{equation}
d=\frac{\mu\lambda}{\lambda-\phi}x,\qquad
z=\frac{\eta\lambda}{\lambda-\omega}
\left(\kappa+\frac{\xi\mu\lambda}{\lambda-\phi}\right)x
\label{eq:app-modes}
\end{equation}
and
\begin{equation}
\lambda=a+\frac{B_D\lambda}{\lambda-\phi}
+\frac{B_E\lambda}{\lambda-\omega}
+\frac{B_\times\lambda^2}{(\lambda-\phi)(\lambda-\omega)}.
\label{eq:app-return}
\end{equation}
At a pole, or for a mode invisible to \(x\), use the polynomial rather than dividing. In particular,
\begin{equation}
p_F(1)=(1-\phi)(1-\omega)\Delta.
\label{eq:app-det}
\end{equation}
This is the algebraic origin of the positive-unit-root condition on the slack.

\subsection{Complete Schur region}
\begin{theorem}[Full signed Schur criterion]\label{thm:app-jury}
All eigenvalues of \(J_F\) lie strictly inside the unit disk if and only if
\begin{equation}
\begin{aligned}
|s_3|&<1,\\
1-s_1+s_2-s_3&>0,\\
1+s_1+s_2+s_3&>0,\\
1-s_2+s_1s_3-s_3^2&>0 .
\end{aligned}
\label{eq:app-jury}
\end{equation}
\end{theorem}
\begin{proof}
For a real monic polynomial, the Schur reduction removes its last coefficient: when that coefficient has modulus below one, stability is equivalent to stability of the degree-reduced polynomial obtained from the polynomial and its reciprocal. For
\(p(\lambda)=\lambda^3-s_1\lambda^2+s_2\lambda-s_3\),
the reciprocal polynomial is
\(p^\#(\lambda)=1-s_1\lambda+s_2\lambda^2-s_3\lambda^3\).
The reduced polynomial is
\[
q(\lambda)=\frac{p(\lambda)+s_3p^\#(\lambda)}{\lambda}
=C_0\lambda^2+C_1\lambda+C_2,
\]
where
\[
C_0=1-s_3^2>0,\qquad C_1=-s_1+s_2s_3,\qquad C_2=s_2-s_1s_3.
\]
For completeness, the Schur reduction follows from Rouch\'e's theorem. On the unit circle a real polynomial and its reciprocal have the same modulus. If \(p\) is stable and \(|s_3|<1\), then \(p+s_3p^\#=\lambda q\) has the same three interior roots as \(p\), counted with multiplicity, so \(q\) has two. Conversely,
\[
p(\lambda)=\frac{\lambda q(\lambda)-s_3q^\#(\lambda)}{1-s_3^2},
\qquad q^\#(\lambda)=\lambda^2q(1/\lambda).
\]
If \(q\) is stable, the same circle comparison shows that \(p\) has the three interior roots of \(\lambda q\). Necessity of \(|s_3|<1\) follows from the product of the roots. This proves the reduction used here.

The real quadratic criterion is
\(C_0-C_2>0\) and \(C_0+C_2\pm C_1>0\).
Indeed, their last two inequalities imply \(C_0+C_2>0\), so together these are the usual \(|C_2|<C_0\) and endpoint inequalities. Here
\[
\begin{aligned}
C_0-C_2&=1-s_2+s_1s_3-s_3^2,\\
C_0+C_2+C_1&=(1+s_3)(1-s_1+s_2-s_3),\\
C_0+C_2-C_1&=(1-s_3)(1+s_1+s_2+s_3).
\end{aligned}
\]
Both multipliers \(1\pm s_3\) are positive, giving the stated conditions.
\end{proof}
The second inequality is \(p_F(1)>0\), and the third is \(-p_F(-1)>0\). The fourth contains the remaining complex-mode constraint. Hence a positive \(\Delta\) alone does not establish full signed stability.

At a regular positive-unit-root crossing, \(p_F(1)=0\), \(p'_F(1)\ne0\), and all other roots lie strictly inside the disk. For a scan \(s\mapsto\gamma(s)\), transversality is
\[
\lambda_\star'(s_c)=-\frac{\partial_s p_F(1;s_c)}{p'_F(1;s_c)}\ne0.
\]
Locally, \(p_F(1)=(1-\lambda_\star)\prod_{j\ne\star}(1-\lambda_j)\), and the last product is positive: real stable roots give positive factors and complex pairs give squared moduli. Thus positive \(\Delta\) identifies the stable side in this regular neighborhood. This conclusion is local and does not discard the other Schur inequalities elsewhere.

\subsection{Why the nonnegative special case is exact}
\begin{proposition}[Nonnegative coefficients]\label{prop:app-positive}
For nonnegative primitive coefficients and \(\phi,\omega<1\),
\[
\varrho(J_F)<1,\ =1,\ >1
\quad\Longleftrightarrow\quad
G_I+G_D+G_E+G_\times<1,\ =1,\ >1,
\]
respectively.
\end{proposition}
\begin{proof}
For real \(\lambda\ge1\), the right-hand side \(f(\lambda)\) of \eqref{eq:app-return} is nonincreasing: each factor \(\lambda/(\lambda-\phi)\) and \(\lambda/(\lambda-\omega)\) is nonincreasing. Moreover, \(p_F(\lambda)=(\lambda-\phi)(\lambda-\omega)[\lambda-f(\lambda)]\) on this interval. If \(f(1)<1\), there is no real root at least one. A nonnegative matrix has its spectral radius as a nonnegative real eigenvalue, so the radius is below one. If \(f(1)=1\), one is an eigenvalue and no larger real root exists. If \(f(1)>1\), continuity and \(\lambda-f(\lambda)\to\infty\) give a root above one.
\end{proof}
This proof does not require irreducibility. Single-mechanism analogues follow from their own modal equations. Lemma~\ref{lem:sign} and Proposition~\ref{prop:effective-return} extend the result to the reinforcing regime, to vector-valued blocks, and to other within-round orders.

\section{Single-mechanism Schur regions}
\label{app:restricted}
The single-mechanism recursions keep only their own primitive arrows before forming each round:
\begin{equation}
J_I=[a],\qquad
J_D=\begin{pmatrix}a&\delta\\\mu a&\phi+\mu\delta\end{pmatrix},\qquad
J_E=\begin{pmatrix}a&\chi\\\eta\kappa a&\omega+\eta\kappa\chi\end{pmatrix}.
\label{eq:app-restricted}
\end{equation}
The learner-only criterion is \(|a|<1\). The remaining characteristic polynomials are
\begin{equation}
\begin{aligned}
p_D(\lambda)&=\lambda^2-(a+\phi+B_D)\lambda+a\phi,\\
p_E(\lambda)&=\lambda^2-(a+\omega+B_E)\lambda+a\omega.
\end{aligned}
\label{eq:app-restricted-polys}
\end{equation}

\begin{proposition}[Exact single-mechanism regions]
The defect-only recursion is Schur stable if and only if
\begin{equation}
(1-a)(1-\phi)-B_D>0,\qquad
(1+a)(1+\phi)+B_D>0,\qquad |a\phi|<1.
\label{eq:app-defect-schur}
\end{equation}
The environment-only recursion is Schur stable if and only if
\begin{equation}
(1-a)(1-\omega)-B_E>0,\qquad
(1+a)(1+\omega)+B_E>0,\qquad |a\omega|<1.
\label{eq:app-env-schur}
\end{equation}
\end{proposition}
\begin{proof}
For a real monic quadratic \(\lambda^2+C_1\lambda+C_2\), apply
\(|C_2|<1\), \(1+C_1+C_2>0\), and \(1-C_1+C_2>0\), then substitute \eqref{eq:app-restricted-polys}.
\end{proof}
The first inequality in each case gives the \(+1\) boundary; the second gives the \(-1\) boundary. For example, at fixed \(a,\phi\) with \(|a\phi|<1\), the allowable defect-route product is
\[
-(1+a)(1+\phi)<B_D<(1-a)(1-\phi).
\]
A negative defect-mediated effect can move the system away from a positive-root crossing, but a sufficiently negative one violates the lower bound and generates alternating overshoot. The same explanation applies to \(B_E\).

\section{The negative unit-root transition family}
\label{app:minus}
Define the signed mediated effects at the negative unit root,
\begin{equation}
G_D^{(-)}=\frac{B_D}{1+\phi},\qquad
G_E^{(-)}=\frac{B_E}{1+\omega},\qquad
G_\times^{(-)}=\frac{B_\times}{(1+\phi)(1+\omega)}.
\label{eq:app-minus-gains}
\end{equation}
Substitution of \(\lambda=-1\) into \eqref{eq:app-return} gives a positive factor \(1/(1+\phi)\) for \(\lambda/(\lambda-\phi)\), and likewise for \(\omega\). The four negative-unit-root conditions are therefore
\begin{equation}
\begin{aligned}
G_I&=-1,& G_I+G_D^{(-)}&=-1,& G_I+G_E^{(-)}&=-1,\\
G_I+G_D^{(-)}+G_E^{(-)}+G_\times^{(-)}&=-1 .
\end{aligned}
\label{eq:app-minus-family}
\end{equation}
For the full system the exact identity is
\begin{equation}
-p_F(-1)=(1+\phi)(1+\omega)
[1+G_I+G_D^{(-)}+G_E^{(-)}+G_\times^{(-)}].
\label{eq:app-minus-det}
\end{equation}
At these parameter surfaces the states can alternate in sign from one round to the next. As before, a stability crossing additionally needs a simple root, transversality, and the other eigenvalues inside the disk.

The denominators also describe how contributions accumulate across rounds. At the positive unit root retention adds as \(1+\phi+\phi^2+\cdots\); at the negative unit root the relevant sum is \(1-\phi+\phi^2-\cdots=(1+\phi)^{-1}\). Thus the two types of transition probe different temporal patterns of recursive feedback. For a single visible negative dominant eigenvalue, squaring \(x_t\) removes its sign alternation, so the scalar quadratic performance ratio can still converge. A dominant complex pair presents a different issue.

\section{Complex-mode transitions}
\label{app:complex}
A real cubic can also have a pair \(e^{\pm i\vartheta}\), \(0<\vartheta<\pi\), on the unit circle and a third real root \(r\) inside it. At such a boundary,
\[
p_F(\lambda)=(\lambda-r)(\lambda^2-2\cos\vartheta\,\lambda+1).
\]
Matching coefficients with \eqref{eq:app-s} gives
\begin{equation}
r=s_3,\qquad
2\cos\vartheta=s_1-s_3,\qquad
s_2=1+s_3(s_1-s_3).
\label{eq:app-complex}
\end{equation}
Thus a nonreal unit-circle pair with the third root stable is characterized by
\begin{equation}
1-s_2+s_1s_3-s_3^2=0,\qquad
|s_3|<1,\qquad |s_1-s_3|<2.
\label{eq:app-complex-surface}
\end{equation}
Conversely these conditions give the factorization above with \(0<\vartheta<\pi\), so they also suffice for the specified root configuration. Crossing requires a transverse change in the pair's modulus. At this surface \(p_F(1)=(1-r)(2-2\cos\vartheta)>0\) and \(-p_F(-1)=(1+r)(2+2\cos\vartheta)>0\): both real unit-root conditions can remain strictly satisfied.

If the dominant pair has modulus \(R\), a visible learner component typically has the form
\[
x_t=R^t\{q_1\cos(t\vartheta)+q_2\sin(t\vartheta)\}+o(R^t).
\]
Its square contains an oscillating multiplier, so \(x_{t+K}^2/x_t^2\) need not converge, and its denominator can approach zero on subsequences. The envelope can grow when \(R>1\) while individual windows fluctuate. Windowed quadratic losses, cycle averages, or envelope rates may be suitable readouts, but require an explicit observability and averaging argument. They are not covered by the simple real-mode theorem in the main text.

\section{Retention thresholds and comparative statics}
\label{app:carryover}

\subsection{Retention thresholds}
Put \(\bar\phi=1-\phi>0\), \(\bar\omega=1-\omega>0\). The common positive-unit-root slack is
\begin{equation}
\Delta=1-G_I-\frac{\delta\mu}{\bar\phi}
-\frac{\chi\eta\kappa}{\bar\omega}-\frac{\chi\eta\xi\mu}{\bar\phi\bar\omega}.
\label{eq:app-slack}
\end{equation}
Multiplying this equation by \(\bar\phi\), holding \(\omega\) fixed, and solving for \(\phi\) gives
\begin{equation}
\phi_c=1-\frac{\mu[\delta+\chi\eta\xi/(1-\omega)]}
{1-G_I-\chi\eta\kappa/(1-\omega)}.
\label{eq:app-phi}
\end{equation}
Multiplying by \(\bar\omega\), holding \(\phi\) fixed, gives
\begin{equation}
\omega_c=1-\frac{\chi\eta[\kappa+\xi\mu/(1-\phi)]}
{1-G_I-\delta\mu/(1-\phi)}.
\label{eq:app-omega}
\end{equation}
Each expression requires its denominator to be nonzero and its candidate threshold to lie in \((-1,1)\), or in \([0,1)\) for the nonnegative example. At a zero denominator, the undivided equation determines whether no threshold exists or the scan is degenerate. The boundary qualifications in Appendix~\ref{app:full} apply. With signed coefficients the direction depends on the sum of signed mediated effects in the numerator.

\subsection{Reciprocal thresholds and their proof}
\begin{proposition}[Reciprocal threshold shifts]\label{prop:thresholds}
Let \(b=\mu/(1-\phi)\) and \(r=\eta/(1-\omega)\). Where denominators and single-mechanism thresholds are nonzero, the sensitivity thresholds of the environment-only and full recursions, \(\eta_c^E\) and \(\eta_c^F\), and the transmission thresholds of the defect-only and full recursions, \(b_c^D\) and \(b_c^F\), satisfy
\begin{gather*}
\eta_c^E=\frac{(1-\omega)(1-G_I)}{\chi\kappa},\qquad
\frac{\eta_c^F}{\eta_c^E}=\Bigl(1-\frac{G_D}{1-G_I}\Bigr)\frac{\kappa}{\kappa+\xi b},\\
b_c^D=\frac{1-G_I}{\delta},\qquad
\frac{b_c^F}{b_c^D}=\Bigl(1-\frac{G_E}{1-G_I}\Bigr)\frac{\delta}{\delta+\chi r\xi}.
\end{gather*}
Suppose the primitive coefficients are nonnegative and \(1-G_I>0\). If \(\chi\kappa>0\) and \(G_D<1-G_I\), then \(\eta_c^E,\eta_c^F>0\) and \(\eta_c^F/\eta_c^E\in(0,1]\); if \(\delta>0\) and \(G_E<1-G_I\), then \(b_c^D,b_c^F>0\) and \(b_c^F/b_c^D\in(0,1]\).
\end{proposition}
\begin{proof}[Derivation]
Set \(b=\mu/\bar\phi\), \(r=\eta/\bar\omega\). Then
\begin{equation}
\Delta=1-G_I-\delta b-\chi r\kappa-\chi r\xi b
       =1-G_I-\delta b-\chi r(\kappa+\xi b).
\label{eq:app-br}
\end{equation}
Holding \(b\) fixed gives
\begin{equation}
\eta_c^F=\frac{\bar\omega(1-G_I-G_D)}{\chi(\kappa+\xi b)},\qquad
\eta_c^E=\frac{\bar\omega(1-G_I)}{\chi\kappa},\qquad
\frac{\eta_c^F}{\eta_c^E}
=\left(1-\frac{G_D}{1-G_I}\right)\frac{\kappa}{\kappa+\xi b}.
\label{eq:app-rho}
\end{equation}
Holding \(r\) fixed instead gives
\begin{equation}
b_c^F=\frac{1-G_I-G_E}{\delta+\chi r\xi},\qquad
b_c^D=\frac{1-G_I}{\delta},\qquad
\frac{b_c^F}{b_c^D}
=\left(1-\frac{G_E}{1-G_I}\right)\frac{\delta}{\delta+\chi r\xi}.
\label{eq:app-b}
\end{equation}
These follow by solving the affine equations and dividing. Ratio formulas additionally require the single-mechanism threshold to be nonzero, in particular \(1-G_I\ne0\). The quantities
\(\kappa+\xi b\) and \(\delta+\chi r\xi\)
are the effective environmental input and the effective feedback of the inherited defect. Each comparison thus has a baseline displacement and a change to the feedback per unit of the scanned mechanism.
\end{proof}

For nonnegative primitives, \(1-G_I>0\), positive denominators, and \(G_D,G_E<1-G_I\) for the relevant scan, the ratio factors are in \((0,1]\). A factor is strictly below one when the corresponding baseline contribution or cross-route is positive. This proves the monotone threshold comparison without incorrectly extending it to all signed coefficients.

Solving for the explicit coupling yields
\begin{equation}
\xi_c=\frac{\bar\phi\bar\omega(1-G_I-G_D-G_E)}{\chi\eta\mu},
\qquad \chi\eta\mu\ne0.
\label{eq:app-xi}
\end{equation}
The single-mechanism recursions in \eqref{eq:app-restricted} do not depend on \(\xi\). If \(\chi\eta\mu=0\), the positive-unit-root slack is insensitive to this scan and the division is undefined.

For the environment sensitivity, \(\Delta(\eta)=\Delta_0-\eta C_\eta\), where
\(\Delta_0=1-G_I-G_D\) and \(C_\eta=\chi(\kappa+\xi b)/\bar\omega\).
If \(C_\eta>0\), the crossing is at \(\Delta_0/C_\eta\), with nonpositive initial slack when that value is nonpositive. A value in \((0,1]\) is reachable for a normalized sensitivity, while one above one is not. If \(C_\eta<0\), increasing the sensitivity raises the slack; a reachable positive root then describes the reverse orientation. If \(C_\eta=0\), all points in the scan have the same slack. The complete signed conditions determine whether other crossings intervene.

\subsection{All primitive derivatives}
For this primitive comparative-static calculation, substitute \(G_I=a\) in \eqref{eq:app-slack} and differentiate with respect to the primitive arrows. This gives
\begin{align}
\partial_a\Delta&=-1,\nonumber\\
\partial_\delta\Delta&=-\frac{\mu}{\bar\phi},&
\partial_\mu\Delta&=-\frac{\delta}{\bar\phi}-\frac{\chi\eta\xi}{\bar\phi\bar\omega},\nonumber\\
\partial_\phi\Delta&=-\frac{\mu}{\bar\phi^2}
\left(\delta+\frac{\chi\eta\xi}{\bar\omega}\right),&
\partial_\omega\Delta&=-\frac{\chi\eta}{\bar\omega^2}
\left(\kappa+\frac{\xi\mu}{\bar\phi}\right),\nonumber\\
\partial_\chi\Delta&=-\frac{\eta}{\bar\omega}\left(\kappa+\frac{\xi\mu}{\bar\phi}\right),&
\partial_\eta\Delta&=-\frac{\chi}{\bar\omega}\left(\kappa+\frac{\xi\mu}{\bar\phi}\right),\nonumber\\
\partial_\kappa\Delta&=-\frac{\chi\eta}{\bar\omega},&
\partial_\xi\Delta&=-\frac{\chi\eta\mu}{\bar\phi\bar\omega}.
\label{eq:app-derivatives}
\end{align}
They are nonpositive for nonnegative primitives and strictly negative when their indicated numerator is positive. In the signed case their directions depend on the arrows. In particular, \(\mu,\phi\) affect \(G_D\) and \(G_\times\); \(\delta\) affects \(G_D\) alone; \(\kappa\) affects \(G_E\) alone; and \(\chi,\eta,\omega\) are shared by \(G_E\) and \(G_\times\). These are derivatives of the unit-root slack. A spectral-radius derivative in a signed system requires separate eigenvalue information. If \(\Delta(\gamma_c(q),q)=0\) with a nonzero derivative in the scanned coordinate, the corresponding threshold derivative follows from implicit differentiation.

\section{Learner-mediated interaction, direct coupling, and compensation}
\label{app:compensation}

\subsection{Amplification by learner-mediated interaction or direct coupling}
In the nonnegative region, Proposition~\ref{prop:app-positive} and the single-mechanism criteria establish the two main-text constructions exactly. With \(G_\times=0\), the inequalities
\[
G_D<1-G_I,\qquad G_E<1-G_I,\qquad G_D+G_E>1-G_I
\]
give attenuating single-mechanism recursions and an amplifying full recursion through learner-mediated interaction. If instead
\[
G_D<1-G_I,\quad G_E<1-G_I,\quad
G_D+G_E<1-G_I<G_D+G_E+G_\times,
\]
the recursion without direct coupling attenuates, and the direct coupling makes the full recursion amplify. In signed regions the same inequalities must be supplemented by the remaining Schur conditions; equality is a unit-root point, not strict instability.

For the parameter vector
\[
(a,\phi,\omega,\delta,\mu,\chi,\eta,\kappa,\xi)
=(.4,.2,.3,.6,.7,.4,.5,.8,0),
\]
the mediated effects are
\(G_D=.525\), \(G_E=.228571\ldots\), \(G_\times=0\).
The single-mechanism radii are approximately \(0.93438,0.68475\), while the full radius is \(1.12842\). Thus direct coupling is unnecessary for joint amplification.

For the parameter vector
\[
(a,\phi,\omega,\delta,\mu,\chi,\eta,\kappa,\xi)
=(.4,.2,.3,.4,.5,.4,.5,.7,1),
\]
the mediated effects are
\(G_D=.25\), \(G_E=.20\), \(G_\times=.178571\ldots\).
The single-mechanism values of \(\varrho(J)\) are \(0.68284,0.65749\), and the full value is \(1.02266\). Here \(G_D+G_E=.45<1-G_I=.60\); the direct coupling causes the crossing. These numerical examples exhibit the algebraic mechanisms rather than establish general monotonicity.

\begin{figure}[h]
\centering
\includegraphics[width=0.6\linewidth]{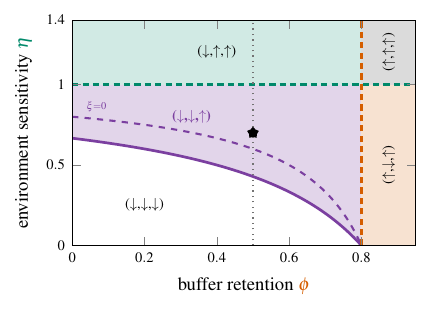}
\caption{\textbf{Regimes of the running example.} Parameters as in the running example ($a=\delta=\chi=\kappa=\xi=\omega=0.5$, $\mu=0.2$) except $\phi$ and $\eta$. Labels give the verdicts of the learner--defect, learner--environment, and full recursions ($\downarrow$: attenuating, $\uparrow$: amplifying). Boundaries: $G_I+G_D=1$ (orange), $G_I+G_E=1$ (green), and $G_I+G_D+G_E+\Gx=1$ (purple; solid $\xi=0.5$, dashed $\xi=0$). In the purple region both single-mechanism recursions attenuate while the full recursion amplifies; with nonnegative coefficients the full recursion never attenuates where a single-mechanism recursion amplifies. Along the dotted line $\phi=0.5$, the full recursion crosses one at $\eta=0.60$ without direct coupling and at $\eta=0.43$ with $\xi=0.5$, against $\eta=1$ for the environment-only recursion (Proposition~\ref{prop:thresholds}); $\star$ marks the running example.}
\label{fig:regimes}
\end{figure}

Figure~\ref{fig:regimes} shows the running example of Section~\ref{sec:boundaries} over two design parameters, buffer retention $\phi$ and environment sensitivity $\eta$. Increasing retention lengthens the artifact's effective horizon $1/(1-\phi)$, raises $G_D$, and uses more of the budget, so the full boundary falls; at $\phi=0.8$ the budget is exhausted by the defect route alone. Changing $\xi$ from $0$ to $0.5$ moves only the full boundary.

\subsection{Compensation in the signed model}
Compensation means that at least one of \(\varrho(J_D),\varrho(J_E)\) exceeds one while \(\varrho(J_F)<1\). Exact conditions are obtained by combining a violated single-mechanism Schur condition in Appendix~\ref{app:restricted} with all four strict full conditions in \eqref{eq:app-jury}. A compensating signed mediated effect in the positive-unit-root condition alone is insufficient to establish it.

A concrete family fixes
\[
a=.8,\quad \phi=.3,\quad\omega=.4,\quad
\mu=.5,\quad\chi=.4,\quad\eta=.5,\quad\kappa=.8,\quad\xi=0
\]
and varies \(\delta\). Here
\[
s_1=1.66+.5\delta,\qquad
s_2=.728+.2\delta,\qquad s_3=.096.
\]
The full Schur inequalities reduce to
\[
-.028-.3\delta>0,\quad
3.484+.7\delta>0,\quad
.422144-.152\delta>0,\quad .096<1.
\]
Their intersection is exactly
\begin{equation}
-\frac{871}{175}<\delta<-\frac{7}{75}.
\label{eq:app-comp-interval}
\end{equation}
The environment-only recursion amplifies throughout this family, since
\((1-a)(1-\omega)-B_E=.12-.16=-.04<0\).
For example at \(\delta=-.2\), its radius is \(1.05736\), the defect-only radius is \(0.6\), and the full radius is \(0.93272\).
The negative defect-mediated effect compensates for the environmental reinforcement. If it becomes too negative, the full \(-1\) inequality eventually fails. Thus compensation is a bounded region of the signed theory, with overshoot beyond it.

\section{Application-level instantiation}
\label{app:application}

\subsection{Continuity with a two-state learner--environment model}
With \(\delta=\mu=\xi=0\), the \(d\) coordinate decouples and the remaining recursion is
\begin{equation}
x'=ax+\chi z,\qquad z'=\omega z+\eta\kappa x'.
\label{eq:app-two-state}
\end{equation}
This retains the learner--environment architecture \(x\to z\to x\); adding \(d\) makes the inherited defect and its route explicit, which a two-state description cannot distinguish. Its subsequent effect depends on the signed dynamics. A specification with \(z'=\omega z+\eta\kappa x\) has a different within-round chronology and therefore a different characteristic polynomial. Architectural continuity should not be read as equality of those two formulas.

\subsection{Low support can weaken correction and hide deterioration}
The following conditional instantiation retains the rare-region explanation without asserting it for every three-state system. Suppose a protected region has mass \(q>0\), its learner error is \(x\), the reported loss has curvature \(w_R=q\bar w\) along it, and an ordinary gradient correction gives
\[
a(q)=1-\alpha q\bar w,\qquad \alpha,\bar w>0,\quad 0<\alpha q\bar w<1.
\]
Assume \(\chi>0,\kappa>0,\omega<1\) are fixed in \eqref{eq:app-two-state}, and the aggregate protected penalty weights this region as
\[
L(x;q)=\frac{q\,w}{2}x^2,\qquad w>0.
\]
Then the positive-unit-root sensitivity threshold is
\begin{equation}
\eta_c(q)=\frac{(1-\omega)\alpha q\bar w}{\chi\kappa}.
\label{eq:app-rare-threshold}
\end{equation}
Lower support weakens ordinary correction and lowers this threshold. At the same time, for fixed \(x\), the aggregate penalty is smaller. Detecting a penalty at least \(\tau>0\) requires
\begin{equation}
|x|\ge\sqrt{\frac{2\tau}{q\,w}}.
\label{eq:app-detect}
\end{equation}
Thus low support can make deterioration both harder to correct and harder to see in an aggregate metric. In the notation of Appendix~\ref{app:visibility}, the aggregate metric has visibility proportional to \(q\) along this direction: the correction budget \(\alpha q\bar w\) is the budget of Corollary~\ref{cor:blind}, and the aggregate weight plays the role of the leakage \(\varepsilon\) in Proposition~\ref{prop:visibility}(ii).

Both statements depend on the displayed application assumptions, including what is held fixed as \(q\) varies. If the route coefficients or the protected evaluation weights also change, those dependencies must be included. This instantiation supplies a concrete interpretation of the generic coefficients.

\section{Supplementary proofs for general propagation and performance}
\label{app:proofs}
This section supplies the general-framework and performance proofs referenced in the main text.

\subsection{State construction}
\label{app:state}
The state must contain what is needed to specify the next recursive update given its random inputs. The learner block includes any optimizer memory, such as momentum, that the next update reads. The artifact is the carrier of the inherited defect: $d_t$ collects every deviation of the artifact from its reference that affects later updates, and if error coordinates alone are insufficient, it includes the additional artifact coordinates needed to determine those updates. We call it a defect because the case of concern is harmful, such as mislabeled pairs, but $d_t$ may also carry deviations that later updates correct. The artifact would persist if the learner were replaced, which separates $d$ from $x$. Blocks may be vector-valued or partly unobserved, but each carried variable must be counted exactly once. In the minimal model, direct coupling runs from $d$ to $z$ only ($Q_z=0$); the general framework allows both directions.

\subsection{Paired trajectories and the finite-horizon derivative}
Fix \(K\) and a realized trajectory \(S_s\) of continuously differentiable round maps \(\Phi_{\gamma,s}\), with any random inputs fixed. Perturb its state at time \(t\) by \(hv\), denote the resulting trajectory by \(\widetilde S_s(h)\), and let
\(\Delta S_s(h)=\widetilde S_s(h)-S_s\).
The chain rule for the \(K\)-fold composition gives
\[
\Delta S_{t+K}(h)
=h\, \Pi_{t,K}v+o(|h|),
\]
where \(\Pi_{t,K}=D\Psi_{t,K}(S_t)=J_{t+K-1}\cdots J_t\) and \(J_s=D\Phi_{\gamma,s}(S_s)\).
This is a fixed-horizon statement. Uniformity over growing horizons requires additional bounds on derivatives and remainder accumulation. For random maps it holds conditionally on a specified sequence of common random inputs whenever the sample maps have the required differentiability. It is not an unconditional statement about mean or mean-square stability.

\subsection{Block derivative and primitive path expansion}
\label{app:primitive-paths}
For an ordered round
\(x'=F(x,d,z)\), \(d'=Q(x',d,z)\), \(z'=E(z,x',d')\),
let \(F_x,F_d,F_z\) denote the first-stage derivatives;
\(Q_x,Q_d,Q_z\) the derivatives with respect to its three displayed inputs;
and \(E_z,E_x,E_d\) the derivatives with respect to its displayed inputs.
The full block derivative is
\begin{equation}
J=
\begin{pmatrix}
F_x&F_d&F_z\\
Q_xF_x&Q_xF_d+Q_d&Q_xF_z+Q_z\\
E_xF_x+E_dQ_xF_x&
E_xF_d+E_d(Q_xF_d+Q_d)&
E_z+E_xF_z+E_d(Q_xF_z+Q_z)
\end{pmatrix}.
\label{eq:app-block}
\end{equation}
The order of these products matters for vector-valued blocks. This formula exhibits both direct and within-round mediated routes.

For \(\mathcal V=\{x,d,z\}\), matrix multiplication first gives
\[
(\Pi_{t,K})_{kl}
=\sum_{i_1,\ldots,i_{K-1}\in\mathcal V}
(J_{t+K-1})_{k i_{K-1}}\cdots(J_t)_{i_1l}.
\]
Expand each block further using \eqref{eq:app-block}. Every resulting product corresponds to a sequence of primitive derivative arrows. Assign its visit set among \(d,z\), including endpoints and intermediate nodes. The visit sets are disjoint and exhaustive, so their four sums equal \(\Pi_{t,K}\) exactly. The construction still holds when signed terms cancel.

In the canonical system the \(z,z\) entry contains \(\eta\xi\mu\chi\), from
\(z_t\to x_{t+1}\to d_{t+1}\to z_{t+1}\).
It belongs to the joint family; simply classifying the composed block as a \(z\to z\) edge would lose this information. Single-mechanism recursions consistent with the path interpretation remove primitive arrows before composition. In particular, selecting the \(x,z\) principal submatrix of \(J_F\) does not remove all folded defect routes.

\subsection{Nonsmooth updates}
Finite state differences can be bounded without differentiability. If the round maps are locally Lipschitz on neighborhoods containing paired trajectories, with constants \(\Lambda_s\), then repeated application gives
\[
\|\Delta S_{t+K}\|\le\left(\prod_{s=t}^{t+K-1}\Lambda_s\right)\|\Delta S_t\|.
\]
A product below one guarantees contraction for those state differences. A product above one is only an upper bound and does not establish realized amplification.

For piecewise smooth selection, a trajectory with positive separation from all selection boundaries over a fixed horizon remains on the same branches under sufficiently small perturbations; the preceding derivative and signed path results then apply on those branches. At a tie or discontinuity, a finite difference may be the appropriate object. A finite uniform Lipschitz bound or a single linear derivative may fail there. One can use componentwise Lipschitz bounds and compose nonnegative bound matrices when such bounds exist, but the resulting path expansion is an expansion of bounds, not an exact signed decomposition of nonlinear output changes.

\subsection{Performance Derivatives at Endpoints and Over a Window}
\label{app:performance-endpoints}

For a differentiable performance functional,
\[
P(\widetilde S_{t+j}(h))-P(S_{t+j})
=h\,DP(S_{t+j})\Pi_{t,j}v+o(|h|),
\qquad \Pi_{t,0}=I.
\]
If $T_K$ is a differentiable function of the $K+1$ readouts,
the difference between the perturbed and unperturbed trend is
\begin{equation}
\delta T_K
=h\sum_{j=0}^{K}
(\partial_jT_K)\,DP(S_{t+j})\Pi_{t,j}v+o(|h|).
\label{eq:app-trend-response}
\end{equation}
Its derivatives are evaluated on the unperturbed window.
The path partition can be substituted into each $\Pi_{t,j}$ to
split this leading term. It does not split the full nonlinear
trend exactly. If $DP$ vanishes at an endpoint, its leading
response may be quadratic instead; the readout then involves
products of propagated components.

\begingroup
\begin{proof}[Proof of Proposition~\ref{prop:general-deterioration}]
By Assumption S, for any fixed $K$,
\[
\widetilde S_{t+K}(h)-S_{t+K}
=h\Pi_{t,K}v+o(|h|).
\]
The local protected-readout assumption gives
\[
L_t(h)=\frac{h^2}{2}v^\top W_tv+o(h^2)
\]
and
\[
L_{t+K}(h)
=\frac{h^2}{2}
v^\top\Pi_{t,K}^\top W_{t+K}\Pi_{t,K}v
+o(h^2).
\]
Since $v^\top W_tv>0$, taking the ratio proves
the ratio limit in Proposition~\ref{prop:general-deterioration}.

Moreover,
\[
\begin{aligned}
&P(\widetilde S_{t+K}(h))-P(\widetilde S_t(h))\\
&=P(S_{t+K})-P(S_t)
-\bigl(L_{t+K}(h)-L_t(h)\bigr).
\end{aligned}
\]
When $P(S_{t+K})=P(S_t)$, this becomes
\[
-\frac{h^2}{2}
v^\top\left(
\Pi_{t,K}^\top W_{t+K}\Pi_{t,K}-W_t
\right)v+o(h^2).
\]
Its sign is negative if $G_P(t,K;v)>1$ and positive if
$G_P(t,K;v)<1$, for sufficiently small nonzero $h$.
The leading term vanishes at $G_P=1$, so no strict sign
conclusion follows.

Finally, when $\Pi_{t,K}v\neq0$, define
$q_s(w):=w^\top W_sw/\|w\|^2$. Then
\[
G_P(t,K;v)
=\frac{\|\Pi_{t,K}v\|^2}{\|v\|^2}
\frac{q_{t+K}(\Pi_{t,K}v)}{q_t(v)}.
\]
Thus, if the normalized protected curvature is preserved
along the propagated direction, the criterion reduces to
ordinary finite-horizon perturbation amplification.
\end{proof}
\endgroup

\subsection{Stationary specialization and time-varying dynamics}
For a continuously differentiable deterministic map with a fixed point \(S_\star\), the usual discrete-time linearization criterion gives local asymptotic stability when \(\varrho(D\Phi(S_\star))<1\) and instability when this radius exceeds one \citep{astrom2008feedback}. Equality alone is inconclusive: near zero, \(s'=s-s^3\) is asymptotically stable whereas \(s'=s+s^3\) is unstable, although both derivatives equal one at zero. The canonical crossing statements specify which eigenvalue crosses and require the remaining modes to be stable.

For nonstationary dynamics, individual Jacobian spectra do not determine product growth. For example, let
\[
M_1=\begin{pmatrix}0.5&2\\0&0.5\end{pmatrix},\qquad
M_2=\begin{pmatrix}0.5&0\\2&0.5\end{pmatrix}.
\]
Both radii equal \(0.5\), but
\[
\varrho(M_2M_1)=\frac94+\sqrt5>1.
\]
Alternating these maps therefore has an expanding mode over successive pairs of rounds. The general framework therefore uses trajectory-dependent products. A constant operator, as in the canonical model, is a stationary specialization; its long-run criterion does not replace the finite-horizon propagation analysis.

\subsection{Dominant-mode performance theorem}
\label{app:performance-growth}
Suppose \(u_t=J^tu_0\), \(J\) has a nonzero simple real eigenvalue \(\lambda_\star\) of strictly greatest modulus, and
\(\ell_\star^\top v_\star=1\).
All other generalized eigenspaces are asymptotically negligible relative to \(|\lambda_\star|^t\): their polynomial Jordan factors are dominated by the strict modulus gap. Consequently,
\[
u_t=c\lambda_\star^t v_\star+o(|\lambda_\star|^t),
\qquad c=\ell_\star^\top u_0.
\]
If \(c\ne0\), \(e_x^\top v_\star\ne0\), and \(L_t=wx_t^2/2\), \(w>0\), then
\begin{equation}
L_t=\frac w2 c^2(e_x^\top v_\star)^2|\lambda_\star|^{2t}(1+o(1)).
\label{eq:app-loss-asymptotic}
\end{equation}
Here $|\lambda_\star|=\varrho(J)$, giving the formulation in Proposition~\ref{thm:performance} directly. In the minimal recursion with $W_P=w\,e_xe_x^\top$, visibility is automatic when $\lambda_\star\notin\{\phi,\omega\}$: if $e_x^\top v_\star=0$, the second and third rows of $J_Fv_\star=\lambda_\star v_\star$ give $(\lambda_\star-\phi)d=0$ and then $(\lambda_\star-\omega)z=0$, so $v_\star=0$. The eigenvalue itself may be negative; its sign is needed in the state expansion but disappears from the quadratic readout. The leading constant is positive, so \(L_t>0\) for all sufficiently large \(t\), and \(L_{t+K}/L_t\to\varrho(J)^{2K}\). Since
\[
P_{t+K}-P_t=L_t\left(1-\frac{L_{t+K}}{L_t}\right),
\]
the endpoint trend is eventually positive below unit modulus and negative above it. At unit modulus the ratio tends to one and does not determine a strict trend; the leading penalty can remain nonzero.

The statement is pointwise in the parameter. Uniformly late conclusions over a parameter region require uniform spectral separation and visibility bounds. The exact finite-window zero of the performance trend may differ from the asymptotic spectral boundary.

For the general exact quadratic penalty \(L_t=u_t^\top W_Pu_t/2\), \(W_P=W_P^\top\succeq0\), replace \(w(e_x^\top v_\star)^2\) by \(v_\star^\top W_Pv_\star\). If this is positive and \(c\ne0\), the same proof applies. If it vanishes, the dominant mode is invisible to the quadratic readout. For a merely local expansion
\(P(0)-P(u)=u^\top W_Pu/2+o(\|u\|^2)\),
the asymptotic proof applies when \(u_t\to0\); on an unstable trajectory it controls performance only while the expansion remains accurate.

\subsection{Trend choice, reported progress, and nonlinear scope}
Taking \(K=1\) in the real-mode result gives eventual strict monotonicity of \(P_t\) away from unit modulus, while allowing any finite transient. Fixed-window endpoint contrasts and ordinary least-squares slopes then have the corresponding sign. For the latter, the slope numerator has the sign of
\[
\sum_{0\le i<j\le K}(j-i)(P_{t+j}-P_{t+i}),
\]
which is positive for a strictly increasing window and negative for a strictly decreasing one. Arbitrary trend statistics, changing windows, or noisy estimates require their own conditions.

The favorable reported-progress condition \(\mathcal T_K(R;t)>0\) is not a property of \(J\) alone: it depends on the readout \(\mathcal R\). Proposition~\ref{prop:visibility} gives readout conditions under which it holds together with protected deterioration.

For an affine recursion \(v'=c_0+Jv\), any fixed point \(\bar v\) gives \(v'-\bar v=J(v-\bar v)\). Such a point exists uniquely when \(I-J\) is invertible; at a unit root existence can fail or cease to be unique. Even an existing attracting point may have poor protected performance. The quadratic readout around that point must therefore be justified separately.

For a differentiable nonlinear map near a fixed point, \(\varrho(J)<1\) gives local asymptotic attraction, but an unstable linear approximation does not describe indefinite growth after leaving its neighborhood. Finally, deterministic mean-map stability does not eliminate stochastic fluctuations. For example, \(X_{t+1}=aX_t+e_{t+1}\) with independent centered noise of variance \(\sigma_e^2>0\) has limiting variance \(\sigma_e^2/(1-a^2)\) when \(|a|<1\). Thus the deterministic vanishing-penalty conclusion should not be transferred to a noisy realized trajectory without an additional noise analysis.

\section{Controlled simulations}
\label{app:sim}

This appendix specifies the two simulation instances of Section~\ref{sec:exp-sim}, derives their coefficients, verifies the conditions under which the results of Sections~\ref{sec:returns} and~\ref{sec:performance} apply, and reports the results summarized in the main text.

\subsection{Setup}
\label{app:sim-setup}

\paragraph{Learner and data.}
A linear predictor with weights $\psi=(\psi_V,\psi_S)$ and prediction $\psi^\top f$ on inputs $f=(f_V,f_S)$ is trained toward $\psi^\ast=(1,0)$. Every sample activates exactly one input, drawn from $\mathcal N(0,1)$; the other input is zero. Label noise is $\sigma\nu$ with $\nu\sim\mathcal N(0,1)$. Self-generated targets are fixed labels: no gradient flows through them. Table~\ref{tab:sim-sources} lists the training sources. In the two-mechanism instance, half of the truthful $S$-weight is moved to the buffer. An unbiased buffer ($d\equiv0$) therefore reproduces the one-mechanism instance at $\varsigma=1.5$.

\begin{table}[h]
\caption{Training sources. All sources except the buffer are redrawn every round ($n=200$ samples each). The buffer holds $n_b=400$ retained items.}
\label{tab:sim-sources}
\centering\small
\begin{tabular}{@{}lllcc@{}}
\toprule
source & input & target & weight (one mech.) & weight (two mech.) \\
\midrule
$V$-true & $(f_V,0)$ & $f_V+\sigma\nu$ & $m_{\rm core}=0.8$ & $0.8$ \\
$S$-true & $(0,f_S)$ & $\sigma\nu$ & $m_{\rm true}=0.4$ & $0.2$ \\
$S$-self & $(0,f_S)$ & $\varsigma\,\psi_{S,t}\,f_S$ & $m_{\rm self}=0.4$ & $0.4$ \\
$S$-env & $(0,f_S)$ & $z_t f_S+\sigma\nu$ & $m_{\rm env}=0.4$ & $0.4$ \\
$S$-buf & retained $(0,f_{S,i})$ & $\hat d_i\,f_{S,i}$ & --- & $m_{\rm buf}=0.2$ \\
\bottomrule
\end{tabular}
\end{table}

\begin{figure}[h]
\centering
\includegraphics[width=\textwidth]{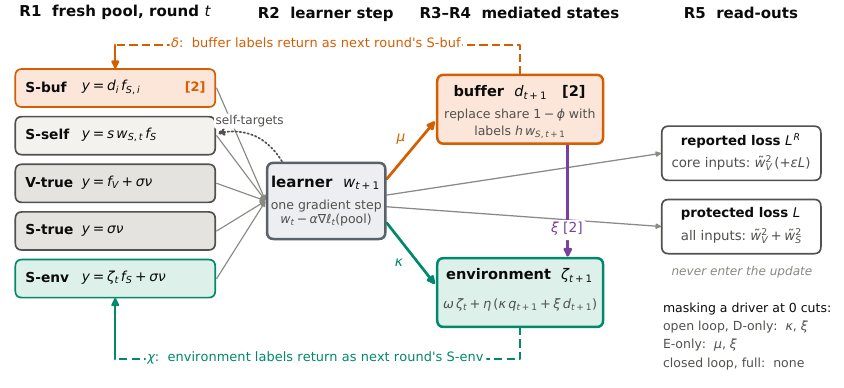}
\caption{One simulation round. The self-target path is internal to the learner and is present in every recursion. The routes through the buffer (entry $\mu$, feedback $\delta$) and the environment (entry $\kappa$, feedback $\chi$), and the direct coupling $\xi$, are the arrows that single-mechanism recursions delete. $[2]$ marks elements present only in the two-mechanism instance. Colors: learner grey, defect route orange, environment route green, both purple. Figure labels: $w$ and $\hat w$ for the weights $\psi$ and their deviation $\tilde\psi$, $\zeta$ for the environment slope $z$ (not the random inputs of Eq.~\eqref{eq:round}), $s$, $h$, $q$ and $d_i$ for $\varsigma$, $b$, $x^E$ and $\hat d_i$, and ``open loop'' and ``closed loop'' for the learner-only and environment-only recursions of the one-mechanism instance.}
\label{fig:sim-schematic}
\end{figure}

\paragraph{One round.} The steps follow the within-round order of Eq.~\eqref{eq:round} (Fig.~\ref{fig:sim-schematic}).
\begin{enumerate}
\item \emph{Learner.} Take one gradient step of size $\alpha=0.5$ on $\sum_k m_k\,\frac{1}{2n_k}\sum_i (\psi^\top f_{k,i}-y_{k,i})^2$, where $k$ runs over the sources of Table~\ref{tab:sim-sources} and $n_k$ is the number of samples of source $k$.
\item \emph{Artifact} (two mechanisms only). Replace a uniformly random subset of $(1-\phi)n_b$ buffer items by new inputs with label slopes $\hat d_i=b\,\psi_{S,t+1}$, computed from the \emph{updated} learner. The buffer's label slope, the inherited defect, is $d_t=\sum_i f_{S,i}^2\hat d_i/\sum_i f_{S,i}^2$.
\item \emph{Environment.} Update $z_{t+1}=\omega z_t+\eta(\kappa\,x^E_{t+1}+\xi\,d_{t+1})$, with driver $x^E_{t+1}=\psi_{S,t+1}$. The one-mechanism instance has $\eta=1$ and $\xi=0$.
\item \emph{Inherit.} Pass on $\psi_{t+1}$, the buffer and $z_{t+1}$ without reset, selection or filtering.
\end{enumerate}

\paragraph{Recursions compared.} A mechanism is removed by pinning its driver at the target value $0$, with every random draw unchanged. This deletes primitive arrows before a round is composed (Section~\ref{sec:regimes}).
\begin{enumerate}
\item \emph{One-mechanism instance.} The learner-only recursion sets $x^E\equiv0$ and realizes $J_I=a$. The environment-only recursion uses $x^E_{t+1}=\psi_{S,t+1}$ and realizes $J_E$.
\item \emph{Two-mechanism instance.}
  \begin{enumerate}
  \item Defect-only ($J_D$): new buffer items are labeled by the learner; $x^E\equiv0$ and $\xi=0$.
  \item Environment-only ($J_E$): new buffer items are labeled by the target ($\hat d_i=0$); $x^E_{t+1}=\psi_{S,t+1}$ and $\xi=0$.
  \item Full ($J_F$): every arrow is active.
  \end{enumerate}
\end{enumerate}
All recursions of an instance share the initial state $\psi_0=\psi^\ast+(1.0,0.3)$, $z_0=0$, $\hat d_i=0$ for every buffer item, and every random draw, including which buffer items are replaced. When $m_{\rm buf}$ is varied (Fig.~\ref{fig:simc-app}c), $m_{\rm true}$ absorbs the change so that $a$ is unchanged.

\begin{table}[h]
\caption{Parameters.}
\label{tab:sim-params}
\centering\small
\begin{tabular}{@{}p{0.33\linewidth}p{0.41\linewidth}p{0.19\linewidth}@{}}
\toprule
parameter & value & note \\
\midrule
step size $\alpha$; steps per round & $0.5$; $1$ & \\
samples per source $n$; buffer size $n_b$ & $200$; $400$ & robustness: $n\in\{50,1000\}$ \\
label noise $\sigma$ & $0.1$ & robustness: $\{0.05,0.3\}$ \\
environment retention $\omega$ & $0.5$ & $0.9$ in App.~\ref{app:simc-transient} \\
buffer retention $\phi$ & $0.5$ & $0.75$ in the retention case \\
sharpening $\varsigma$ & one mech.: $[1,6]$, 21 values; two mech.: $1.5$ & $G_I=0.4+0.2\varsigma$ \\
environment entry $\kappa$ & one mech.: $[-3,3]$; two mech.: $[-1.5,1.5]$; 21 values & \\
environment sensitivity $\eta$ & $1$ on the maps; $[0,1.2]$ in sweeps & not normalized to $\eta\le1$ \\
distillation factor $b$ & $[0,5]$, 21 values & $b=\mu/(1-\phi)$ \\
horizon $T$; trend window & $80$; $5$ rounds & $200$ in App.~\ref{app:simc-detect} \\
seeds & common random numbers \\
twin offset; $\hat\varrho$ window & $10^{-6}$ (relative); rounds $[15,t_{\rm end})$ & \\
divergence cap & $|\tilde\psi_S|\ge10^6$ & run stops; implies $\mathcal T(P)<0$ \\
seed agreement; boundary band & $\ge75\%$; $|\log\varrho(J)|<0.03$ & \\
\bottomrule
\end{tabular}
\end{table}

\subsection{Reference coefficients of the minimal recursion}
\label{app:sim-lin}

With $\tilde\psi=\psi-\psi^\ast$ and $\mathbb E[f^2]=1$ on the active input, the expected gradient contributions are those in Table~\ref{tab:sim-grad}.

\begin{table}[h]
\caption{Residuals and expected gradients by source.}
\label{tab:sim-grad}
\centering\small
\begin{tabular}{@{}lll@{}}
\toprule
source & residual & expected gradient \\
\midrule
$V$-true & $\tilde\psi_Vf_V-\sigma\nu$ & $\tilde\psi_V$ on $V$ \\
$S$-true & $\tilde\psi_Sf_S-\sigma\nu$ & $\tilde\psi_S$ on $S$ \\
$S$-self & $(1-\varsigma)\,\tilde\psi_Sf_S$ & $(1-\varsigma)\,\tilde\psi_S$ on $S$ \\
$S$-env & $(\tilde\psi_S-z)\,f_S-\sigma\nu$ & $\tilde\psi_S-z$ on $S$ \\
$S$-buf & $(\tilde\psi_S-\hat d_i)\,f_{S,i}$ & $\tilde\psi_S-d$ on $S$ \\
\bottomrule
\end{tabular}
\end{table}

\paragraph{Learner.} Only $V$-true acts on the core coordinate, so $\tilde\psi_{V,t+1}=(1-\alpha m_{\rm core})\tilde\psi_{V,t}=0.6\,\tilde\psi_{V,t}$. On the spurious coordinate,
\[
\begin{aligned}
\tilde\psi_{S,t+1}&=\tilde\psi_{S,t}-\alpha\bigl[m_{\rm true}\tilde\psi_{S,t}+m_{\rm self}(1-\varsigma)\tilde\psi_{S,t}\\
&\qquad\qquad\quad+m_{\rm env}(\tilde\psi_{S,t}-z_t)+m_{\rm buf}(\tilde\psi_{S,t}-d_t)\bigr]\\
&=a\,\tilde\psi_{S,t}+\delta\,d_t+\chi\,z_t,
\end{aligned}
\]
with
\[
a=1-\alpha(m_{\rm true}+m_{\rm env}+m_{\rm buf})+\alpha m_{\rm self}(\varsigma-1),\qquad \delta=\alpha m_{\rm buf},\qquad \chi=\alpha m_{\rm env}.
\]
\begin{enumerate}
\item One mechanism: $a=0.4+0.2\varsigma$ and $\chi=0.2$. Truthful data and sharpening balance at $\varsigma=3$.
\item Two mechanisms: $a=0.7$, $\delta=0.1$ and $\chi=0.2$.
\end{enumerate}

\paragraph{Artifact.} A uniformly random fraction $1-\phi$ of the items is replaced each round, and new items carry slope $b\,\psi_{S,t+1}=b\,\tilde\psi_{S,t+1}$ (since $\psi^\ast_S=0$). Hence $\mathbb E[d_{t+1}]=\phi\,d_t+(1-\phi)b\,\tilde\psi_{S,t+1}$, that is, $Q_x=\mu=(1-\phi)b$, $Q_d=\phi$ and $Q_z=0$.

\paragraph{Environment.} The update is already linear: $E_z=\omega$, $E_x=\eta\kappa$ and $E_d=\eta\xi$.

\paragraph{Mediated effects.} With $(x,d,z)=(\tilde\psi_S,d,z)$, in expectation over fresh draws the round has the form of Eq.~\eqref{eq:canonical}, and Eq.~\eqref{eq:gains} gives
\[
G_I=a,\quad G_D=\delta b,\quad G_E=\frac{\chi\eta\kappa}{1-\omega},\quad \Gx=\frac{\chi\eta\xi b}{1-\omega},\qquad\text{with } b=\frac{\mu}{1-\phi}.
\]
Hence $\theta=\xi/(\delta\kappa)$ in Corollary~\ref{cor:budget}. The distillation factor is thus the transmission $b$ of Section~\ref{sec:interact}, which depends on entry and retention only through $\mu/(1-\phi)$. The retention case therefore uses $\phi=0.75$ and $b=2$: the per-round entry $\mu=0.5$ equals that of the base case ($\phi=0.5$, $b=1$), and $b$ doubles.

\paragraph{Randomness.} Given the random draws, the round is affine in the state; retained buffer moments perturb its conditional mean, so Eq.~\eqref{eq:canonical} is a pre-specified reference rather than the exact conditional-mean map. Differences between twins that share draws evolve by a random linear map that the reference $J$ approximates. Label noise enters additively, which leaves the boundaries unchanged (Appendix~\ref{app:noise}). The finite-sample fluctuation of the second moments makes the map itself random, so the measured $\hat\varrho$ estimates the exponential of the top Lyapunov exponent of the random product \citep{furstenberg1960products}. This exponent need not equal $\log\varrho(J)$. The agreement reported in the main text (median errors $0.09\%$ and $0.22\%$) measures the gap directly.

\subsection{Conditions for applying Theorem~\ref{thm:boundaries} and Proposition~\ref{thm:performance}}
\label{app:sim-cross}

\paragraph{Assumption~\ref{ass:reinforcing} and signed mediated effects.} Settings with $a\ge0$, $\kappa\ge0$ and $b\ge0$ satisfy Assumption~\ref{ass:reinforcing}, so Theorem~\ref{thm:boundaries}(b) applies directly. Settings with $\kappa<0$ violate it. For them, Theorem~\ref{thm:boundaries}(a) still places every persistent deviation on $\Delta=0$, since $\det(I-J_F)=(1-\phi)(1-\omega)\Delta$, but it does not exclude oscillatory growth. We rule this out directly.
\begin{enumerate}
\item \emph{One mechanism.} $J_E$ has characteristic polynomial $\lambda^2-(a+\omega+\eta\kappa\chi)\lambda+a\omega$.
  \begin{enumerate}
  \item An eigenvalue $+1$ requires $G_I+G_E=1$.
  \item An eigenvalue $-1$ requires $\kappa=-(1+a)(1+\omega)/(\eta\chi)\le-12$ (here $\eta=1$), outside the sweep.
  \item Complex eigenvalues have modulus $\sqrt{a\omega}\le\sqrt{0.8}<1$.
  \end{enumerate}
  Hence $\varrho(J_E)>1$ exactly when $G_I+G_E>1$ on the grid; we also verified this numerically at all 441 points. $J_I=a$ crosses at $a=1$.
\item \emph{Two mechanisms.} Over all 1{,}774 settings of the joint map and the sweeps, the total-effect test of Theorem~\ref{thm:boundaries}(b) and the spectral-radius test give the same classification for the corresponding recursion. Complex leading eigenvalues occur only with modulus at most $0.59$, in attenuating settings (Appendices~\ref{app:restricted}--\ref{app:complex}).
\end{enumerate}

\paragraph{Predicted spectral radius.} The twin offset also perturbs $\tilde\psi_V$, $z$ and the buffer. The predicted rate for each recursion is therefore $\max\bigl(0.6,\varrho(J)\bigr)$, where $J$ is the $3\times3$ operator with the deleted arrows set to zero. For the learner-only recursion this is $\max(0.6,a,\omega)$.

\paragraph{Hypotheses of Proposition~\ref{thm:performance} and Proposition~\ref{prop:visibility}.} Consider the 190 full-system settings of the joint map with $\varrho(J_F)>1.03$, together with the decoupled core direction $\tilde\psi_V$ (eigenvalue $0.6$).
\begin{enumerate}
\item At each setting, the leading eigenvalue $\lambda_\star$ of $J_F$ is real and simple.
\item The initial state $(\tilde\psi_S,d,z)=(0.3,0,0)$ excites the leading eigenvector $v_\star$; the smallest resulting $x$-component is $0.109$.
\item On the augmented state $\bar u_t=(\tilde\psi_{V,t},x_t,d_t,z_t)$, the protected loss is $L_t=\tilde\psi_{V,t}^2+\tilde\psi_{S,t}^2=\tfrac12\bar u_t^\top W_P\bar u_t$ with $W_P=2\,\mathrm{diag}(1,1,0,0)$. Its $(x,d,z)$ block is $2\,e_xe_x^\top$, the form of Assumption~\ref{ass:quadratic-readout} with $w=2$; the extra term $\tilde\psi_{V,t}^2$ decays as $0.6^{2t}$ and does not affect the asymptotics of Proposition~\ref{thm:performance} in amplifying settings. Since $v_\star$ has a nonzero $x$-component, $v_\star^\top W_Pv_\star>0$.
\item The reported loss $L^R_t=\tilde\psi_{V,t}^2$ corresponds to $W_R^0=2\,e_Ve_V^\top$ on $\bar u_t$, with weight on $\tilde\psi_V$ only. Hence $v_\star^\top W_Rv_\star=0$, while the $\tilde\psi_V$ direction ($\lambda_2=0.6$) is visible, as Proposition~\ref{prop:visibility}(i) requires. With leakage, $L^R_t=\tilde\psi_{V,t}^2+\varepsilon L_t$ is exactly $W_R=W_R^0+\varepsilon W_P$.
\end{enumerate}
The learner is corrected by truthful data rather than by a gradient step on $L^R$. The blindness of $R$ is therefore imposed, not produced by the mechanism of Corollary~\ref{cor:blind}.

\subsection{Measurements and implementation checks}
\label{app:sim-measure}

\paragraph{Amplification.} A twin run starts from a relative offset of $10^{-6}$ in a random direction of the full state (both weights, $z$, and every buffer label) and shares every random draw. After each round, the offset is renormalized to its initial relative size. $\hat\varrho$ is the geometric mean of the one-round growth over rounds $[15,t_{\rm end})$, where $t_{\rm end}$ is $T$ or the round at which the run reaches the cap.

\paragraph{Labels.} A seed is improving if $\mathcal T(R)>0$, $\mathcal T(P)>0$ and $\hat\varrho<1$, and exhibits RSD if $\mathcal T(R)>0$, $\mathcal T(P)<0$ and $\hat\varrho>1$. Because this label requires reported progress, RSD in the simulation figures and tables always denotes silent RSD (Section~\ref{sec:rsd}). A seed whose trends contradict its $\hat\varrho$ is \emph{inconsistent}. A setting that does not share one label in at least 75\% of its seeds is \emph{undetermined}; a setting whose 75\% majority is inconsistent is labeled inconsistent.

\paragraph{Crossings.} Crossings are located by linear interpolation of $\log\hat\varrho$ (median over seeds) between adjacent sweep points, 41 points.

\paragraph{Checks.}
\begin{enumerate}
\item \emph{Invariance.} Started at the fixed point without label noise, every recursion stays there exactly: $\max_t|\tilde\psi_{S,t}|=0$ and $\max_tL_t=0$.
\item \emph{Separability.} The cross-derivative between the $V$ and $S$ coordinates of one round is $0$ by construction. It is $0.069$ when every sample activates both inputs.
\item \emph{Perturbation size.} Changing the twin offset from $10^{-6}$ to $10^{-4}$ or $10^{-8}$ changes $\log\hat\varrho$ by at most $8\times10^{-9}$.
\item \emph{Spot check.} At six hand-picked settings in each of the four two-mechanism recursions ($J_I$, $J_D$, $J_E$, $J_F$), $\hat\varrho$ agrees with the prediction to within $0.006$.
\end{enumerate}

\subsection{One-mechanism instance: detailed results}
\label{app:sim-one}
In this instance the labels are Imp (improving) and Det (deteriorating while reported progress rises, with $\hat\varrho>1$). The learner-only recursion can itself deteriorate ($G_I>1$), which is not RSD in the sense of Section~\ref{sec:rsd}; in the environment-only recursion with $G_I<1$, Det is silent RSD.

\begin{figure}[h]
\centering
\includegraphics[width=\textwidth]{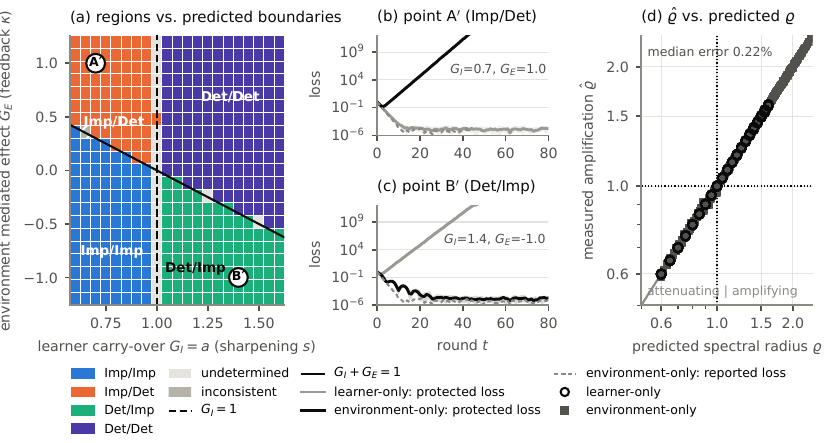}
\caption{One-mechanism instance.
(a)~Observed region at each of $21\times21$ settings (20 seeds per setting and recursion), with the predicted boundaries $G_I=1$ and $G_I+G_E=1$. Region X/Y has learner-only ($J_I$) label X and environment-only ($J_E$) label Y, each Imp (improving) or Det (deteriorating while reported progress rises).
(b)~Point A$'$ ($G_I=0.7$, $G_E=1.0$): protected loss in the learner-only (grey) and environment-only (black) recursions, and reported loss (dotted); medians over 20 seeds with 10--90\% bands.
(c)~Point B$'$ ($G_I=1.4$, $G_E=-1.0$): an opposing environmental route rescues a learner that amplifies on its own.
(d)~Measured $\hat\varrho$ against the predicted spectral radius, all settings, both recursions.}
\label{fig:sim}
\end{figure}

\paragraph{Region counts.}
\begin{enumerate}
\item Observed (predicted): Imp/Imp 99 (110), Imp/Det 69 (79), Det/Imp 94 (94), Det/Det 156 (158). A further 22 settings are undetermined and 1 is inconsistent.
\item All 418 settings that received a region received the predicted one. The differences from the predicted counts are the 23 undetermined or inconsistent settings, all but one of which lie inside the boundary band.
\item One Det/Imp setting, $(G_I,G_E)=(1.6,-0.6)$, lies exactly on $G_I+G_E=1$. It is inside the band, and its measured environment-only label is Imp.
\item Outside the band, 410 of 411 settings agree (99.8\%).
\end{enumerate}

\paragraph{Amplification.} $\hat\varrho$ matches the prediction with a median log error of $0.22\%$ (95th percentile $1.13\%$). At the representative points, measured (predicted) values are:
\begin{enumerate}
\item point A$'$: $0.70$ ($0.70$) learner-only and $1.46$ ($1.46$) environment-only;
\item point B$'$: $1.40$ ($1.40$) learner-only and $0.83$ ($0.84$) environment-only.
\end{enumerate}

\paragraph{Boundary sweeps.} Measured crossings are $\varsigma=3.004$ (learner-only; predicted $3$), $\kappa=0.502$ at $\varsigma=2$ (predicted $0.5$), and $\kappa=-0.979$ at $\varsigma=5$ (predicted $-1$).

\paragraph{Ablations.}
\label{app:sim-ablation}
Each ablation removes one design ingredient; we use a $13\times13$ grid with 10 seeds (Table~\ref{tab:sim-ablation}).
\begin{enumerate}
\item \emph{No separability.} If every sample activates both inputs, the $V$ and $S$ coordinates couple and the scalar prediction no longer applies.
\item \emph{Evaluation sees both inputs.} This is $W_R=W_P$, i.e.\ no blind direction. The reported loss then deteriorates with the protected loss, RSD cannot occur, and every amplifying setting becomes inconsistent.
\item \emph{Count-only feedback.} If feedback changes how many truthful $S$-samples enter the pool, rather than their labels, the route is no longer linear in $z$.
\item \emph{Frozen driver.} If the driver $x^E$ of the learner-only recursion is frozen at $\psi_{S,0}$ rather than at the target, that recursion receives a constant bias and no longer realizes $J_I$.
\end{enumerate}
In each case, agreement falls in the way the change to the round map predicts.

\begin{table}[h]
\caption{Ablations and robustness of the one-mechanism instance ($13\times13$ grid, 10 seeds). Counts of observed regions, undetermined (U) and inconsistent (X) settings; agreement outside the band; median log error of $\hat\varrho$. A setting can be undetermined in one recursion and inconsistent in the other, so U and X can overlap.}
\label{tab:sim-ablation}
\centering\small
\setlength{\tabcolsep}{4pt}\begin{tabular}{@{}lrrrrrrrr@{}}
\toprule
variant & \shortstack{Imp/\\Imp} & \shortstack{Imp/\\Det} & \shortstack{Det/\\Imp} & \shortstack{Det/\\Det} & U & X & agree & $\hat\varrho$ err. \\
\midrule
reference & 38 & 26 & 39 & 62 & 4 & 0 & 100\% & 0.27\% \\
no separability & 87 & 2 & 6 & 1 & 3 & 73 & 29\% & 31.3\% \\
evaluation sees both inputs & 38 & 0 & 0 & 0 & 1 & 130 & 24\% & 0.27\% \\
count-only feedback & 58 & 7 & 14 & 85 & 4 & 1 & 49\% & 0.54\% \\
frozen driver & 17 & 6 & 40 & 64 & 2 & 40 & 73\% & 0.27\% \\
\midrule
$n=50$ & 38 & 26 & 34 & 56 & 15 & 0 & 99.3\% & 0.64\% \\
$n=1000$ & 38 & 26 & 39 & 64 & 2 & 0 & 100\% & 0.11\% \\
$T=40$ & 38 & 26 & 33 & 57 & 11 & 4 & 100\% & 0.30\% \\
$T=160$ & 38 & 26 & 40 & 64 & 1 & 0 & 100\% & 0.17\% \\
$\sigma=0.05$ & 38 & 26 & 37 & 63 & 5 & 0 & 100\% & 0.24\% \\
$\sigma=0.3$ & 38 & 26 & 36 & 63 & 6 & 0 & 100\% & 0.24\% \\
\bottomrule
\end{tabular}
\end{table}

\subsection{Two-mechanism instance: detailed results}
\label{app:simc-sweeps}

\paragraph{Joint map.} Of the 441 settings of Fig.~\ref{fig:simc}a:
\begin{enumerate}
\item 381 received a label in all three recursions, and all 381 match the predicted joint label;
\item 55 are undetermined in at least one recursion;
\item 5 are inconsistent (Appendix~\ref{app:simc-transient}).
\end{enumerate}
Outside the bands of all three recursions, all 339 settings agree. The observed counts of the main joint labels are: 159 all attenuate; 19 attenuate under each single mechanism but amplify jointly; 62 defect route rescued by the environment; 44 defect route amplifies; 60 environment route amplifies; 37 both amplify.

\paragraph{The square of single-mechanism attenuation (Corollary~\ref{cor:budget}).} The square $G_D,G_E\in[0,c)$ with $c=0.3$ contains 60 grid settings. The line $G_D+G_E=c$ is predicted to split them into 38 that attenuate and 22 that amplify only jointly. The measurement gives 38 and 18; the remaining 4 are inconsistent and lie next to the line. The square therefore contains no undetermined setting and no mismatch.

\paragraph{Thresholds.} Table~\ref{tab:simc} lists every threshold we measured. Some sweeps appear under two headings, so there are 14 distinct thresholds; the largest relative error among them is 2\%.

\begin{table}[h]
\caption{Thresholds predicted by Proposition~\ref{prop:thresholds}, the critical coupling of Section~\ref{sec:interact}, and Theorem~\ref{thm:boundaries}, and measured as the crossing of $\hat\varrho=1$ in dense sweeps (41 points $\times$ 20 seeds). Unless stated, $\kappa=1$. Ratios are to the single-mechanism threshold ($\eta_c^E=0.75$, $b_c^D=3$).}
\label{tab:simc}
\centering\small
\begin{tabular}{@{}llccc@{}}
\toprule
threshold & setting & pred. & meas. & ratio (pred./meas.) \\
\midrule
$\eta_c^E$ & environment only & $0.750$ & $0.752$ & -- \\
$\eta_c^F$ & $G_D=0.1$, $\xi=0$ & $0.500$ & $0.501$ & $0.667$ / $0.666$ \\
$\eta_c^F$ & $G_D=0.1$, $\xi=0.5$ & $0.333$ & $0.334$ & $0.444$ / $0.444$ \\
$\eta_c^F$ & $G_D=0.2$ via $\mu$, $\xi=0$ & $0.250$ & $0.251$ & $0.333$ / $0.334$ \\
$\eta_c^F$ & $G_D=0.2$ via $\mu$, $\xi=0.5$ & $0.125$ & $0.125$ & $0.167$ / $0.166$ \\
$\eta_c^F$ & $G_D=0.2$ via $\delta$, $\xi=0$ & $0.250$ & $0.250$ & -- \\
$\eta_c^F$ & $G_D=0.2$ via $\delta$, $\xi=0.5$ & $0.167$ & $0.166$ & -- \\
$\eta_c^F$ & $G_D=0.2$ via $\phi$, $\xi=0$ & $0.250$ & $0.255$ & -- \\
$\eta_c^F$ & $G_D=0.2$ via $\phi$, $\xi=0.5$ & $0.125$ & $0.125$ & -- \\
\midrule
$b_c^D$ & defect only, $\eta=0.25$ & $3.000$ & $3.018$ & -- \\
$b_c^F$ & $\eta=0.25$, $\xi=0$ & $2.000$ & $2.001$ & $0.667$ / $0.663$ \\
$b_c^F$ & $\eta=0.25$, $\xi=0.5$ & $1.333$ & $1.331$ & $0.444$ / $0.441$ \\
\midrule
$\xi_c$ & $b=1$, $\eta=0.25$ ($G_I+G_D+G_E=0.9$) & $1.000$ & $1.003$ & -- \\
$\kappa_c^F$ & $b=4$, $\eta=1$ (opposing route) & $-0.250$ & $-0.246$ & -- \\
\bottomrule
\end{tabular}
\end{table}

\paragraph{Opposing routes.} At $b=4$, the defect-only recursion amplifies ($\hat\varrho\in[1.072,1.075]$ over the sweep). Scanning an opposing environmental route ($\kappa\in[-1.5,0.3]$) moves the full recursion across one at $\kappa=-0.246$. The prediction is $\kappa_c^F=-(G_I+G_D-1)(1-\omega)/(\chi\eta)=-0.25$. This compensation is the one described in Section~\ref{sec:interact} and Appendix~\ref{app:compensation}.

\begin{figure}[h]
\centering
\includegraphics[width=\textwidth]{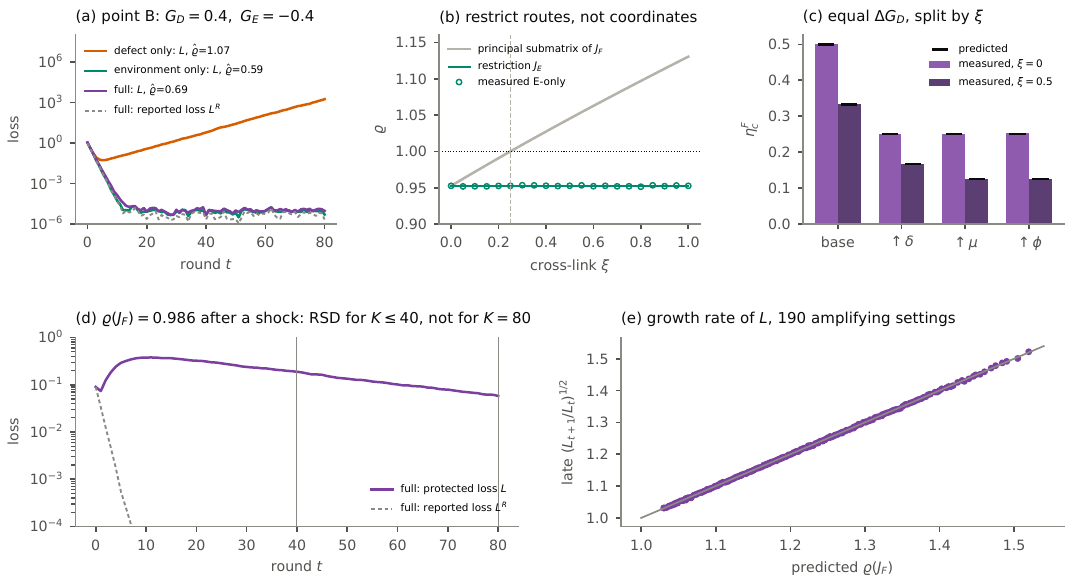}
\caption{Two-mechanism instance, additional results.
(a)~Point B of Fig.~\ref{fig:simc}a: the defect route amplifies on its own and is rescued by an opposing environmental route.
(b)~Environment-only recursion against the direct coupling $\xi$ ($b=2$, $\eta=0.6$; ``cross-link'' on the axis, ``restriction'' for the single-mechanism recursion). The measurement follows $J_E$; the $(x,z)$ sub-block of $J_F$ would predict a crossing at $\xi=0.25$.
(c)~Full sensitivity threshold $\eta_c^F$ after raising $G_D$ from $0.1$ to $0.2$ through the feedback $\delta$, the entry $\mu$ or the retention $\phi$. The thresholds are equal at $\xi=0$ and split at $\xi=0.5$; black ticks are predictions.
(d)~An attenuating full recursion ($\varrho=0.986$) after an environmental shock: finite-window trends up to $K=40$ show RSD while the long-run trend improves.
(e)~Late per-round growth of the protected loss (square root) against $\varrho(J_F)$ for the 190 amplifying settings.}
\label{fig:simc-app}
\end{figure}

\paragraph{Each design choice acts on one factor.} Raising $G_D$ by $0.1$ through the feedback $\delta$, the entry $\mu$, or the retention $\phi$ at fixed $\mu$ gives equal full thresholds at $\xi=0$. At $\xi=0.5$ they split ($0.166$ versus $0.125$; predicted $1/6$ and $1/8$), because entry and retention also feed the jointly mediated effect $\Gx$ and the feedback $\delta$ does not (Section~\ref{sec:gains}; Fig.~\ref{fig:simc-app}c; Table~\ref{tab:simc}).

\paragraph{Direct coupling and single-mechanism recursions.} Over $\xi\in[0,2.5]$ at $b=1$ and $\eta=0.25$, the defect-only and environment-only recursions stay at $\hat\varrho\in[0.825,0.828]$. Both are predicted at $0.827$ and are independent of $\xi$.

At $b=2$ and $\eta=0.6$, the $(x,z)$ sub-block of $J_F$,
\[
\begin{pmatrix} a & \chi\\ \eta a(\kappa+\xi\mu) & \omega+\eta\chi(\kappa+\xi\mu)\end{pmatrix},
\]
equals $J_E$ with $\kappa$ replaced by $\kappa+\xi\mu$. It therefore predicts a crossing at $\xi=0.25$. The environment-only recursion instead stays at $\hat\varrho\in[0.951,0.954]$ for all $\xi\in[0,1]$, matching $\varrho(J_E)=0.953$ (Fig.~\ref{fig:simc-app}b).

\subsection{Finite-window versus long-run trends}
\label{app:simc-transient}

Proposition~\ref{thm:performance} concerns late windows. Two cases show that a fixed finite window can disagree with the long-run boundary in either direction.

\paragraph{Amplification without a finite-window decline.} Five settings of the joint map are inconsistent. All lie on the amplifying side with $\varrho(J_F)\in[1.004,1.016]$, and their measured $\hat\varrho>1$. The growth is too slow, however, for $P$ to fall below its early level within 80 rounds, since the early rounds also contain the contraction of $\tilde\psi_V$.

\paragraph{A finite-window decline without amplification.} We take an attenuating full recursion with long environmental retention: $\omega=0.9$, $\eta=0.08$, $\kappa=1$, $b=1$, $\xi=0$, giving $\varrho(J_F)=0.986$ (measured $0.986$). It starts from $\tilde\psi_0=(0.3,0)$ with an environmental shock $z_0=1$. The environment carries the shock for many rounds and pulls the learner away before decaying (Fig.~\ref{fig:simc-app}d).
\begin{enumerate}
\item The trend of $R$ is positive at every horizon.
\item The protected trend is negative in all 20 seeds for $K\in\{10,15,20,30,40\}$, with medians $-0.21$, $-0.23$, $-0.20$, $-0.11$ and $-0.05$.
\item At $K=80$ it is positive in all 20 seeds (median $+0.08$).
\end{enumerate}
The recursion thus exhibits RSD over every window up to 40 rounds without asymptotic amplification.

\subsection{Growth of the protected loss}
\label{app:simc-thm2}

For each of the 190 settings and each seed, we fit the slope of $\log L_t$ over the last 25 rounds before the cap, starting no earlier than round 20. By Proposition~\ref{thm:performance}, $L_{t+K}/L_t\to\lambda_\star^{2K}$, so the median over seeds of $\exp(\text{slope}/2)$ should equal $\varrho(J_F)$. The median absolute log error is $0.08\%$ (Fig.~\ref{fig:simc-app}e). All 20 seeds of each of these settings exhibit RSD over $T=80$. No seed of any setting with $\varrho(J_F)<0.97$ does.

\subsection{Leakage and delayed detection}
\label{app:simc-detect}

\paragraph{Protocol.} We run the full recursion on the joint map for $T=200$ rounds (20 seeds per setting). From each run we form the leaked reported loss $L^R_t=\tilde\psi_{V,t}^2+\varepsilon L_t$, which is exactly $W_R=W_R^0+\varepsilon W_P$, for $\varepsilon\in\{10^{-2},10^{-3},10^{-4},10^{-5},10^{-6}\}$. Following Proposition~\ref{prop:visibility}(ii), deterioration is flagged at the first round $t_{\rm det}$ at which $L^R$ exceeds its running minimum by $\tau$. We set $\tau$ to ten times the largest such rise at $\varepsilon=0$ over all runs ($\tau=3.2\times10^{-3}$), so that no run is flagged without leakage.

\begin{figure}[h]
\centering
\includegraphics[width=\textwidth]{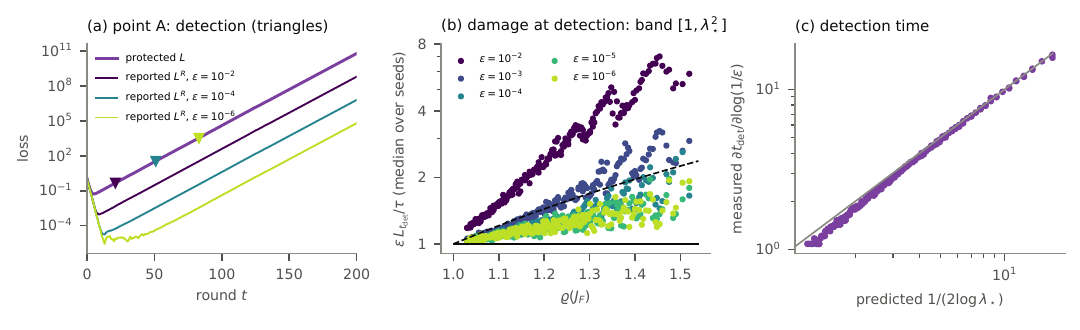}
\caption{Leakage and delayed detection (Proposition~\ref{prop:visibility}(ii)).
(a)~Point A: protected loss and leaked reported loss for three values of $\varepsilon$; triangles mark detection. Detection comes later for smaller $\varepsilon$, at a larger protected loss.
(b)~Damage at detection $\varepsilon L_{t_{\rm det}}/\tau$ (median over seeds) against $\varrho(J_F)$. As $\varepsilon\to0$ it converges into the predicted band between $1$ (solid) and $\lambda_\star^2$ (dashed).
(c)~Measured growth of $t_{\rm det}$ with $\log(1/\varepsilon)$ against the predicted $1/(2\log|\lambda_\star|)$, for the 190 amplifying settings.}
\label{fig:simc-detect}
\end{figure}

\paragraph{Results} (Fig.~\ref{fig:simc-detect}).
\begin{enumerate}
\item \emph{No false alarms on the calibration runs.} No run of any setting with $\varrho(J_F)<0.97$ is flagged at any $\varepsilon$; since $\tau$ is set from these same runs at $\varepsilon=0$, this is not an independent estimate of the false-alarm rate. All amplifying runs are flagged within 200 rounds, except 1 of 3{,}800 at $\varepsilon=10^{-5}$ and 20 at $10^{-6}$.
\item \emph{Damage at detection.} Proposition~\ref{prop:visibility}(ii) predicts $\varepsilon L_{t_{\rm det}}/\tau\in[1,\lambda_\star^2]$ as $\varepsilon\to0$. The fraction of amplifying runs inside this band is 0, 48, 85, 92 and 93\% for $\varepsilon=10^{-2},\dots,10^{-6}$. The median ratio falls from $2.47$ to $1.17$, while the median $\lambda_\star^2$ is $1.48$. At large $\varepsilon$ the ratio exceeds the band because detection comes early, before the leading mode dominates; this is the $o(1)$ term.
\item \emph{Detection time.} For each of the 190 amplifying settings we regress the median $t_{\rm det}$ on $\log(1/\varepsilon)$. The slope matches $1/(2\log|\lambda_\star|)$ with a median relative error of 7\% (correlation $0.9996$).
\end{enumerate}

\paragraph{Trend windows.} With the trend statistic of the main text instead of a running-minimum rule, the picture is the same. For $\varepsilon\in\{10^{-4},\dots,10^{-1}\}$, every amplifying setting shows an RSD window in every seed, and no attenuating setting does. The window closes (median over settings) at round 32, 26, 20 and 14. The closing round predicted by iterating $J_F$ from the same initial state matches the measurement to within $0.2$ rounds on average.

\section{Application to learned systems}
\label{app:app}

Table~\ref{tab:app-scope} summarizes the scope of the Digit and original mean-teacher experiments, described in Appendices~\ref{app:nonlinear} and~\ref{app:app-real}, respectively. Appendix~\ref{app:rotta} presents the additional RoTTA factorial experiment. None tests the whole theory.

\begin{table}[h]
\caption{Scope of the Digit and original mean-teacher experiments.}
\label{tab:app-scope}
\centering\small
\setlength{\tabcolsep}{4pt}
\begin{tabular}{@{}>{\raggedright\arraybackslash}p{0.17\linewidth}>{\raggedright\arraybackslash}p{0.39\linewidth}>{\raggedright\arraybackslash}p{0.39\linewidth}@{}}
\toprule
 & self-training on digits & test-time adaptation \\
\midrule
real parts & digit images and labels; a logistic learner trained by SGD; hard pseudo-labels; an agreement filter & CIFAR-100-C images and corruptions; a pretrained ResNeXt; a CoTTA-style mean-teacher pipeline \\\addlinespace[3pt]
synthetic parts & the spurious input $f_S$; pixel noise; the pool; the promotion probability $\xi$ & none \\\addlinespace[3pt]
feedback routes & defect (buffer), environment (pool) and direct coupling $\xi$ & one (the teacher) \\\addlinespace[3pt]
coefficients & estimated on the single-mechanism recursions & not identifiable (Appendix~\ref{app:app-map}) \\\addlinespace[3pt]
what it tests & agreement of predicted and measured rates; composition, the effect of $\xi$, the interaction term and RSD after a burn-in with strong coupling & training progress alongside protected decline in practice; route removal can reverse the protected trend of single runs \\\addlinespace[3pt]
what it cannot show & RSD in the base configuration; silent RSD & composition of routes; spectral predictions; boundaries; that the recursion causes the decline (the open loop declines similarly) \\
\bottomrule
\end{tabular}
\end{table}

\subsection{Controlled self-training on digit images}
\label{app:nonlinear}

In the controlled simulations of Section~\ref{sec:exp-sim}, the coefficients of Eq.~\eqref{eq:canonical} are fixed by design. Here we ask whether the results of Section~\ref{sec:returns} survive in a learning system whose effective coefficients are estimated from learner responses rather than imposed by a prescribed linear update, and whose update is nonlinear. %
We use two configurations of the same loop. In the base configuration (Appendices~\ref{app:nl-setup}--\ref{app:nl-fail}), we ask only whether the growth rates predicted from the single-mechanism recursions agree with those measured in the full loop (Theorem~\ref{thm:boundaries}). It does not test protected deterioration: its learner is still improving, and $P$ rises by about $0.12$ nats over 50 rounds in the full loop and in both single-mechanism recursions alike. In the strong-coupling configuration (Appendix~\ref{app:nl-factorial}), we test composition through the shared correction budget (Corollary~\ref{cor:budget}), the effect of the direct coupling (Section~\ref{sec:interact}), and whether amplification comes with protected deterioration.

\subsubsection{Setup}
\label{app:nl-setup}

\paragraph{Learner and data.}
A logistic-regression learner classifies noisy $8\times8$ digits (digit $\ge5$) from 64 pixel features and one spurious input $f_S\in\{\pm1\}$ of scale $\alpha_S$. The input is independent of the label in every data source the system draws. The learner is pretrained on clean data that contain every image with both signs of $f_S$, so it starts with zero reliance on $f_S$. Each round, it takes eight gradient steps on three weighted sources: fresh clean labeled data, a pseudo-label buffer, and a curated pool.

\paragraph{Routes.}
The round follows the order of Eq.~\eqref{eq:round}: learner, then buffer, then pool.
\begin{enumerate}
\item \emph{Defect route.} The artifact is a \emph{pseudo-label buffer}. Each round, a fraction $1-\phi$ of its items is replaced by new items that carry hard pseudo-labels from the updated learner, and later rounds train on it.
\item \emph{Environment route.} The environment is a \emph{curated pool}. Each round, a fraction $1-\omega$ of its slots is refreshed. With probability $\rho_{\rm f}$, a refreshed slot passes a \emph{agreement filter}: of four candidates, it keeps the first that the current learner classifies correctly, a common noisy-label heuristic. Otherwise it is a random draw. We call $\rho_{\rm f}$ the filter strength.
\item \emph{Direct coupling.} With probability $\xi$, a refreshed slot is instead \emph{promoted} from the buffer, together with its pseudo-label. This is a direct arrow from the artifact to the environment.
\end{enumerate}

\paragraph{Effective coordinates and readouts.}
The learner coordinate $x$ is the learner's reliance on $f_S$: half the difference of its logits at $f_S=\pm\alpha_S$, averaged over 256 probe images. The defect is the buffer's label--input correlation $d=\overline{(2\hat y-1)f_S}$, and the environment is the pool's correlation $z=\overline{(2y-1)f_S}$. The symmetric configuration $x=d=z=0$ provides a reduced reference in which the learner ignores $f_S$; symmetry alone does not establish a fixed point of the full sampled dynamics. The protected performance $P$ is the negative cross-entropy on held-out digits with $f_S$ decorrelated. The reported progress $R$ is the negative cross-entropy on held-out items drawn from the system's own curated stream.

\paragraph{Single-mechanism recursions.}
A route is removed by showing the learner a masked input ($f_S:=0$) \emph{only} where that route queries it, with every other random draw shared (Table~\ref{tab:nl-arms}). Neither single-mechanism recursion runs promotion, which needs both $d$ and $z$. These masks implement the intended route interventions; their equivalence to primitive-arrow deletion additionally requires the mask-consistency conditions in Appendix~\ref{app:incl-excl}.

\begin{table}[h]
\caption{Route masks. ``Sees $f_S$'' means that the learner is queried on the unmasked input at that step.}
\label{tab:nl-arms}
\centering\small
\begin{tabular}{@{}lccc@{}}
\toprule
system & pseudo-labeler sees $f_S$ & filter sees $f_S$ & promotion \\
\midrule
both off (I; Appendix~\ref{app:nl-factorial}) & no & no & off \\
defect-only ($J_D$) & yes & no & off \\
environment-only ($J_E$) & no & yes & off \\
full ($J_F$) & yes & yes & probability $\xi$ \\
\bottomrule
\end{tabular}
\end{table}

\begin{table}[h]
\caption{Parameters of the base configuration. The strong-coupling configuration uses $\alpha_S=2$, pixel noise $1.3$, weight decay $0.01$ and a burn-in of 80 rounds (Appendix~\ref{app:nl-factorial}).}
\label{tab:nl-params}
\centering\small
\begin{tabular}{@{}ll@{}}
\toprule
parameter & value \\
\midrule
learner & logistic regression on 64 pixels and $f_S$; input scale $\alpha_S=1$; pixel noise $0.9$ \\
optimizer & SGD, learning rate $0.5$, weight decay $0.002$, 8 steps per round \\
source weights & clean $0.4$, buffer $2$, pool $2$ \\
sizes & 256 clean samples per round; buffer 1{,}024; pool 1{,}024; 256 held-out items for $R$ \\
retention & $\phi=\omega=0.5$ \\
filter & 4 candidates per slot \\
pretraining & 400 steps on clean data symmetric in $f_S$ \\
\bottomrule
\end{tabular}
\end{table}

\subsubsection{Identification and held-out full-loop evaluation}
\label{app:nl-design}
The following describes the original Stage~A/Stage~B protocol. The revised one-round estimates and subsequent re-identification are distinguished in Appendix~\ref{app:nl-fail} and Table~\ref{tab:nl-comp}.
\begin{enumerate}
\item \emph{The code does not implement the linear recursion.} The learner is logistic regression on digits with a spurious input; $d$ is a pseudo-label buffer, $z$ a pool curated by an agreement filter, and $\xi$ the fraction of pool slots promoted from the buffer. The coefficients $a,\delta,\chi,\mu,\phi,\omega,\kappa$ exist only as properties of the system's behavior and must be measured.
\item \emph{Mechanism coefficients are measured on single-mechanism recursions, with a separate promotion calibration.} The full loop is never run during identification. The promotion slope, which carries $\xi$, is measured by a one-round intervention with both learner routes masked.
\item \emph{Predictions are recorded before the test.} The predictions are written to a file with a timestamp before any full-loop run, and the full loop is then simulated on seeds that were never used for identification (seeds 100--147 for identification, 200--211 for verification).
\item \emph{Every nonlinearity is kept.} Hard pseudo-labels, the filter, finite samples, and the logistic loss are left in place; nothing is linearized or smoothed.
\item \emph{The criterion is fixed in advance.} Each full-loop setting is compared with the recorded prediction for that setting; no setting is selected afterwards.
\end{enumerate}

\subsubsection{Protocol}
\label{app:nl-protocol}

\paragraph{Stage A: identification on single-mechanism recursions only.}
In the defect-only and environment-only recursions, twin runs share every random draw and differ by a small perturbation along a direction the recursion itself produces: the learner's spurious weight is raised by $0.3$ logits, or the buffer is relabeled, or the pool is re-filtered, by a slightly biased learner. We regress the seed-averaged twin differences on the ordered round (48 seeds, 8 rounds, $\rho_{\rm f}\in\{0.2,0.4,\dots,1\}$). This yields $a,\delta,\chi,\mu,\phi,\omega$ and the filter slope $\kappa\rho_{\rm f}$ (weighted least squares through the origin); the promotion slope comes from the one-round intervention. Eq.~\eqref{eq:gains} then gives the mediated effects and, at every $(\rho_{\rm f},\xi)$, the predicted $\varrho(J)$ and boundary $G_I+G_D+G_E+\Gx=1$. At $\rho_{\rm f}=1$, the predicted mediated effects are $G_I=0.49$, $G_D=0.28$ and $G_E=0.29$, and each unit of $\xi$ adds $\Gx=0.29$.

\paragraph{Stage B: closed-loop verification on fresh seeds.}
We simulate the defect-only and environment-only recursions at 11 values of $\rho_{\rm f}\in[0,1]$, and the full loop on an $11\times7$ grid of $(\rho_{\rm f},\xi)$ with $\xi\in\{0,0.1,\dots,0.6\}$: 99 settings, 12 new seeds each, 50 rounds. The measured amplification $\hat\varrho$ is the per-round growth of the seed-averaged twin difference over the contiguous rounds (within rounds 1--14) in which it exceeds three times its noise floor, with 95\% bootstrap intervals over seeds. Trends use the statistic of Section~\ref{sec:exp-sim}. This is the Stage~B estimator; Appendix~\ref{app:nl-estimator} explains why it is unreliable near one, and Appendix~\ref{app:nl-fail} reports a re-measurement at $\rho_{\rm f}=1$, $\xi=0$ with the one-round estimator.

\begin{figure}[t]
\centering
\includegraphics[width=\textwidth]{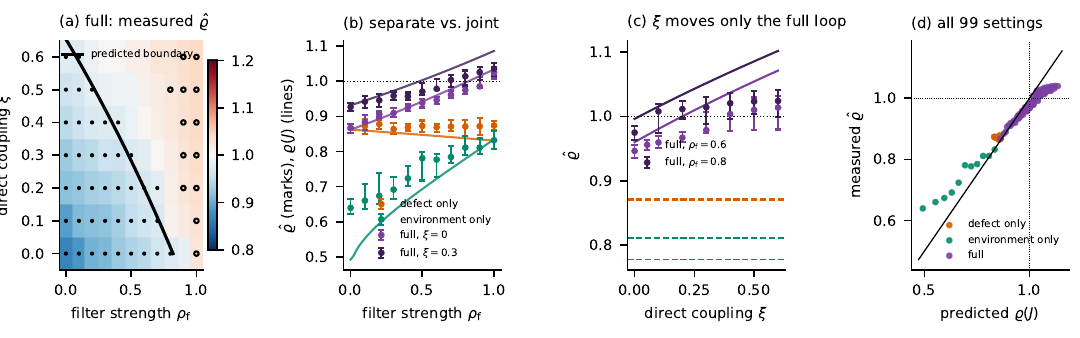}
\caption{Identify, then predict (base configuration; Stage~B estimator). Lines are predictions from coefficients identified without running the full loop; marks are closed-loop measurements on fresh seeds with 95\% bootstrap intervals. (a)~Measured $\hat\varrho$ of the full loop over $(\rho_{\rm f},\xi)$, with the predicted boundary $G_I+G_D+G_E+\Gx=1$; open circles: interval above one; dots: interval below one. (b)~Single-mechanism and full recursions along the filter strength. (c)~Raising the direct coupling $\xi$ leaves both single-mechanism recursions unchanged (dashed) but moves the full loop across one. (d)~Predicted against measured amplification at all 99 settings.}
\label{fig:nonlinear}
\end{figure}

\subsubsection{Results}
\label{app:nl-results}

\paragraph{Predicted and measured rates.}
Over all 99 settings, measured (Stage~B) and predicted amplification correlate at $0.99$, with a median relative error of 2.8\% (Table~\ref{tab:nl-acc}; Fig.~\ref{fig:nonlinear}d). For the full-loop settings predicted below $0.97$, the mean absolute error is $0.008$. This holds although the full loop was never used in fitting, and its prediction depends on two mediated effects and a jointly mediated effect that neither single-mechanism recursion contains. The environment-only recursion has the largest error, at weak filtering, where its measured $\hat\varrho$ lies above the prediction. Of the 76 settings whose Stage~B interval excludes one, 71 fall on the side of one that the prediction gives.

\begin{table}[h]
\caption{Accuracy of the recorded predictions (base configuration; Stage~B estimator). Bias is measured minus predicted.}
\label{tab:nl-acc}
\centering\small
\begin{tabular}{@{}lccccc@{}}
\toprule
subset & settings & mean abs.\ error & bias & median rel.\ error & correlation \\
\midrule
all & 99 & 0.031 & $-0.012$ & 2.8\% & 0.99 \\
defect-only & 11 & 0.024 & $+0.024$ & 3.0\% & -- \\
environment-only & 11 & 0.061 & $+0.061$ & 9.2\% & 0.98 \\
full & 77 & 0.028 & $-0.027$ & 2.4\% & 0.98 \\
full, predicted $<0.97$ & 23 & 0.008 & $-0.004$ & 0.7\% & 0.97 \\
full, predicted $\ge0.97$ & 54 & 0.037 & $-0.037$ & 3.2\% & 0.93 \\
\bottomrule
\end{tabular}
\end{table}

\begin{table}[h]
\caption{Composition at $\rho_{\rm f}=1$, $\xi=0$ (base configuration; 12 seeds). $\hat\varrho$: one-round estimator over rounds 1--14 (Appendix~\ref{app:nl-estimator}), mean $\pm$ s.d.\ over seeds; predicted: Stage~A re-identified with the same estimator on the single-mechanism recursions (seeds 100--147), run after the measurement with a protocol fixed in advance (Appendix~\ref{app:nl-fail}).}
\label{tab:nl-comp}
\centering\small
\begin{tabular}{@{}lcc@{}}
\toprule
system & measured $\hat\varrho$ & predicted $\varrho(J)$ \\
\midrule
defect-only & $0.863\pm0.004$ & $0.864$ \\
environment-only & $0.815\pm0.004$ & $0.815$ \\
full & $0.989\pm0.003$ & $0.990$ \\
\bottomrule
\end{tabular}
\end{table}

\paragraph{The direct coupling moves only the full loop.}
The coupling $\xi$ appears in no single-mechanism recursion, and both single-mechanism measurements are unchanged as $\xi$ varies (Fig.~\ref{fig:nonlinear}c, dashed). It lowers the full loop's threshold in $\rho_{\rm f}$, in the direction of Section~\ref{sec:interact} and Proposition~\ref{prop:thresholds}: the predicted threshold falls from $0.82$ at $\xi=0$ to $0.71$, $0.60$, $0.48$, $0.35$ and $0.08$ at $\xi=0.1,0.2,0.3,0.4,0.6$ (Fig.~\ref{fig:nonlinear}a). Of the 76 settings whose Stage~B interval excludes one, 71 fall on the predicted side. The 13 settings whose interval lies entirely above one are all full-loop settings on the predicted amplifying side.

\subsubsection{Where the prediction fails}
\label{app:nl-fail}
The linearization is least accurate exactly where the theory makes its strongest claim, just past the boundary.
\begin{enumerate}
\item \emph{Near one, the comparison depends on the estimator.} With identification and measurement both done by the one-round estimator of Appendix~\ref{app:nl-estimator} (rounds 1--14; identification on seeds 100--147, re-run after the measurement with a protocol fixed in advance), the predicted rate of the full loop at $\rho_{\rm f}=1$, $\xi=0$ is $0.990$ $[0.989,0.991]$, and the measured rate on 12 fresh seeds is $0.989\pm0.003$; the defect-only and environment-only recursions measure $0.863\pm0.004$ and $0.815\pm0.004$. Without direct coupling, the full loop thus approaches one without crossing it. With the Stage~B estimator, the 54 full-loop settings predicted at or above $0.97$ measure $0.037$ lower on average, partly because that estimator is unreliable near one, and the effect of the direct coupling is overestimated by about a factor of two (Fig.~\ref{fig:nonlinear}c). Part of this overestimate is structural: in the implementation a promoted slot replaces a curated one, so the curation slope falls as $(1-\xi)$, whereas the recorded prediction keeps it fixed and adds the promotion slope, an additive approximation. With the replacement form, the prediction in the strong-coupling configuration is within $0.005$--$0.020$ of the one-round estimate (Appendix~\ref{app:nl-factorial}).

\item \emph{No amplification at the burn-in point.} A burn-in of 80 rounds with every learner-dependent route masked leaves a core learner that no longer improves. There the predicted sums of mediated effects reach only $1.02$--$1.08$, and no setting is measured above one with the Stage~B estimator, which is unreliable near one (Appendix~\ref{app:nl-estimator}): every interval excludes one, and 23 of the 99 settings fall on the wrong side, because the prediction's upward bias near one, together with the estimator's error, is enough to misplace them. On the attenuating side the prediction remains accurate (mean absolute error $0.010$ for the 36 full-loop settings predicted below $0.97$). Three stronger configurations did not push the system across the boundary: stronger training leaves fewer items near the decision boundary, so the entry and filter slopes, and with them the mediated effects, fall.
\end{enumerate}
These failures delimit the scalar minimal model. They do not contradict the general formulation of Section~\ref{sec:propagation}, whose blocks may be vector-valued and time-varying.

\subsubsection{Factorial comparison and a strong-coupling configuration after burn-in}
\label{app:nl-factorial}

\begin{figure}[t]
\centering
\includegraphics[width=\textwidth]{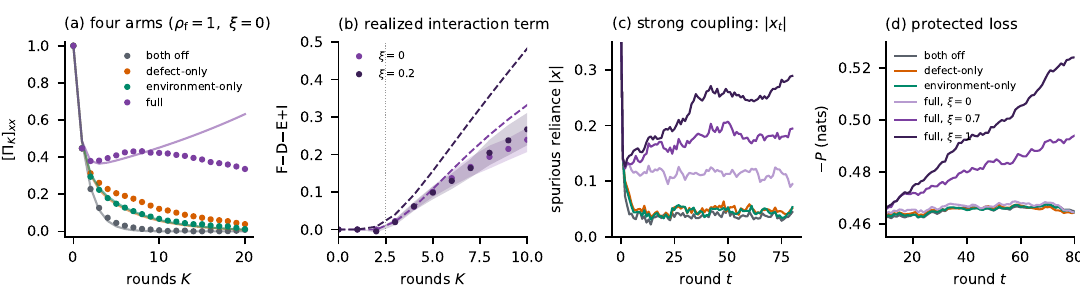}
\caption{Factorial comparison in the learned loop. (a)~$[\Pi_K]_{xx}$ in the four arms of the base configuration ($\rho_{\rm f}=1$, $\xi=0$); marks: measured, lines: predicted. (b)~Interaction term $\mathrm{F}-\mathrm{D}-\mathrm{E}+\mathrm{I}$ with 95\% intervals (bands) and predictions (dashed); without direct coupling it vanishes for $K\le2$. (c,d)~Strong-coupling configuration after burn-in: spurious reliance $|x_t|$ and protected loss $-P$ in the single-mechanism arms and in the full loop at three values of $\xi$.}
\label{fig:nonlinear-2x2}
\end{figure}

\paragraph{Interaction term.}
To measure the joint family directly, we add the fourth arm, with both routes masked (Table~\ref{tab:nl-arms}), and run all four arms of the base configuration on 32 new seeds with a learner-only perturbation. The seed-averaged twin difference in $x$ estimates $[\Pi_K]_{xx}$ in each arm, and $\mathrm{F}-\mathrm{D}-\mathrm{E}+\mathrm{I}$ is an empirical interaction response. It equals the joint-family term of Proposition~\ref{prop:paths} only if the four arms share the background trajectory and the retained primitive derivatives; in this nonlinear loop the arms follow different trajectories, so the agreement below is an empirical finding rather than an identity. Table~\ref{tab:nl-AB} quantifies the gap in the strong-coupling configuration. The prediction $[J_F^K]_{xx}-[J_D^K]_{xx}-[J_E^K]_{xx}+a^K$ uses the coefficients recorded in Stage~A. Without direct coupling, the interaction is exactly zero for $K\le2$ in all four settings and appears at $K=3$, as the shortest learner-mediated loop $x\to d\to x\to z\to x$ requires; it captures the onset and early magnitude of the prediction up to $K=6$ and, by $K=20$, carries 82--91\% of the full response, whereas the single-mechanism responses have decayed (Table~\ref{tab:nl-inter}; Fig.~\ref{fig:nonlinear-2x2}a,b). Later values fall below the prediction because, as in the base configuration, the mediated effects shrink along the trajectory. With direct coupling, the prediction again overestimates the interaction by about a factor of two.

\begin{table}[h]
\caption{Interaction term $\mathrm{F}-\mathrm{D}-\mathrm{E}+\mathrm{I}$ of $[\Pi_K]_{xx}$ (32 seeds; 95\% bootstrap intervals), against the prediction from identification without the full loop. Last column: interaction as a share of the full response at $K=20$.}
\label{tab:nl-inter}
\centering\footnotesize
\setlength{\tabcolsep}{1.5pt}
\resizebox{\linewidth}{!}{\begin{tabular}{@{}lccccc@{}}
\toprule
setting & $K=2$ & $K=3$ & $K=6$ & $K=20$ & share \\
\midrule
$\rho_{\rm f}=1.0$, $\xi=0$ & $0.000$ / $0.000$ & $0.023$ $[0.018,0.027]$ / $0.021$ & $0.137$ $[0.116,0.158]$ / $0.158$ & $0.293$ / $0.612$ & 87\% \\
$\rho_{\rm f}=0.9$, $\xi=0$ & $0.000$ / $0.000$ & $0.023$ $[0.018,0.028]$ / $0.019$ & $0.120$ $[0.106,0.135]$ / $0.138$ & $0.227$ / $0.422$ & 85\% \\
$\rho_{\rm f}=0.8$, $\xi=0$ & $0.000$ / $0.000$ & $0.018$ $[0.014,0.022]$ / $0.017$ & $0.082$ $[0.066,0.098]$ / $0.119$ & $0.208$ / $0.289$ & 91\% \\
$\rho_{\rm f}=0.6$, $\xi=0$ & $0.000$ / $0.000$ & $0.013$ $[0.008,0.019]$ / $0.013$ & $0.071$ $[0.058,0.086]$ / $0.083$ & $0.113$ / $0.133$ & 82\% \\
$\rho_{\rm f}=1.0$, $\xi=0.2$ & $-0.005$ / $0.008$ & $0.020$ $[0.012,0.028]$ / $0.040$ & $0.130$ $[0.108,0.149]$ / $0.223$ & $0.352$ / $1.161$ & 89\% \\
$\rho_{\rm f}=0.6$, $\xi=0.4$ & $0.005$ / $0.015$ & $0.029$ $[0.019,0.039]$ / $0.050$ & $0.111$ $[0.086,0.134]$ / $0.192$ & $0.195$ / $0.597$ & 89\% \\
\bottomrule
\end{tabular}}
\end{table}

\paragraph{A strong-coupling configuration after burn-in.}
To test protected deterioration after an 80-round burn-in with every learner-dependent route masked, with stronger routes than the burn-in point of Appendix~\ref{app:nl-fail},
we raise the input scale to $\alpha_S=2$, the pixel noise to $1.3$ and the weight decay to $0.01$, keep the burn-in of 80 rounds, and repeat Stage~A. The recorded mediated effects at $\rho_{\rm f}=1$ are $G_I=0.15$, $G_D=0.44$ and $G_E=0.40$, with $\Gx=0.44$ per unit of $\xi$. We then run the four arms on 20 seeds for 80 rounds (Table~\ref{tab:nl-stat}; Fig.~\ref{fig:nonlinear-2x2}c,d), the full arm at $\xi\in\{0.2,0.4,0.6,0.8,1\}$. For each arm and $\xi$ we take the per-seed change $\Delta P_s=P_{80}-P_{20}$ and test $H_0$: $\mathbb E[\Delta P]\ge0$ against $H_a$: $\mathbb E[\Delta P]<0$ with a one-sided $t$-test over the 20 seeds.
\begin{enumerate}
\item \emph{The single-mechanism arms attenuate.} In the arms with both routes off, the defect route only, or the environment route only, deviations return to the noise floor within about 20 rounds, and there is no evidence that $P$ declines between rounds 20 and 80 ($p\ge0.34$; Table~\ref{tab:nl-stat}).
\item \emph{With direct coupling, the full loop deteriorates (RSD).} Spurious reliance keeps rising, and $P$ falls between rounds 20 and 80, the more so the larger $\xi$, while the arms without the full loop show no evidence of decline. The decline is significant from $\xi=0.6$ on ($p=0.016$, $0.007$ and $<10^{-5}$ at $\xi=0.6$, $0.8$ and $1$) but not at $\xi=0.2$ or $0.4$ ($p=0.57$ and $0.23$). At $\xi=1$, $P$ falls by $0.047\pm0.037$ nats (mean $\pm$ s.d.\ over 20 seeds). $R$ stays flat, so this RSD is not silent under the strict criterion.

\item \emph{The measured rate crosses one with the coupling.} Both single-mechanism arms attenuate ($0.775$ and $0.720$), and without direct coupling the full loop stays just below one ($0.972$ at $\xi=0$; Appendix~\ref{app:nl-estimator}): sharing the correction budget raises the rate close to one. The direct coupling, which enters neither single-mechanism arm, moves only the full loop: its one-round estimate rises from $0.980$ at $\xi=0.2$ to $1.008$ at $\xi=1$ and exceeds one from $\xi=0.8$ on. In the original runs the Stage~B estimate stays between $0.94$ and $0.99$, below the one-round estimate, because it is unreliable near one (Appendix~\ref{app:nl-estimator}). With promotion replacing a curated slot, the prediction is $1.000$--$1.013$, still $0.005$--$0.020$ too high; the recorded additive prediction ($1.04$--$1.20$) counts the curated slot twice. Over rounds 20--80 the per-round estimate varies by at most $0.006$ at each $\xi$ in Appendix~\ref{app:nl-estimator}, so the local response is approximately stationary even though the state drifts. At $\xi=0.6$, $P$ declines significantly while $\hat\varrho=0.996$ is just below one. This is the behavior expected close to the boundary: there deviations decay so slowly that a finite window is dominated by fluctuations rather than by the rate, so the rate does not fix the sign of the trend (Proposition~\ref{thm:performance} is inconclusive at $|\lambda_\star|=1$). The loop shows this directly: at $\xi=0.6$ the per-round rate exceeds one in 10 of 61 rounds, and the spread of $\Delta P$ across seeds grows as $\hat\varrho$ approaches one ($0.017$, $0.018$, $0.022$, $0.043$ and $0.037$ for $\xi=0.2$ to $1$). The controlled simulations, which satisfy every assumption exactly, show the same in both directions near one: a loop with $\varrho(J_F)=0.986$ exhibits RSD over 40 rounds, and loops with $\varrho(J_F)\in[1.004,1.016]$ show no decline within 80 rounds (Appendix~\ref{app:simc-transient}, Fig.~\ref{fig:simc-app}d).

\end{enumerate}

\begin{table}[h]
\caption{Strong-coupling configuration after burn-in ($\rho_{\rm f}=1$; 20 seeds, 80 rounds). $\hat\varrho$: one-round estimator (Appendix~\ref{app:nl-estimator}), mean $\pm$ s.d.\ over seeds. Changes are from round 20 to round 80. Both $p$-values are from one-sided $t$-tests over the 20 seeds (19 degrees of freedom): of $H_0$: $\mathbb{E}[\hat\varrho]\le1$ against $H_a$: $\mathbb{E}[\hat\varrho]>1$, and of $H_0$: $\mathbb{E}[\Delta P]\ge0$ against $H_a$: $\mathbb{E}[\Delta P]<0$, with $\Delta P=P_{80}-P_{20}$ per seed; $\Delta P<0$ means that protected performance declined.}
\label{tab:nl-stat}
\centering\small
\setlength{\tabcolsep}{4pt}
\begin{tabular}{@{}lccccc@{}}
\toprule
arm & $\xi$ & $\hat\varrho$ & $p$ ($H_0$: $\hat\varrho\le1$) & $p$ ($H_0$: $\Delta P\ge0$) & $\Delta R$ \\
\midrule
both off & -- & $0.508\pm0.001$ & $>0.99$ & $0.34$ & $-0.006$ \\
defect-only & -- & $0.775\pm0.002$ & $>0.99$ & $0.42$ & $-0.003$ \\
environment-only & -- & $0.720\pm0.002$ & $>0.99$ & $0.48$ & $-0.003$ \\
full & 0.2 & $0.980\pm0.002$ & $>0.99$ & $0.57$ & -0.002 \\
full & 0.4 & $0.989\pm0.003$ & $>0.99$ & $0.23$ & $-0.003$ \\
full & 0.6 & $0.996\pm0.003$ & $>0.99$ & $0.016$ & -0.004 \\
full & 0.8 & $1.003\pm0.003$ & $<0.001$ & $0.007$ & -0.003 \\
full & 1.0 & $1.008\pm0.003$ & $<10^{-5}$ & $<10^{-5}$ & $-0.003$ \\
\bottomrule
\end{tabular}
\end{table}

\paragraph{Summary.}
In the base configuration, identification without running the full loop predicts the coupled system accurately on the attenuating side, and overestimates growth near the boundary. In the strong-coupling configuration, both single-mechanism arms attenuate; through the shared learner alone, the combination raises the rate close to one, and the direct coupling, which moves only the full loop, takes it past one; and the joint family appears first at $K=3$ and dominates the full response, as Proposition~\ref{prop:paths} predicts.
Past the boundary the linearization overestimates growth, especially through the direct coupling (in part because the recorded prediction adds promotion to curation rather than replacing it), and sustained protected deterioration appears only with strong direct coupling, from $\xi=0.6$ on, as the measured rate approaches or exceeds one.
\begingroup
\subsubsection{Measuring the growth rate}
\label{app:nl-estimator}
The growth rate cannot be computed in closed form for the learned loop: the full state holds about 4{,}000 coordinates (learner weights and the labels and $f_S$ signs of 2{,}048 stored items), so we measure it from paired runs, as in Stage~B.

\begingroup
\paragraph{Path term against realized ablation.}
Because realized ablation arms follow different trajectories, we compare a common-trajectory masked-response estimate (A) with the realized factorial response (B) in the strong-coupling configuration (100 seeds, 400--499). A approximates $[\Pi^{(DE)}_{t\to t+20}]_{xx}$ only to the extent that the implemented masks preserve the retained primitive derivatives; Appendix~\ref{app:incl-excl} accounts for this discrepancy through $\varepsilon_{\mathrm{mask}}$. Both comparisons use the factorial contrast $F-D-E+I$.
\begin{enumerate}
\item \emph{Common-trajectory masked response (A).} At each full-loop state from round $t$ to $t+19$, we fit the one-round map of every arm, masking that arm's routes for that round only (Appendix~\ref{app:nl-estimator}), and multiply the 20 maps.
\item \emph{Realized ablation (B).} Each arm runs on its own trajectory with its routes masked throughout. We push $x$ at round $t$ in paired copies that share all random draws (32 pairs per seed) and read the response of $x$ at round $t+20$, divided by the initial push.
\end{enumerate}
With the per-seed difference $D_s=B_s-A_s$, we test $H_0$: $\mathbb E[D_s]=0$ against $H_a$: $\mathbb E[D_s]\neq0$ (paired $t$-test, 99 degrees of freedom), and $H_0$: $|\mathbb E[D_s]|\ge0.2\,\bar A$ against $H_a$: $|\mathbb E[D_s]|<0.2\,\bar A$ (two one-sided $t$-tests; the $20\%$ margin was fixed before the runs). Without direct coupling, the point estimates are close, and equivalence within $20\%$ is established in five of six settings (Table~\ref{tab:nl-AB}). At $\xi=1$, B is $3$--$17\%$ below A, significantly in five of six settings, and equivalence within $20\%$ holds in three. These results support approximation in the tested settings without direct coupling, but not uniform equivalence across all tested settings.

\begin{table}[h]
\caption{Common-trajectory masked response (A) against realized factorial response (B), using the learner-response contrast $F-D-E+I$ in the strong-coupling configuration, mean over 100 seeds. $h$: push size; start: round $t$. $p$ (difference): paired $t$-test of $H_0$: $\mathbb E[B-A]=0$; $p$ (equivalence): two one-sided $t$-tests of $H_0$: $|\mathbb E[B-A]|\ge0.2\,\bar A$.}
\label{tab:nl-AB}
\centering\small
\setlength{\tabcolsep}{4pt}
\begin{tabular}{@{}cccccccc@{}}
\toprule
$\xi$ & $h$ & start & A & B & B/A & $p$ (difference) & $p$ (equivalence) \\
\midrule
0 & 0.1 & 20 & 0.0447 & 0.0491 & 1.10 & 0.170 & 0.078 \\
0 & 0.1 & 40 & 0.0449 & 0.0434 & 0.97 & 0.659 & 0.017 \\
0 & 0.1 & 60 & 0.0454 & 0.0433 & 0.95 & 0.523 & 0.017 \\
0 & 0.3 & 20 & 0.0472 & 0.0466 & 0.99 & 0.705 & $<0.001$ \\
0 & 0.3 & 40 & 0.0467 & 0.0459 & 0.98 & 0.595 & $<0.001$ \\
0 & 0.3 & 60 & 0.0467 & 0.0473 & 1.01 & 0.706 & $<0.001$ \\
\midrule
1 & 0.1 & 20 & 0.0944 & 0.0811 & 0.86 & 0.036 & 0.188 \\
1 & 0.1 & 40 & 0.0936 & 0.0784 & 0.84 & 0.018 & 0.294 \\
1 & 0.1 & 60 & 0.0886 & 0.0863 & 0.97 & 0.697 & 0.004 \\
1 & 0.3 & 20 & 0.0953 & 0.0791 & 0.83 & $<0.001$ & 0.138 \\
1 & 0.3 & 40 & 0.0963 & 0.0845 & 0.88 & $<0.001$ & 0.003 \\
1 & 0.3 & 60 & 0.0914 & 0.0810 & 0.89 & $<0.001$ & $<0.001$ \\
\bottomrule
\end{tabular}
\end{table}
\endgroup

\paragraph{Why the Stage~B estimator is unreliable near one.}
Stage~B pushes only $x$, once, and fits the log-slope of the seed-averaged gap over the rounds in which the gap exceeds three times a noise floor taken from rounds 61--80. A push along $x$ alone mostly excites deviations that die out within a few rounds ($\lambda\approx0.13$ and $0.36$ here), while the slowly decaying one that sets $\varrho$ is excited only weakly. Near $\varrho=1$ the fitting window, and with it the estimate, depends on when the gap reaches the noise floor, so the estimate can fall on either side of the true rate. In the strong-coupling configuration the slow deviation is still present at rounds 61--80, so the floor is inflated, the window shrinks to rounds 1--3, and the estimate falls below the true rate ($0.94$--$0.99$ against $0.972$--$1.008$). In the base configuration it falls above ($1.024$ against $0.989$ at $\rho_{\rm f}=1$, $\xi=0$; Appendix~\ref{app:nl-fail}).
\paragraph{One-round estimator.}
At every state $S^s_t$ of the full-loop trajectory (rounds $t=20,\dots,80$, seeds $s=1,\dots,100$) and for each coordinate $j\in\{x,d,z\}$, we run one round from $S^s_t\pm h e_j$ with the same random inputs, with the same push size $h=0.3$ and the same kinds of push as Stage~A. With $u=2he_j$ and $v=\Phi(S^s_t+he_j)-\Phi(S^s_t-he_j)$ stacked as the columns of $U$ and $V$, we fit $\bar J=VU^\top(UU^\top)^{-1}$ and report $\hat\varrho=\varrho(\bar J)$, with seed-bootstrap intervals. The central difference removes the second-order term; $h=0.1$ gives the same values within $0.002$, and a direct 10-round propagation at $\xi=1$ gives $1.008$.

\paragraph{Check against a known rate.}
We apply both estimators to $S_{t+1}=(J+E_t)S_t$, where $J$ is the measured $\bar J$, $E_t$ has the measured round-to-round spread, and seeds, rounds and push size are as in the experiment, so that $\varrho(J)$ is known exactly. For true rates $0.972$, $0.989$, $0.999$ and $1.008$ ($\xi=0,0.4,0.7,1$), the one-round estimator returns the true rate, while the Stage~B estimator returns $0.840$, $0.706$, $0.697$ and $0.677$ on average over four levels of twin-specific noise. Over 300 random matrices of the form~\eqref{eq:canonical} with $\varrho\in[0.9,1.1]$, the one-round estimator places $\varrho$ on the correct side of one in $99.7\%$ of cases, and the Stage~B estimator in $68.7\%$. Because the test system is linear and uses the measured $\bar J$, the check establishes the bias of the Stage~B estimator rather than the accuracy of the one-round estimator in the nonlinear loop; for that we rely on the agreement across $h$, across 3- and 4-state fits, and with direct propagation.

\paragraph{Stationarity of the local response.}
Per-round $\hat\varrho$ (seed mean) in 10-round windows:

\begin{center}\footnotesize
\begin{tabular}{@{}cccccccc@{}}
\toprule
$\xi$ & 20--30 & 30--40 & 40--50 & 50--60 & 60--70 & 70--80 & 20--80 (mean $\pm$ s.d.) \\
\midrule
0 & 0.972 & 0.973 & 0.970 & 0.973 & 0.971 & 0.972 & $0.972\pm0.003$ \\
0.4 & 0.988 & 0.990 & 0.988 & 0.991 & 0.989 & 0.988 & $0.989\pm0.004$ \\
0.7 & 1.002 & 0.999 & 0.997 & 1.000 & 0.999 & 0.996 & $0.999\pm0.005$ \\
1 & 1.010 & 1.009 & 1.006 & 1.009 & 1.008 & 1.006 & $1.008\pm0.005$ \\
\bottomrule
\end{tabular}
\end{center}
At each $\xi$ the values vary by at most $0.006$ with no trend, and rounds 1--20 give the same values.

\begingroup
\paragraph{Constancy of the local map.}
A constant growth rate does not by itself imply a constant map. The full state has about 4{,}000 coordinates, so its Jacobian cannot be identified; we therefore check the reduced one-round map on $(x,d,z)$ that the estimator fits. Pooling 100 seeds (400--499) of the strong-coupling configuration, we fit one map per round over rounds 20--80 (Table~\ref{tab:nl-Jstab}; Fig.~\ref{fig:nl-Jstab}a,b). Every round's map lies within $0.5\%$ (relative Frobenius norm) of its mean over the window, and no entry drifts by more than $0.010$ over the 60 rounds, against entries of order one (up to $1.8$). The largest eigenvalue is real, simple and well separated from the next one ($0.36$--$0.50$), as Proposition~\ref{thm:performance} requires. Propagating a push of $x$ through the measured maps, the push decays for $\xi\le0.4$, persists at $\xi=0.7$ and grows at $\xi=1$ (Fig.~\ref{fig:nl-Jstab}c).

\begin{table}[h]
\caption{Constancy of the reduced one-round map of the full loop on $(x,d,z)$ (strong-coupling configuration, $h=0.3$, 100 seeds pooled, one map per round, rounds 20--80). Deviation: relative Frobenius norm of each round's map from the mean map. Drift: largest change of any entry under a linear fit over the 60 rounds. Per-round $\hat\varrho$: range over rounds. $\lambda_1$, $\lambda_2$: largest and second eigenvalue of the mean map.}
\label{tab:nl-Jstab}
\centering\small
\setlength{\tabcolsep}{4pt}
\begin{tabular}{@{}ccccc@{}}
\toprule
$\xi$ & deviation (median / max) & largest drift & per-round $\hat\varrho$ & $\lambda_1$ / $\lambda_2$ \\
\midrule
0   & 0.14\% / 0.30\% & 0.001 & 0.969--0.976 & 0.972 / 0.500 \\
0.4 & 0.18\% / 0.35\% & 0.003 & 0.984--0.992 & 0.988 / 0.445 \\
0.7 & 0.18\% / 0.45\% & 0.007 & 0.992--1.006 & 0.999 / 0.405 \\
1   & 0.22\% / 0.50\% & 0.010 & 1.002--1.015 & 1.008 / 0.362 \\
\bottomrule
\end{tabular}
\end{table}

\paragraph{Operating point.}
The state of the full dynamics is not a fixed point, and we do not claim one. In the reduced coordinates, the burn-in leaves the state at $x\approx0$, where the learner does not use the spurious feature. Loops with $\hat\varrho<1$ stay there: in the single-mechanism arms and in the full loop at $\xi\le0.4$, $x$ changes by at most $0.02$ from round 20 to round 60, and every 95\% seed-bootstrap interval includes zero (seeds 400--419; Fig.~\ref{fig:nl-Jstab}d). With $\hat\varrho>1$ the state leaves it: at $\xi=0.8$, $x$ changes by $-0.10$ $[-0.19,-0.02]$, $d$ by $-0.023$ $[-0.046,-0.000]$ and $z$ by $-0.040$ $[-0.066,-0.014]$. This departure is the deterioration that Proposition~\ref{thm:performance} predicts beyond the boundary. Along it the local map does not change (at $\xi=0.8$, no round's map deviates from the mean by more than $0.8\%$), so the linear description holds over the range of states the loop visits. The strong-coupling configuration thus satisfies neither assumption of Proposition~\ref{thm:performance} exactly: the state is not a fixed point, and with direct coupling the local map drifts slightly. It therefore tests whether the spectral criterion remains informative when these assumptions hold only approximately.

\begin{figure}[t]
\centering
\includegraphics[width=\textwidth]{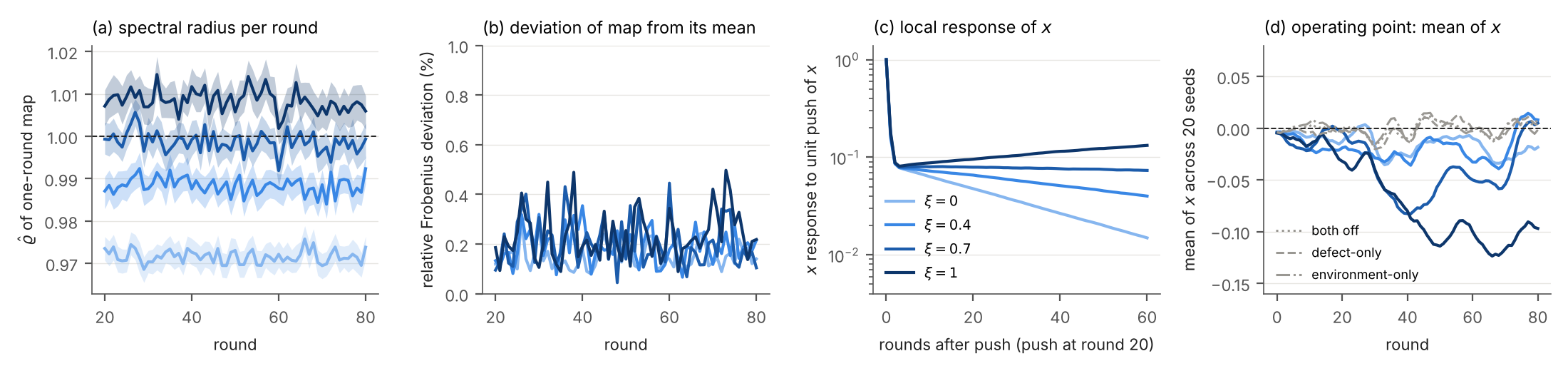}
\caption{Local response of the full loop on $(x,d,z)$, strong-coupling configuration. (a)~Spectral radius of the one-round map per round (100 seeds; band: 95\% seed-bootstrap interval). (b)~Relative Frobenius deviation of each round's map from its rounds 20--80 mean. (c)~Response of $x$ to a unit push of $x$ at round 20, propagated through the measured maps. (d)~Mean of $x$ across seeds (seeds 400--419, 5-round moving average); grey: single-mechanism arms.}
\label{fig:nl-Jstab}
\end{figure}
\endgroup

\endgroup

\subsection{Continual test-time adaptation on CIFAR-100-C}
\label{app:app-real}
This subsection gives the details of the pipeline of Section~\ref{sec:exp-app}. Table~\ref{tab:app} reports the main result per setting. Two runs at $\pi=0.3$, $\beta=0.001$ and $\pi=0.5$, $\beta=0.0005$ improve in OL but decline in CL ($+0.20\to-0.51$ and $+0.05\to-0.65$), and both reversals persist under the phase-matched trend statistic of Appendix~\ref{app:app-stat}. One run at $\pi=0.5$, $\beta=0.001$ reverses the other way ($-0.51\to+0.06$).

\begin{table}[t]
\caption{Protected decline in the real pipeline over one pass through the 15 corruptions: mean $\pm$ standard deviation over five seeds; the last row pools all 20 runs (mean and 95\% confidence interval). Negative changes in $P$ mean that protected performance declined. In OL, 99.73\% of updates have $g_j>0$.}
\label{tab:app}
\centering
\small
\begin{tabular}{@{}ccccc@{}}
\toprule
 & & & \multicolumn{2}{c}{change in $P$ (nats)} \\
\cmidrule(l){4-5}
$\pi$ & $\beta$ & CL updates with $g_j>0$ (\%) & CL (own teacher) & OL (replayed) \\
\midrule
0.3 & 0.0005 & $99.83 \pm 0.10$ & $-0.18 \pm 0.20$ & $-0.26 \pm 0.17$ \\
0.3 & 0.001 & $99.77 \pm 0.13$ & $-0.20 \pm 0.19$ & $-0.03 \pm 0.18$ \\
0.5 & 0.0005 & $99.74 \pm 0.14$ & $-0.39 \pm 0.16$ & $-0.22 \pm 0.17$ \\
0.5 & 0.001 & $99.72 \pm 0.07$ & $-0.10 \pm 0.13$ & $-0.25 \pm 0.22$ \\
\midrule
\multicolumn{2}{l}{All 20 runs} & $99.77$ & $-0.22$ $[-0.31,\,-0.13]$ & $-0.19$ $[-0.28,\,-0.10]$ \\
\bottomrule
\end{tabular}
\end{table}

\subsubsection{Setup details}
\label{app:app-setup}

\paragraph{Data.}
CIFAR-100-C at severity 5. The base images of each class are split once into 60 adaptation images (6{,}000 in total), 10 reserved images, 15 audit images and 15 confirmation images, which are left unopened. The split is inherited by every corruption.
\begin{enumerate}
  \item \textbf{Protected panel.} One audit image per class under all 15 corruptions (1{,}500 image--corruption pairs from 100 base images), evaluated without augmentation.
  \item \textbf{Stream.} Each corruption is presented as 94 minibatches of 64 (the last one partial), in the order Gaussian noise, shot, impulse, defocus, glass, motion, zoom, snow, frost, fog, brightness, contrast, elastic, pixelate, JPEG. The order repeats in the second pass.
\end{enumerate}

\paragraph{Learner.}
\begin{enumerate}
  \item \textbf{Model.} RobustBench \texttt{Hendrycks2020AugMix\_ResNeXt}. All student parameters are trained; batch-normalization statistics stay frozen.
  \item \textbf{Optimizer.} SGD, learning rate $10^{-3}$, momentum 0.9, no weight decay.
  \item \textbf{Views.} The weak view is a horizontal flip; the strong view is the CoTTA CIFAR augmentation.
  \item \textbf{Updates.} An update with an empty mask is skipped, and the teacher is refreshed only after nonempty updates.
  \item \textbf{Seeds.} 202, 303, 404, 505 and 606. Seeds change the order and augmentations, not the split or the pretrained weights.
\end{enumerate}

\paragraph{Matching of the two loops.}
\begin{enumerate}
  \item CL and OL start from the same student, teacher and optimizer state; their protected performance at the checkpoint is identical in every run.
  \item Both see identical images, orders and augmentation keys.
  \item The OL labels and masks are recorded from the CL continuation of the same checkpoint that omits the first update of the new pass. They are therefore a closely matched stream that the recipient's own state cannot influence.
  \item With $\pi=0$ the two loops coincide exactly.
\end{enumerate}

\subsubsection{Does the learner's own signal report progress on essentially every update?}
\label{app:app-O}

Across all 186 long continuations with update-level records (both checkpoints, both loops, $\pi\in\{0.3,0.5\}$, $\beta\in\{0.0005,\ldots,0.002\}$), 261{,}739 of 262{,}260 updates (99.80\%) lowered the learner's own loss. No continuation fell below 99.29\%, and none had more than 10 non-improving updates (median 3). So $\mathcal T^{\rm upd}(R)=\sum_jg_j>0$ in every continuation.

We use the cumulative sum rather than requiring every update to improve: only 21 of the 186 continuations are positive at \emph{every} update. We also do not use the trend of the \emph{size} of $g_j$, because it follows the corruption order: the per-update improvement grows over the pass in 87 of 93 continuations started after block~5 and shrinks in all 93 started after block~15.

\subsubsection{Is the decline robust to the trend statistic and to the checkpoint?}
\label{app:app-stat}

Table~\ref{tab:appB-stats} reports five statistics at two checkpoints.

\begin{table}[h]
\caption{Change in $P$ (nats) under five trend statistics at two checkpoints: mean with 95\% confidence interval, and the number of runs that declined.}
\label{tab:appB-stats}
\centering\small
\begin{tabular}{@{}lcccc@{}}
\toprule
 & \multicolumn{2}{c}{closed loop (own teacher)} & \multicolumn{2}{c}{open loop (replayed)}\\
\cmidrule(lr){2-3}\cmidrule(l){4-5}
Trend statistic & mean [95\% CI] & declined & mean [95\% CI] & declined\\
\midrule
\multicolumn{5}{@{}l}{\emph{After block 15 (main text; all four settings, 20 runs)}}\\
late 5 $-$ early 5 blocks (main) & $-0.22$ $[-0.31,\,-0.13]$ & 17/20 & $-0.19$ $[-0.28,\,-0.10]$ & 16/20 \\
same phase, one pass apart & $-0.06$ $[-0.15,\,+0.02]$ & 14/20 & $-0.12$ $[-0.26,\,+0.01]$ & 14/20 \\
late 3 $-$ early 3 blocks & $-0.00$ $[-0.12,\,+0.11]$ & 12/20 & $+0.01$ $[-0.11,\,+0.13]$ & 10/20 \\
Theil--Sen slope per block & $-0.00$ $[-0.01,\,+0.01]$ & 10/20 & $-0.00$ $[-0.01,\,+0.00]$ & 13/20 \\
last $-$ first block & $+0.87$ $[+0.70,\,+1.05]$ & 0/20 & $+0.90$ $[+0.70,\,+1.09]$ & 0/20 \\
\midrule
\multicolumn{5}{@{}l}{\emph{After block 5 ($\pi=0.5$, $\beta\in\{0.0005,0.001\}$; 10 runs)}}\\
late 5 $-$ early 5 blocks (main) & $-0.32$ $[-0.50,\,-0.15]$ & 9/10 & $-0.22$ $[-0.34,\,-0.10]$ & 10/10 \\
same phase, one pass apart & $-0.20$ $[-0.40,\,+0.00]$ & 8/10 & $-0.21$ $[-0.42,\,-0.01]$ & 7/10 \\
late 3 $-$ early 3 blocks & $-0.19$ $[-0.36,\,-0.02]$ & 8/10 & $-0.17$ $[-0.33,\,-0.02]$ & 8/10 \\
Theil--Sen slope per block & $-0.02$ $[-0.04,\,-0.01]$ & 8/10 & $-0.02$ $[-0.03,\,-0.00]$ & 9/10 \\
last $-$ first block & $-0.29$ $[-0.39,\,-0.18]$ & 10/10 & $-0.36$ $[-0.57,\,-0.15]$ & 9/10 \\
\bottomrule
\end{tabular}
\end{table}

\paragraph{After block 5, every statistic shows the decline.} All five statistics agree in both loops. Most confidence intervals exclude zero, and 7--10 of 10 runs decline. The same holds for the remaining setting with this checkpoint ($\pi=0.3$, $\beta=0.0015$): $-0.47$ nats, 5 of 5 seeds declining, and a rise followed by a decline in 4 of 5.

\paragraph{After block 15, only the main statistic shows it clearly.} This pass starts at the cycle boundary (JPEG $\to$ Gaussian noise), where $P$ drops sharply during the first block: $-0.35$ nats on average at $\pi=0.5$, against $-0.05$ after block 5. The dip biases statistics that weight the first block against detecting a decline.
\begin{enumerate}
  \item \textbf{Last block minus first block} compares the end of the pass with the dip itself, and is positive in every run.
  \item \textbf{The three-block window and the slope} give no net trend.
  \item \textbf{The main five-block window} still declines despite containing the dip.
  \item \textbf{The phase-matched comparison} is free of the corruption profile. It declines in 14 of 20 runs in each loop, although its confidence interval with 20 runs includes zero.
\end{enumerate}
The protected decline is therefore clearest when the pass does not start at the cycle boundary.

\subsubsection{Why are spectral predictions not tested in the real system?}
\label{app:app-ident}
\label{app:app-map}

\paragraph{Procedure.}
At each checkpoint we ran 20-step continuations after perturbing student weights, teacher weights or optimizer momentum: four random directions of each kind, both signs, two scales and three matched data tapes, for 132 continuations per checkpoint. We then fitted a local map on a four-dimensional readout: student and mixture risk on the panel, student--teacher divergence, and mean target confidence.

\paragraph{Identification checks.} A fitted map was accepted only if it passed all of the following:
\begin{enumerate}
  \item every coordinate is resolved above evaluation noise;
  \item the displacement matrix has full rank, with condition number at most 1{,}000;
  \item the maps fitted at the two scales agree to within 25\%;
  \item the map predicts held-out perturbations better than both the identity and the zero baselines;
  \item momentum-only perturbations, which leave the readout unchanged at the start, do not change its future.
\end{enumerate}

\paragraph{Result.} No candidate passed. In particular, optimizer momentum influences future behavior without appearing in the readout, so the projected state is not closed. Without an identified map neither its spectral radius nor its boundaries can be computed, and we restrict the real-system claims to observing training progress alongside protected decline and to the run-level CL/OL comparison.

\begingroup
\subsection{Two routes in a published system: RoTTA on recurring CIFAR-100-C}
\label{app:rotta}

\paragraph{System.}
RoTTA~\citep{yuan2023rotta} adapts a pretrained ResNeXt-29 (AugMix, RobustBench) online to a stream of corrupted images. It trains on a memory bank with an EMA teacher of its own model, used in two places: (i)~the teacher's soft predictions are the training targets on the memory data, and (ii)~the teacher's confidence decides which test images are admitted to the memory. We read (i) as the artifact route, which carries the learner's errors forward, and (ii) as the environment route, which shapes the data the learner trains on. On recurring CIFAR-100-C (15 corruptions at severity 5, revisited 20 times), RoTTA collapses: its error rises from $35.5\%$ to $84.5\%$, above that of the unadapted model ($46.5\%$)~\citep{hoang2024petta}. We use the released PeTTA code and configuration unchanged.

\paragraph{Arms and pre-registration.}
Replacing the teacher by a frozen copy of the source model gives the four arms:
\begin{center}\small
\begin{table}[h]
\centering
\caption{Factorial ablation arms for RoTTA.}
\label{tab:rotta-arms}
\begin{tabular}{@{}lcc@{}}
\toprule
arm & training targets & memory admission \\
\midrule
Full (F) (RoTTA) & EMA teacher & EMA teacher \\
Defect-only (D) & EMA teacher & source copy \\
Environment-only (E) & source copy & EMA teacher \\
Both off (I) & source copy & source copy \\
\bottomrule
\end{tabular}
\end{table}
\end{center}
The arms, the seeds (2020--2024), the outcome and the decision rules were fixed in writing before any arm was run. The outcome is $\Delta=$ error at visit 20 minus error at visit 1, where the error of a visit is the mean over its 15 corruptions; an arm deteriorates if the mean $\Delta$ exceeds 5 points and its 95\% seed-bootstrap interval excludes zero; the interaction is $\Delta_F-\Delta_D-\Delta_E+\Delta_I$, paired by seed.

\paragraph{Checks.}
With deterministic kernels, unmodified RoTTA (run twice) and arm F produce bit-identical outputs over one visit. At seed 2020, F reproduces the published collapse ($35.1\%\to82.5\%$). With the default non-deterministic kernels, a repeat of unmodified RoTTA at the same seed differs from the first run by up to $13.6$ points during the collapse, so we draw conclusions only from the five-seed contrasts.

\paragraph{Results.}
Table~\ref{tab:rotta} and Fig.~\ref{fig:rotta}. The admission route alone changes nothing beyond the control ($E-I=-0.31$ points, $[-0.67,0.04]$), the target route alone deteriorates ($D-I=+28.96$, $[28.06,30.02]$), and together they deteriorate by $21.10$ points more than the sum of their separate effects, in all five seeds.

\begin{table}[h]
\caption{RoTTA on recurring CIFAR-100-C: error in \% (mean $\pm$ s.d.\ over 5 seeds) and $\Delta$ from visit 1 to visit 20 with 95\% seed-bootstrap intervals. The unadapted model has $46.45\%$ error.}
\label{tab:rotta}
\centering\small
\begin{tabular}{@{}lcccc@{}}
\toprule
arm & visit 1 & visit 20 & $\Delta$ (points) & first visit above unadapted \\
\midrule
Full (F) & $35.42\pm0.22$ & $90.41\pm6.00$ & $+54.99$ $[50.37,59.48]$ & 6 \\
Defect-only (D) & $33.81\pm0.09$ & $68.01\pm1.59$ & $+34.20$ $[33.10,35.58]$ & 9 \\
Environment-only (E) & $35.84\pm0.18$ & $40.77\pm0.23$ & $+4.93$ $[4.80,5.07]$ & never \\
Both off (I) & $34.06\pm0.08$ & $39.30\pm0.35$ & $+5.24$ $[4.99,5.53]$ & never \\
\midrule
$F-D-E+I$ & & & $+21.10$ $[15.70,26.25]$ & \\
\bottomrule
\end{tabular}
\end{table}

\begin{figure}[h]
\centering
\includegraphics[width=0.75\linewidth]{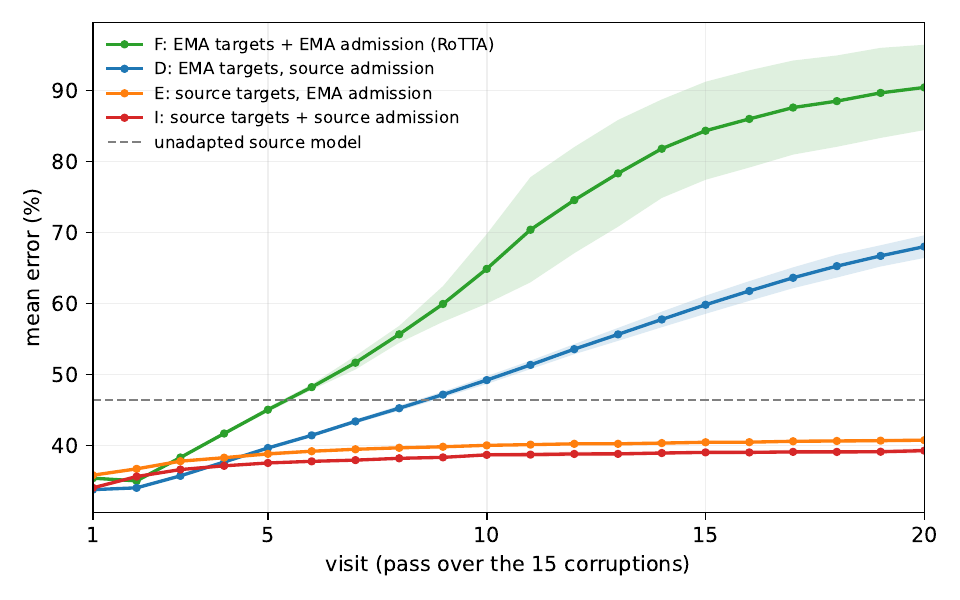}
\caption{Per-visit error of the four arms (mean over 5 seeds, band: $\pm1$ s.d.) and of the unadapted model.}
\label{fig:rotta}
\end{figure}

\paragraph{Reading.}
Under the pre-registered rule, F and D deteriorate and E does not; the both-off arm crosses the 5-point threshold marginally ($+5.24$), so the pattern matches neither of the two cases we had specified, and we report it as observed. The target route fails alone, so this is not a failure of two individually stable mechanisms. It shows instead that a route harmless alone strongly amplifies a failing one when both act through the same learner. This experiment tests the factorial prediction, not the spectral one: we do not measure a growth rate here.
\endgroup

\end{document}